\documentclass[10pt,twocolumn,letterpaper]{article}

\usepackage[pagenumbers]{cvpr} %

\usepackage[T1]{fontenc}

\usepackage{colortbl}
\usepackage{placeins} %
\definecolor{hmgreen}{HTML}{A8DBA0}
\definecolor{hmyellow}{HTML}{FBEFB0}
\definecolor{hmred}{HTML}{F4ACA4}
\definecolor{hmblue}{HTML}{8DB8E2} %
\newcommand{\rankc}[2]{\cellcolor{#1}#2}
\newcommand{\cmark}{\ensuremath{\checkmark}}
\newcommand{\pmark}{\textcolor{black!55}{(\ensuremath{\checkmark})}}   %
\newcommand{\xmark}{\textcolor{black!30}{\ensuremath{\times}}}   %

\newcommand{\ours}{Fire-Bust3r\xspace}
\newcommand{\pyro}{Pyro\xspace}         %

\usepackage{amsmath,amssymb,bm}
\newcommand{\R}{\mathbb{R}}
\newcommand{\vz}{\mathbf{z}}
\newcommand{\vp}{\mathbf{p}}
\newcommand{\vu}{\mathbf{u}}
\newcommand{\cond}{\mathbf{c}}
\newcommand{\Lc}{\mathcal{L}}

\newcommand{\fc}[2]{\includegraphics[width=#1]{figures/#2}}

\makeatletter
\g@addto@macro\normalsize{%
  \setlength\abovedisplayskip{4pt plus 1pt minus 2pt}\setlength\belowdisplayskip{4pt plus 1pt minus 2pt}%
  \setlength\abovedisplayshortskip{1pt plus 1pt}\setlength\belowdisplayshortskip{3pt plus 1pt minus 1pt}}
\makeatother

\definecolor{cvprblue}{rgb}{0.21,0.49,0.74}
\usepackage[pagebackref,breaklinks,colorlinks,allcolors=cvprblue]{hyperref}

\def\confName{CVPR}
\def\confYear{2027}

\title{Fire-Bust3r: Learning to Reconstruct and Resimulate Fire from a Single Video}

\author{%
\textbf{Tobias Sautter}\qquad Jan-Niklas Dihlmann\qquad Hendrik P.\ A.\ Lensch\\
University of T\"ubingen\\
{\small\url{https://cgtuebingen.github.io/Fire-Bust3r}}%
}

\begin{document}
\twocolumn[{%
\renewcommand\twocolumn[1][]{#1}%
\maketitle
\vspace*{-38.0pt} %
\begin{center}
  \includegraphics[width=\textwidth]{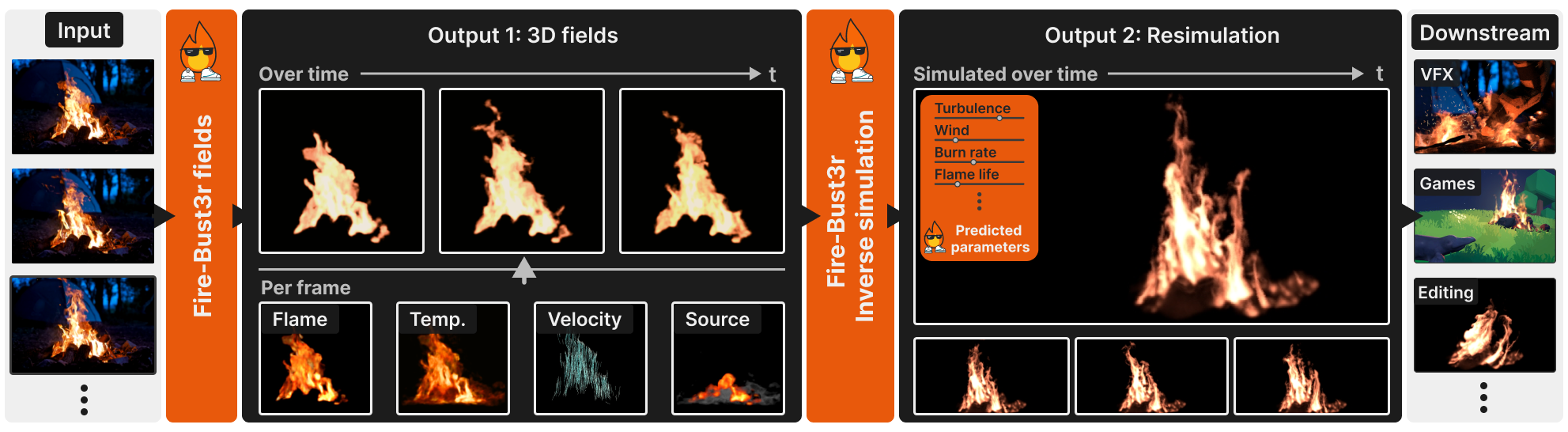} %
  \captionof{figure}{\textbf{From one video of a real fire to 3D fields and simulation.} %
    \ours reconstructs the 3D fields of a production solver in every frame (Output 1: flame, temperature, velocity and source) and estimates the
    solver parameters, so that a production solver can resimulate the fire (Output 2) or simulate it with new settings, such as wind from the left. Both outputs can be imported into VFX and game pipelines.}
  \label{fig:teaser}
\end{center}
\vspace{-0.3em} %
}]
\begin{abstract}
We present \ours, a method that recovers an editable 3D fire from a single video of a real fire.
It outputs the fields of a production fire solver (flame, temperature, smoke density, velocity and source region), so the fire can be rendered from novel viewpoints, edited and simulated further. No previous method recovers such a solver state from a single video: single-view methods reconstruct smoke and accurate fire capture so far required several calibrated cameras. Reconstructing fire in 3D is severely underconstrained, because flames are emissive, translucent and turbulent. A single image leaves their depth
unobserved. We learn the missing depth from the solver's output fields themselves. We simulated 400 fires (100{,}000 states) and train a generative model on their compressed fields. Conditioned on image features lifted along the camera rays, it generates the full 3D state of the fire, including the depth that the camera never saw. At test time, a fire-specific differentiable renderer guides the sampler towards the input view while the learned prior fills in the unseen depth. In an inverse simulation step, we drag the flame back along the predicted velocity into the source region to improve the predicted source. We then estimate the solver parameters from the video's motion and shape. \ours outperforms single-view smoke reconstruction and image-to-3D baselines and it resimulates fires from stock footage.
The result is either the 3D fields of every frame or a full simulation that is ready to be used and edited.
\let\endabstract\par 
\end{abstract}

\vfill %
\section{Introduction}
\label{sec:intro}
Anyone can film a fire, but no method turns that video into a 3D fire that can be simulated. %
Combustion research measures emission fields with flame tomography~\cite{ihrke2004imagebased,grauer2023volumetric}.
Accurate fire capture needs synchronized, calibrated multi-camera
rigs~\cite{shen2018radiative,dorta2018physicsdriven,nazarenus2026gaussians}. They are impractical outside the laboratory and give no
state that a solver can continue. Almost all footage of real fire comes from one camera.

Fire is a common effect in film, games and virtual production: real fire on set is dangerous, hard to control and cannot be directed. Productions therefore film it as reference and rebuild it in
production solvers, tuning a source and dozens of solver parameters by trial and error until the fast, turbulent simulation %
resembles the reference.

From one ordinary video of a real fire, \ours recovers the fire as a 3D volume in the fields of a production solver. %
It also recovers the source and the solver parameters that drive the fire (Fig.~\ref{fig:teaser}).
The result can be rendered from new viewpoints, resimulated and directed with new settings.

\begin{figure}[h]
  \centering
  \setlength{\abovecaptionskip}{1pt} %
  \begin{subfigure}[t]{0.32\linewidth}\includegraphics[width=\linewidth]{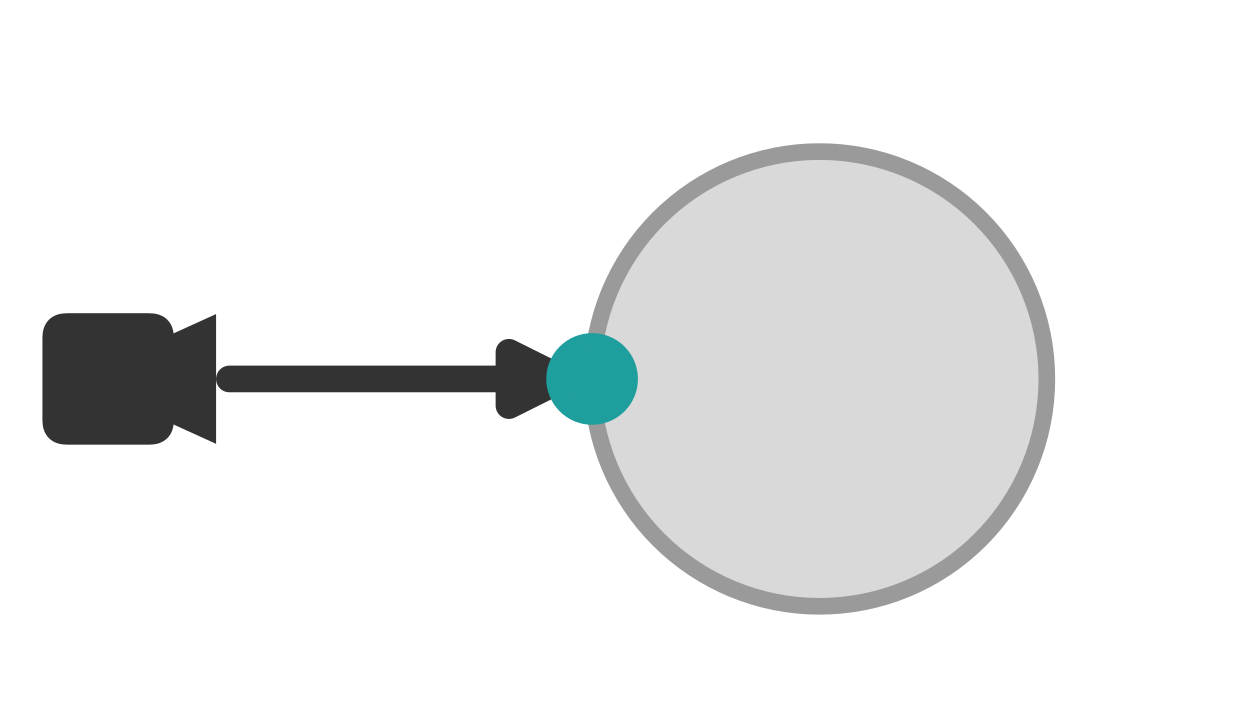}\caption{first hit}\end{subfigure}\hfill
  \begin{subfigure}[t]{0.32\linewidth}\includegraphics[width=\linewidth]{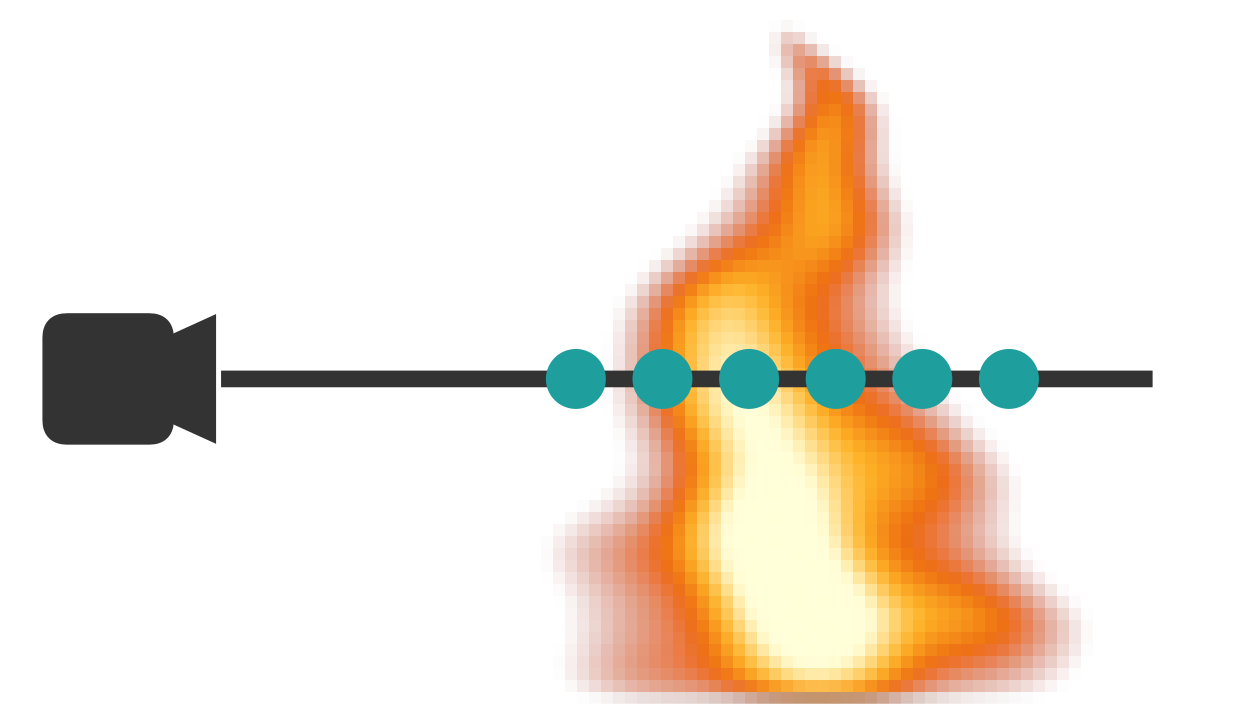}\caption{no first hit}\end{subfigure}\hfill
  \begin{subfigure}[t]{0.32\linewidth}\includegraphics[width=\linewidth]{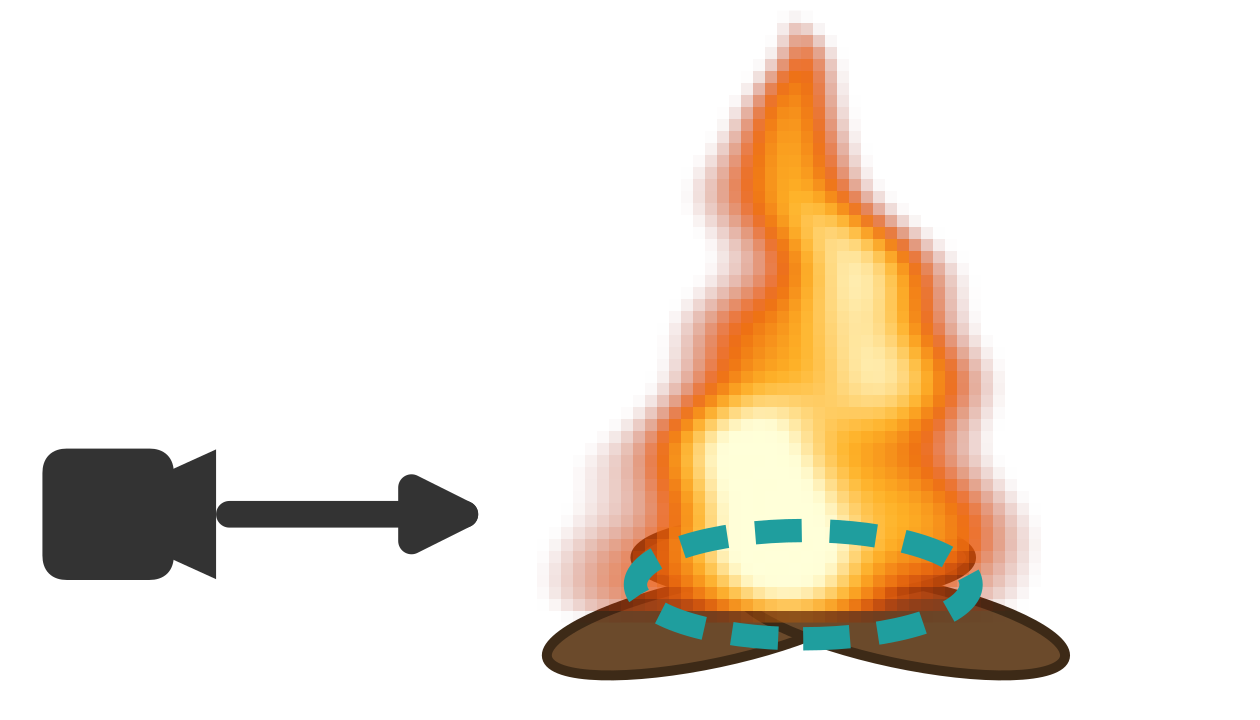}\caption{hidden source}\end{subfigure}
  \caption{\textbf{Fire is not an object.} (a) A ray stops at the first surface it hits. (b) A flame emits along the whole ray.
    (c) The source lies inside the base, behind the flame (teal: source region).} %
  \label{fig:concept}
\end{figure}

Reconstructing 3D fire from a single video is severely ill-posed (Fig.~\ref{fig:concept}). %
Every pixel integrates the light of an emissive, translucent volume along its ray. One view does not show where along
the ray the fire lies.
Brightness does not determine temperature, since it depends on the unknown exposure and white balance. The sensor often clips the
hot core. Fast motion blurs the frames.
Fire is turbulent: two simulations from almost the same state diverge within a fraction of a second.
Real fire has no 3D ground truth outside multi-camera rigs.
Even perfect 3D fields are not enough. The same state at another grid resolution, with other parameters or in a different solver simulates and renders differently.
We therefore aim for a simulation with the same shape, motion and timing, not an exact replay.

Single-view fluid reconstruction has so far mainly addressed smoke, mostly laboratory plumes~\cite{eckert2019scalarflow}, by fitting density
and velocity with a fluid model~\cite{eckert2018coupled,franz2021global}, predicting them~\cite{franz2023estimate} or
synthesizing the missing views~\cite{li2026smokesvd,gao2025fluidnexus}.
Smoke is a passive tracer that scatters light, whereas fire emits light that depends on its temperature. Applied to fire, these
methods return a smooth density without flame structure (Sec.~\ref{sec:exp_gof}).
Simulation-based methods~\cite{shen2026fierygs} synthesize new fire instead of reconstructing an observed one.
A reconstruction keeps the fire that was filmed, with its shape, motion and timing, which is what a production wants from its reference footage. %

\begin{figure*}[t]
  \centering
  \includegraphics[width=\textwidth]{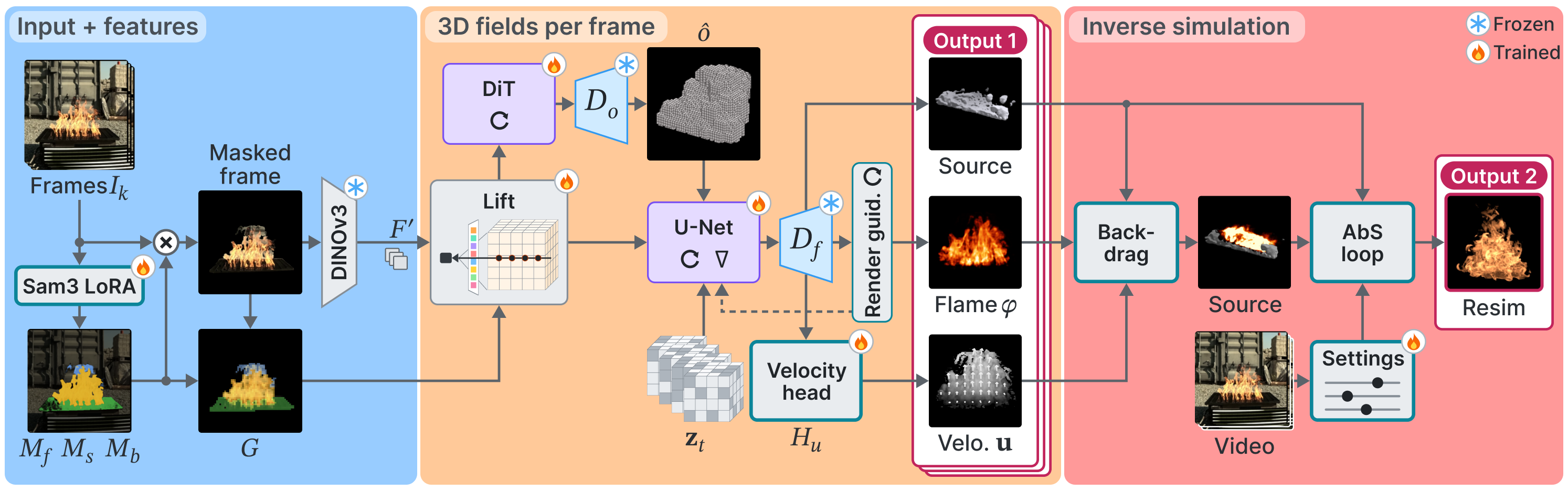} %
  \caption{\textbf{Overview.} %
    \emph{Input and features:} Masks cut flame, smoke and base out of the video frames. Their image features are lifted along the
    camera rays into 3D.
    \emph{3D fields per frame:} A generative model produces the occupied cells and the fields of the fire, including velocity and
    source (Output 1). A renderer guides it towards the input frame.
    \emph{Inverse simulation:} The flame is dragged back along the velocity into the source region. This improves the predicted source. Solver
    parameters are predicted from the video and refined by analysis by synthesis (AbS). A production solver can then resimulate the fire (Output 2).}
  \label{fig:overview}
\end{figure*}

\ours learns this inverse problem from the production solver itself (Fig.~\ref{fig:overview}).
We simulate 400 fires of four families, 250 frames each (100{,}000 states), rendered from 15 cameras
(Sec.~\ref{sec:data}). We compress the solver fields with a sparse variational autoencoder into latents on the active cells of a $64^3$ grid.
Conditioned on image features of ten frames lifted along the camera rays, two flow models generate first the occupied cells and then
their latents. A differentiable fire renderer guides the sampler towards the input view. The learned prior supplies the depth
that the view does not show.
The decoded fields and the source region, stored as VDB volumes~\cite{museth2013vdb}, %
form the state of the fire in every frame.
A simulation needs the right source and the right solver parameters. %
We improve the predicted source by dragging the flame back along the predicted velocity into the source region.
We estimate the parameters from the motion of the video and refine them by analysis by synthesis.

We evaluate on three kinds of data. Real fires filmed by three synchronized cameras~\cite{nazarenus2026gaussians} are reconstructed from one camera and
scored on the two it never sees. Production fire volumes~\cite{shu2026vfxdb} give 3D ground truth. Stock footage has no other views.
\ours outperforms current single-video methods: seen from cameras it never saw, its result is closer to the real fire than SmokeSVD~\cite{li2026smokesvd}, Franz \etal~\cite{franz2023estimate} and the 3D generators~\cite{xiang2025structured,xiang2026native,team2026sam} (Tab.~\ref{tab:gof}).
Against 3D ground truth, its fields overlap the true volume more than those of every baseline (Tab.~\ref{tab:vfxdb}).
Its output can also be resimulated and edited in a production solver (Sec.~\ref{sec:exp_resim}).

In summary, we make the following contributions. %
(1)~We present the first reconstruction of a real fire from a single video as the full state of a production solver. A flow model, trained on solver fields and guided by a fire renderer, generates it.
(2)~We introduce an inverse simulation step for resimulation. Back-drag, a new step, improves the predicted source, which no camera sees. The solver parameters are estimated from the video.
(3)~We contribute a dataset of 400 production fire simulations with their solver fields, renders and masks.

\section{Related Work}
\label{sec:related}

\paragraph{Fluid and fire reconstruction.}
Fluid simulation has a long history in graphics~\cite{stam1999stable,fedkiw2001visual,nguyen2002physically}.
Its inverse is severely underconstrained and was first solved with multi-view tomography and a fluid
model~\cite{gregson2012stochastic,eckert2019scalarflow}.
From one view, density and motion have been optimized jointly~\cite{eckert2018coupled,cen2023physicsbased}, predicted by a network~\cite{franz2023estimate}, modelled with texture statistics~\cite{okabe2015fluid}
or constrained by views synthesized with diffusion models~\cite{gao2025fluidnexus,li2026smokesvd}.
Fire has been measured by emission tomography~\cite{ihrke2004imagebased}, flame sheets~\cite{hasinoff2003photoconsistent},
radiative transport fitting~\cite{dorta2018physicsdriven} and dynamic Gaussians~\cite{nazarenus2026gaussians}, with
calibrated multi-view capture. %
None of these returns both source and parameters for a production solver (Tab.~\ref{tab:capability}).

\begin{table}[b]
  \centering\small
  \setlength{\tabcolsep}{3pt}
  \resizebox{\linewidth}{!}{\begin{tabular}{lcccccc}
    \toprule
    Method & one view & density & flame & velocity & source & parameters \\
    \midrule
    TRELLIS~\cite{xiang2025structured}              & \cmark & \xmark & \xmark & \xmark & \xmark & \xmark \\ %
    TRELLIS.2~\cite{xiang2026native}                & \cmark & \xmark & \xmark & \xmark & \xmark & \xmark \\
    SAM~3D~\cite{team2026sam}                       & \cmark & \xmark & \xmark & \xmark & \xmark & \xmark \\
    Franz \etal~\cite{franz2023estimate}            & \cmark & \cmark & \xmark & \cmark & \xmark & \xmark \\
    SmokeSVD~\cite{li2026smokesvd}                  & \cmark & \cmark & \xmark & \cmark & \pmark & \xmark \\
    \midrule
    \ours (ours)                                    & \cmark & \cmark & \cmark & \cmark & \cmark & \cmark \\
    \bottomrule
  \end{tabular}}
  \caption{\textbf{Evaluated methods.} One view: input from one camera. Density: smoke density or temperature on a 3D grid.
    Source: where the fire is fed. Parameters: settings of a solver that continues the fire. (\cmark): partial.} %
  \label{tab:capability}
\end{table}

\paragraph{3D generation and generative priors.}
Object models reconstruct a 3D asset from one image~\cite{liu2023zeroto,hong2024lrm,xiang2025structured,xiang2026native}.
Compositional methods extend them to scenes~\cite{ardelean2025gendsr,huang2025midi,yao2025cast,sautter2026dregen}. Both
reconstruct opaque, textured objects, whereas a fire is an emissive, translucent volume.
Sparse structured latents make 3D generation at high resolution tractable~\cite{ren2024xcube,xiang2025structured,xiang2026native,wu2025directds},
can be conditioned on pixel-aligned image features~\cite{li2026pixald} and have been trained on production volumes including
fire~\cite{shu2026vfxdb}.
Generative models solve inverse problems when guided by a measurement loss~\cite{chung2023diffusion,chung2023solving}, for example in
sparse-view CT~\cite{song2024diffusionblend,cheung2025when} and single-view reconstruction of static clouds~\cite{leonard2025light}. That work names fire and time-varying phenomena as limitations.
We combine these into a sparse prior over fire fields, guided by a fire renderer.

\paragraph{Inverse simulation and parameters from video.}
Differentiable simulation identifies physical parameters from video for rigid and deformable
objects~\cite{jatavallabhula2021gradsim,li2023pacnerf,kandukuri2021identify,rho2026projod,rho2026monophysics}. Learned regressors~\cite{li2021physical} or simulation in the loop~\cite{sato2025turbulence,takahashi2019videoguided} estimate the
parameters of fluid simulations.
Inverse modelling of captured flows fits a viscosity and forces to tomographic velocity fields and resimulates them~\cite{zhai2016inverse}, which needs multi-view capture and recovers no source.
We recover the state of a production fire solver, which is not differentiable, from one
real video and estimate a few solver parameters for resimulation.

\section{Method}
\label{sec:method}

\begin{figure}[h!]
  \centering
  \setlength{\abovecaptionskip}{1pt}\captionsetup[subfigure]{font=scriptsize}
  \begin{subfigure}[t]{0.162\linewidth}\includegraphics[width=\linewidth]{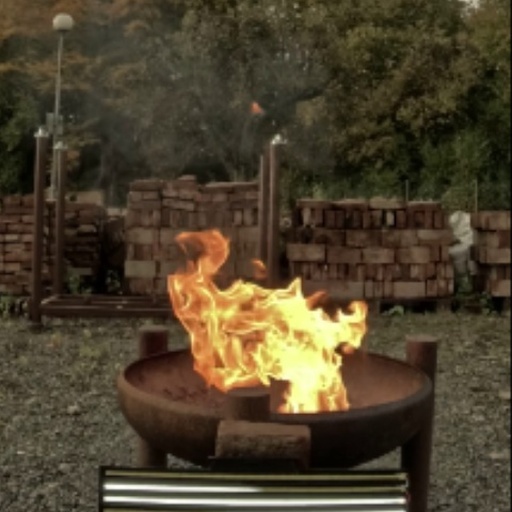}\caption{input}\end{subfigure}\hfill
  \begin{subfigure}[t]{0.162\linewidth}\includegraphics[width=\linewidth]{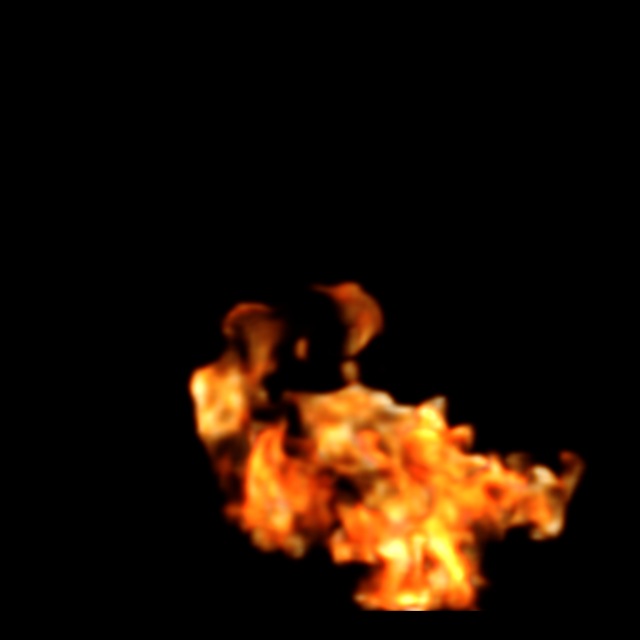}\caption{flame $\phi$}\end{subfigure}\hfill
  \begin{subfigure}[t]{0.162\linewidth}\includegraphics[width=\linewidth]{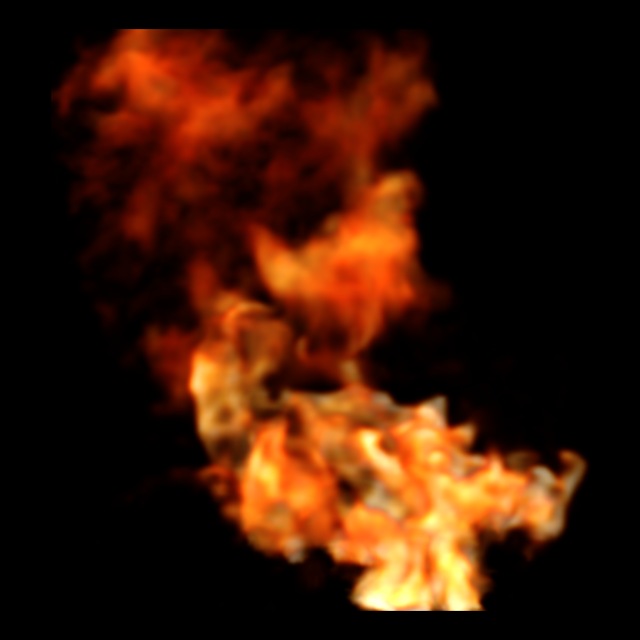}\caption{temp.\ $T$}\end{subfigure}\hfill
  \begin{subfigure}[t]{0.162\linewidth}\includegraphics[width=\linewidth]{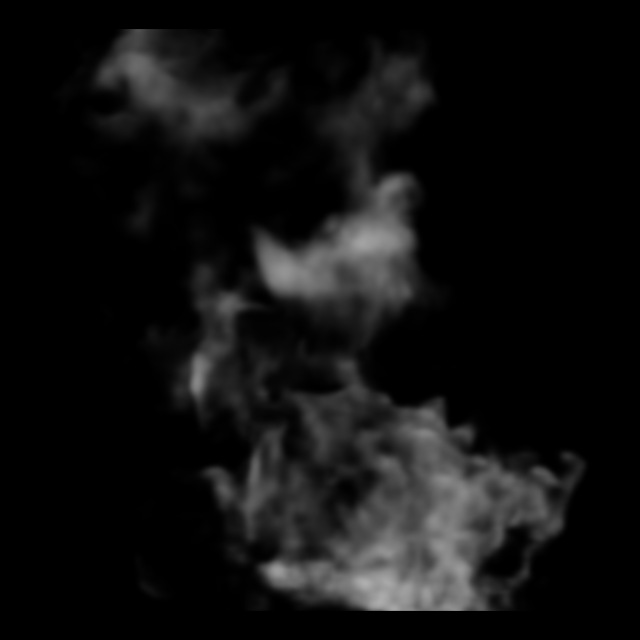}\caption{smoke $\rho$}\end{subfigure}\hfill
  \begin{subfigure}[t]{0.162\linewidth}\includegraphics[width=\linewidth]{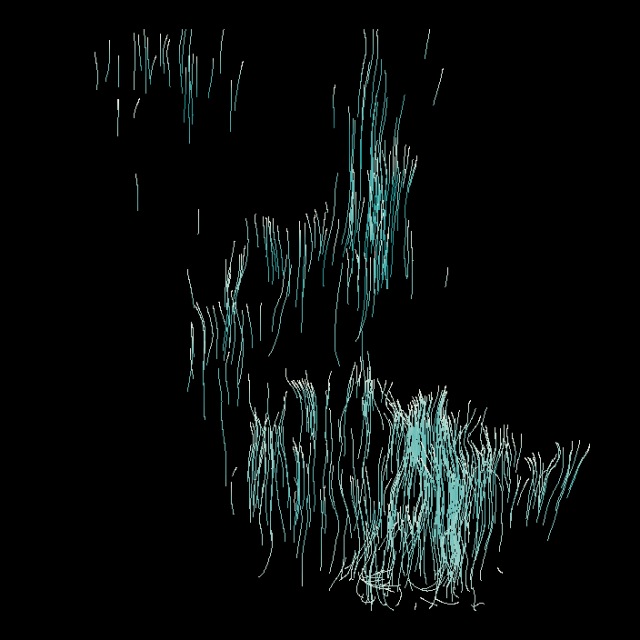}\caption{velocity $\vu$}\end{subfigure}\hfill
  \begin{subfigure}[t]{0.162\linewidth}\includegraphics[width=\linewidth]{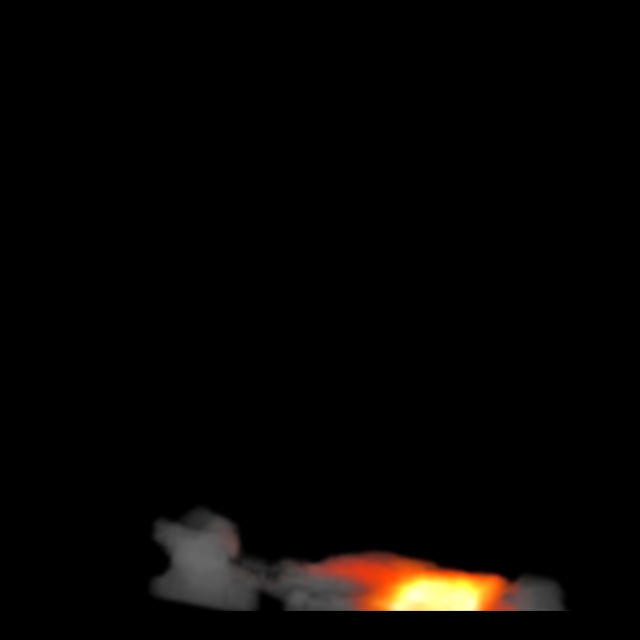}\caption{source}\end{subfigure} %
  \caption{\textbf{Decoded fields} of one frame of a real fire (GoF 008). (a) Input frame. (b--f) Our 3D fields from a raised side view. (f) Flame source $s_f$ in the source region (grey).} %
  \label{fig:fields}
\end{figure}

Given a video of a fire from one unknown camera, \ours produces two outputs: the 3D state of the fire in every frame (Output 1) and a
simulation that resembles it (Output 2). %
Both use the fields and parameters of a production fire solver (Houdini \pyro~\cite{sidefx2026pyro}), so they can be rendered, edited and
simulated further.
Three properties of fire make this hard (Fig.~\ref{fig:concept}). It has no surface. One view does not
show where along a ray it emits. Its source is hidden inside the base.
Our pipeline (Fig.~\ref{fig:overview}) addresses them in turn.
A field autoencoder represents the fire as a volume instead of a surface (Sec.~\ref{sec:vae}).
A generative model, trained on our simulations, supplies the depth that one view does not show (Sec.~\ref{sec:gen}).
Render guidance pulls each sample towards the input frames (Sec.~\ref{sec:guide}).
An inverse simulation step then deals with the hidden source. Back-drag improves the predicted source.
The solver parameters are predicted from the video and refined by analysis by synthesis (Sec.~\ref{sec:resim}).

\subsection{3D field reconstruction (Output 1)} %
\label{sec:recon}
This part reconstructs the 3D fields of every frame from the footage. Concatenated over time, they form Output 1. The resimulation builds on them (Sec.~\ref{sec:resim}). %
\subsubsection{Fire as solver fields}
\label{sec:vae}
We reconstruct flame $\phi$, smoke density $\rho$ and temperature $T$ on a $256^3$ grid over the fire's bounding box %
$\Omega=[-1,1]^3$. Velocity $\vu$ is reconstructed at $128^3$. The source region, which drives the simulation, is given to the solver as a signed distance $\psi$, with source %
fields for flame $s_f$, temperature $s_T$, density $s_\rho$ and velocity $s_u$. %
A sparse variational autoencoder~\cite{xiang2025structured} encodes the active voxels into latents
$\vz\in\R^{N_c\times16}$ on the $N_c$ active cells of a $64^3$ grid. Its decoder $D_f$ upsamples them to $256^3$.

Unlike a surface, a volume is visible wherever it is not zero: a faint residue in empty space renders as haze and, in a simulation, injects flame.
Presence logits therefore set $\phi$ and $\rho$ exactly to zero wherever the field is empty. An inside logit defines the source region, %
from which $\psi$ is computed (Fig.~\ref{fig:fields}f). %
A head $H_u$ predicts velocity $\vu$ from the features of the frozen decoder at $128^3$ (Fig.~\ref{fig:fields}).

\begin{figure}[h!]
  \centering
  \setlength{\abovecaptionskip}{1pt}
  \begin{subfigure}[t]{0.325\linewidth}\includegraphics[width=\linewidth]{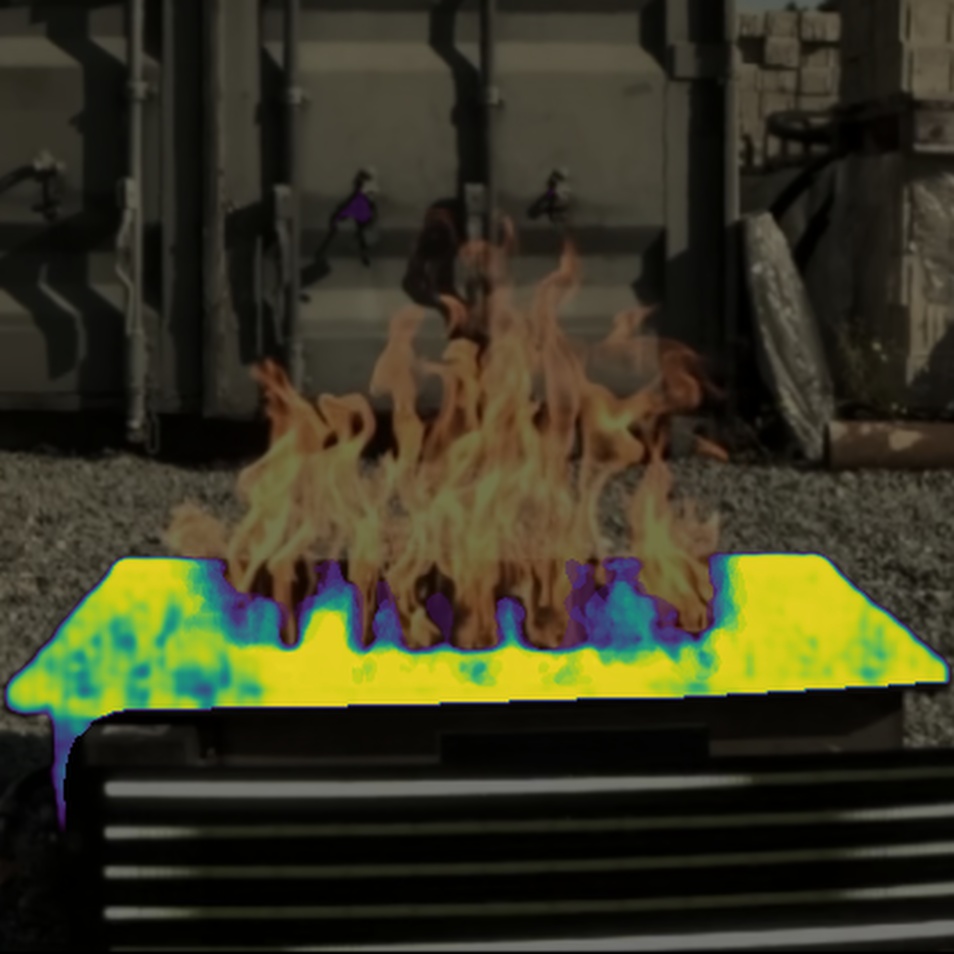}\caption{base confidence}\end{subfigure}\hfill
  \begin{subfigure}[t]{0.325\linewidth}\includegraphics[width=\linewidth]{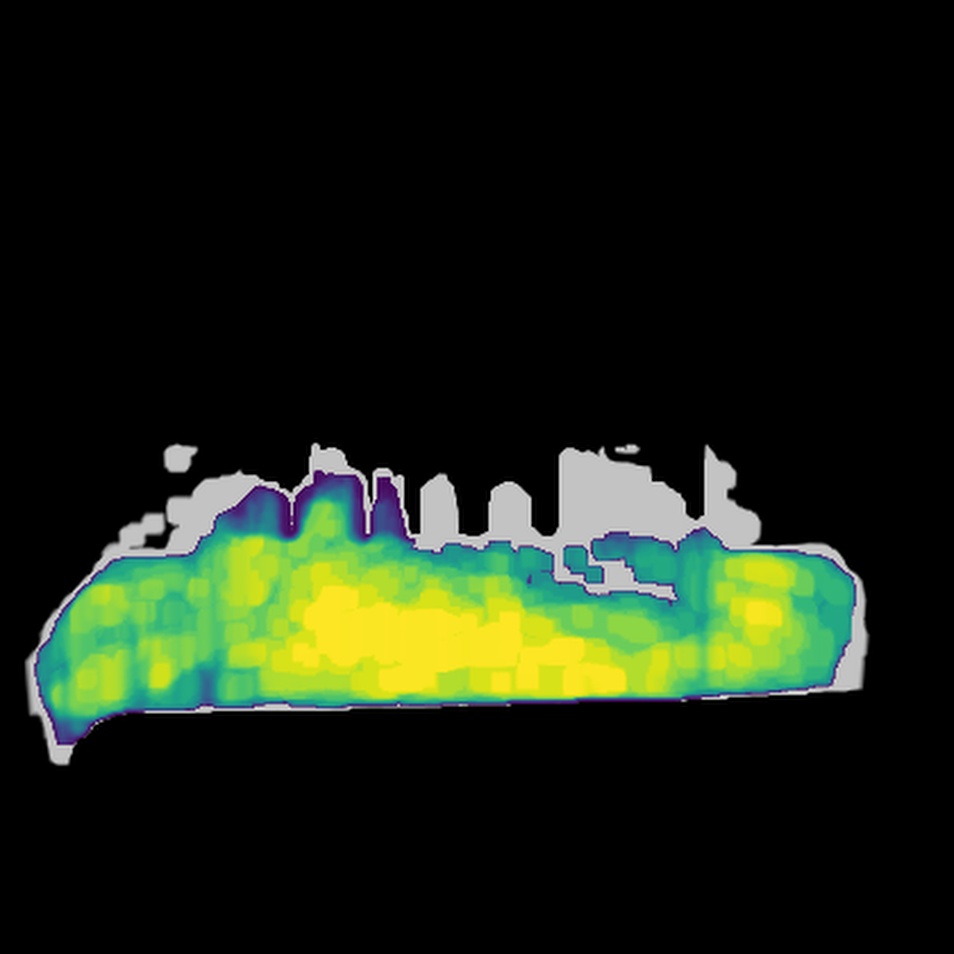}\caption{voxel confidence}\end{subfigure}\hfill %
  \begin{subfigure}[t]{0.325\linewidth}\includegraphics[width=\linewidth]{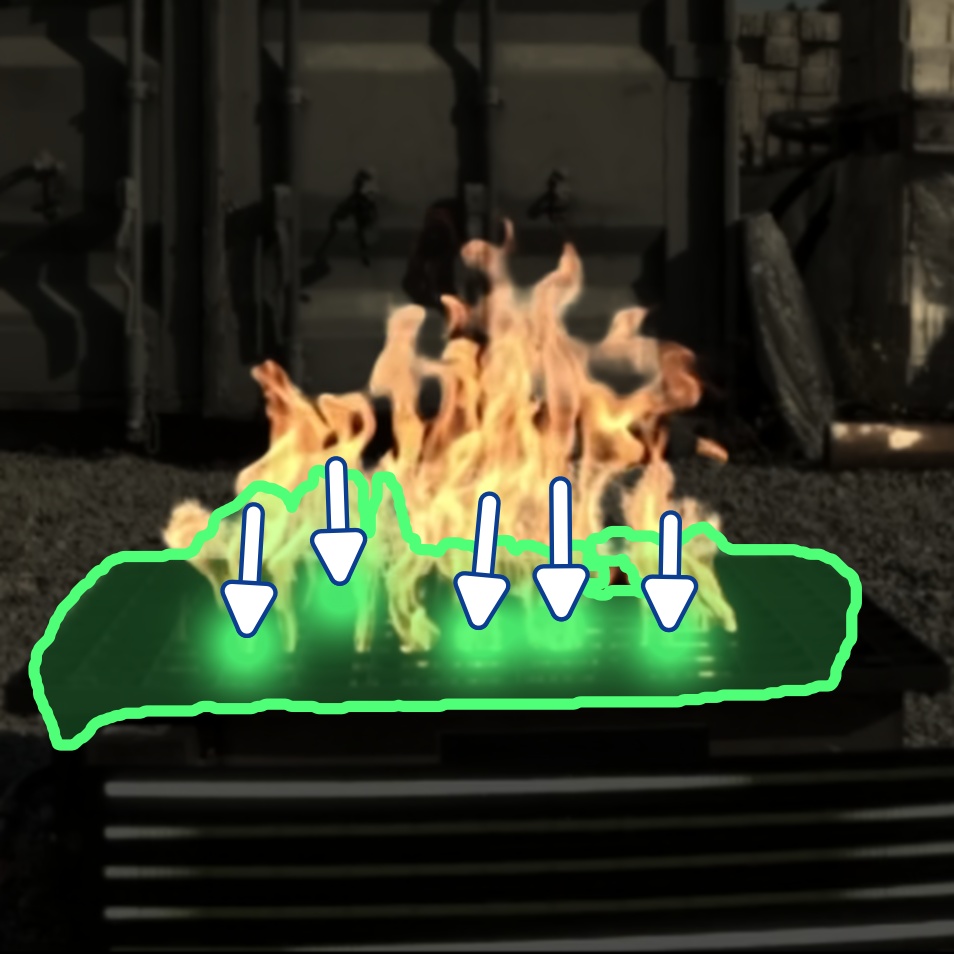}\caption{back-drag}\end{subfigure}
  \caption{\textbf{Static source on a real fire} (GoF 003). (a) Base confidence over all frames (blue 0, yellow 1). (b) Voxel confidence over all frames, seen from the input camera.
    Voxels below one half are removed (grey). (c) The flame is dragged back along
    the predicted velocity (arrows) and deposited in the source region of (b) (green).} %
  \label{fig:components}
\end{figure}

\subsubsection{From ten frames to a 3D fire} %
\label{sec:gen}
Our generator has two stages, both trained on our simulations. A structure model (a DiT) generates the occupied cells. A latent
model (a U-Net) generates the latents on them~\cite{xiang2025structured}.
Both are rectified flow models~\cite{lipman2023flow,liu2023flow,esser2024scaling} along $\vz_t=(1-t)\,\vz_0+t\,\boldsymbol\epsilon$.
The latent model generates the ten frames of a window together, so that neighbouring frames stay consistent. %
A fire has no sharp boundary. The latent stage therefore starts from the union of the occupied cells of the first and the last frame of the window, grown by one cell. It predicts which of them
exist in each frame. It can widen and prune the structure. %
Implementation details are in Supp.~Sec.~\ref{sec:supp_impl}. %

\begin{figure}[h!]
  \centering
  \setlength{\abovecaptionskip}{1pt} %
  \begin{subfigure}[t]{0.43\linewidth}\includegraphics[width=\linewidth]{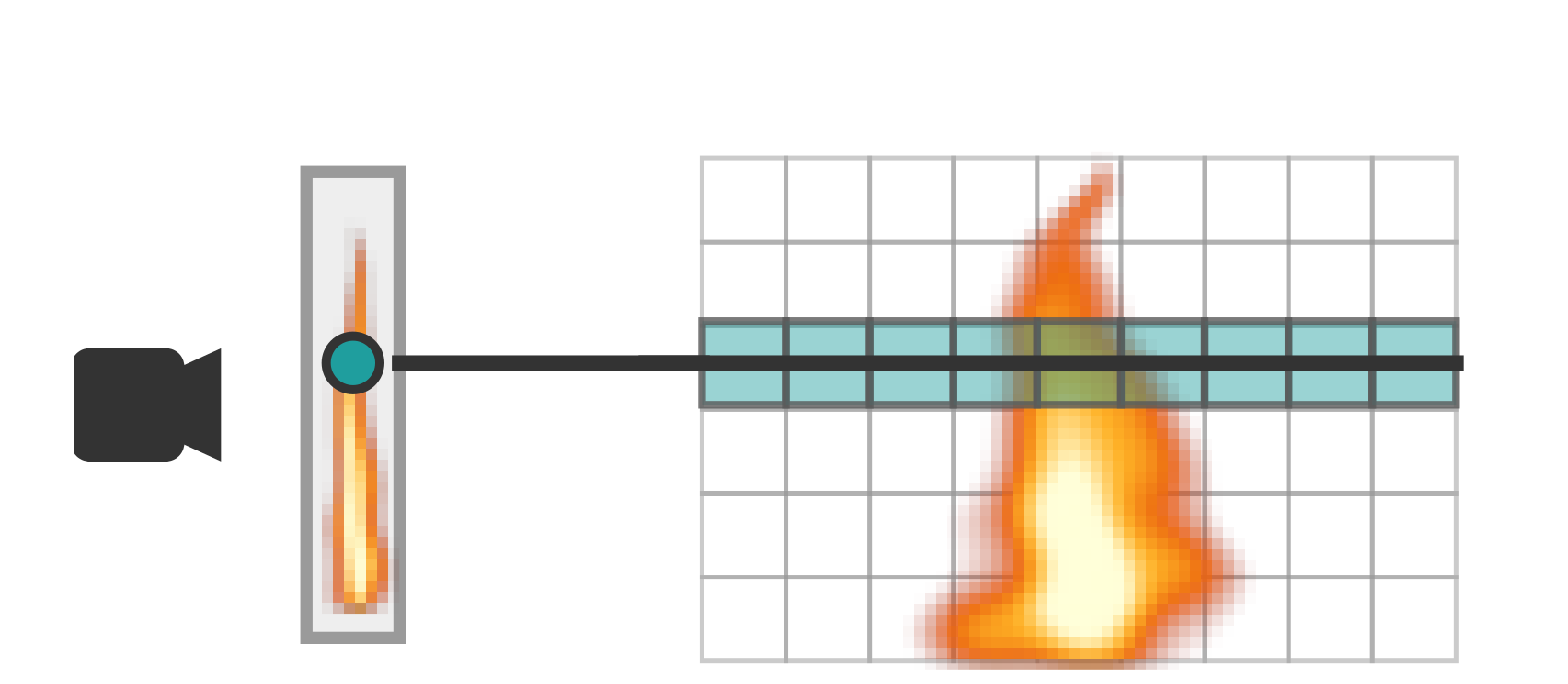}\caption{same pixel}\end{subfigure}\hfill
  \begin{subfigure}[t]{0.27\linewidth}\includegraphics[width=\linewidth]{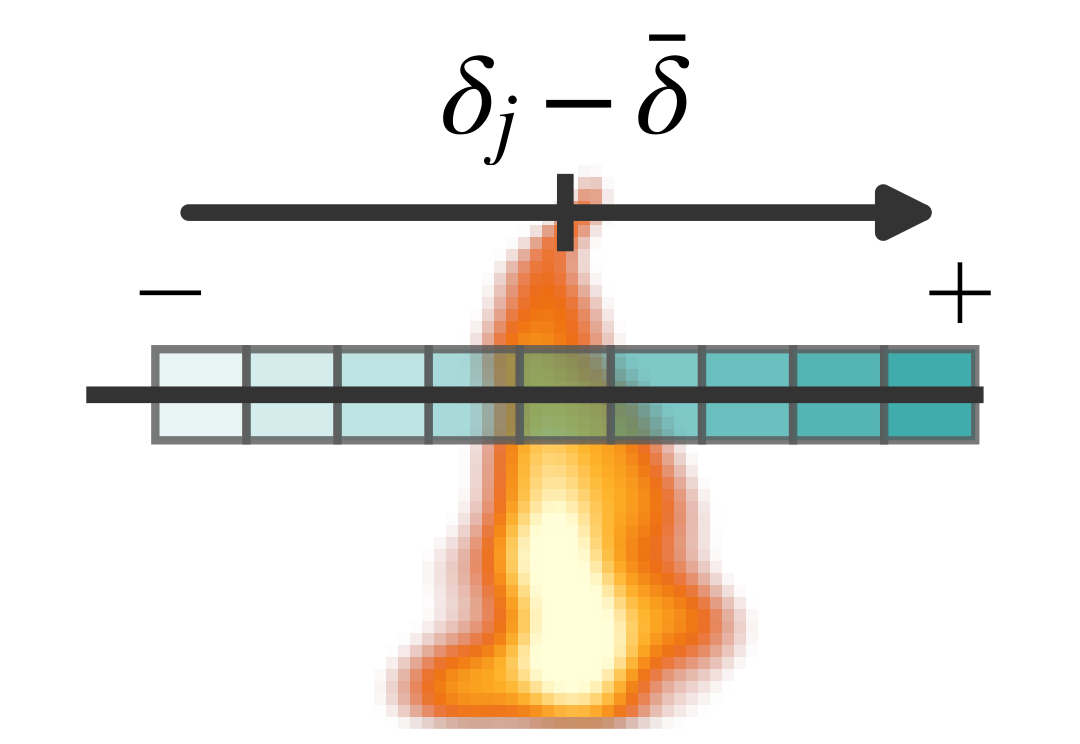}\caption{+ depth}\end{subfigure}\hfill
  \begin{subfigure}[t]{0.27\linewidth}\includegraphics[width=\linewidth]{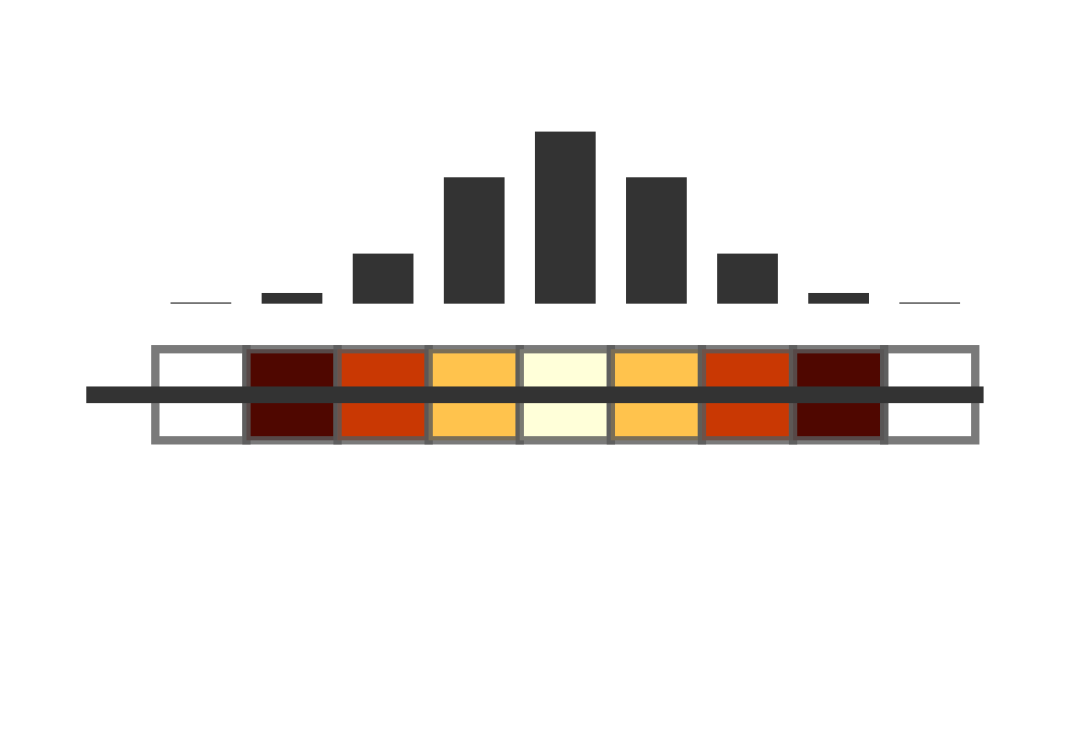}\caption{prior}\end{subfigure}
  \caption{\textbf{Image lift} (schematic). (a) All cells on one ray read the same pixel. (b) Each cell also gets its depth relative
    to the mean depth of the fire. (c) The flow models place the flame along the ray with the prior learned from the simulations.} %
  \label{fig:lift}
\end{figure}
\vspace{-0.6em}

\paragraph{Image masks and lifting.} %
Since the camera is unknown, each window of ten frames is reconstructed as if seen by one fixed camera, %
 the most typical training camera.
A LoRA-finetuned SAM~3~\cite{carion2026sam,hu2022lora} segments flame, smoke and base ($M_f$, $M_s$, $M_b$), the visible source region (Fig.~\ref{fig:overview}). %
A frozen DINOv3~\cite{simeoni2025dinov} encodes the masked frame $I_k$ into tokens.
Each cell reads the tokens $F'$ and the mask image $G$ at the pixel it projects to~\cite{li2026pixald} (Supp.~Eq.~\ref{eq:lift}).
All cells on one ray read the same pixel, so each also gets its depth relative to the mean depth of the fire. Where along the ray the
flame lies is decided by the prior learned from the simulations (Fig.~\ref{fig:lift}).

\paragraph{Structure supervised from the side.}
A volume that looks right in the input view can still be smeared along the ray.
To obtain a more realistic distribution in depth, the structure stage is also trained on its own samples~\cite{clark2024directly}. It unrolls
$U=4$ sampling steps and decodes the occupancy $\hat o$ with $D_o$. Its silhouettes along the three axes are compared with those of the simulated occupancy $o$, %
\begin{equation}
  \begin{gathered}
  \Lc_\text{struct}=\Lc_\text{flow}+\tfrac12\,\Lc_\text{mv}+\tfrac12\,\Lc_\text{dice},\\
  \Lc_\text{mv}=\frac13\sum_{a}\Big(1-\mathrm{IoU}_\text{soft}\big(S_a(\hat o),S_a(o)\big)\Big),
  \end{gathered}
  \label{eq:struct}
\end{equation}
with the soft silhouette $S_a(o)=1-\prod_a(1-o)$ along axis $a\in\{x,y,z\}$ and a 3D Dice loss $\Lc_\text{dice}$.
The side silhouettes penalise depth that the camera cannot see.

\begin{figure}[h!]
  \centering
  \setlength{\abovecaptionskip}{1pt}
  \begin{subfigure}[t]{0.32\linewidth}\includegraphics[width=\linewidth]{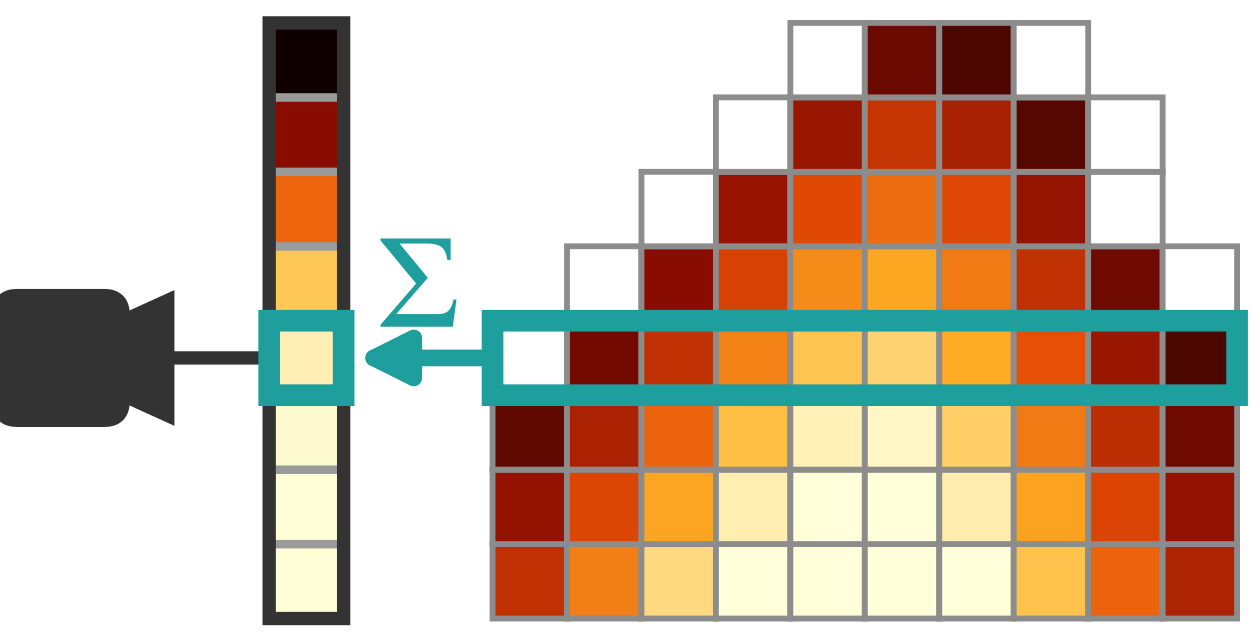}\caption{splat}\end{subfigure}\hfill %
  \begin{subfigure}[t]{0.32\linewidth}\includegraphics[width=\linewidth]{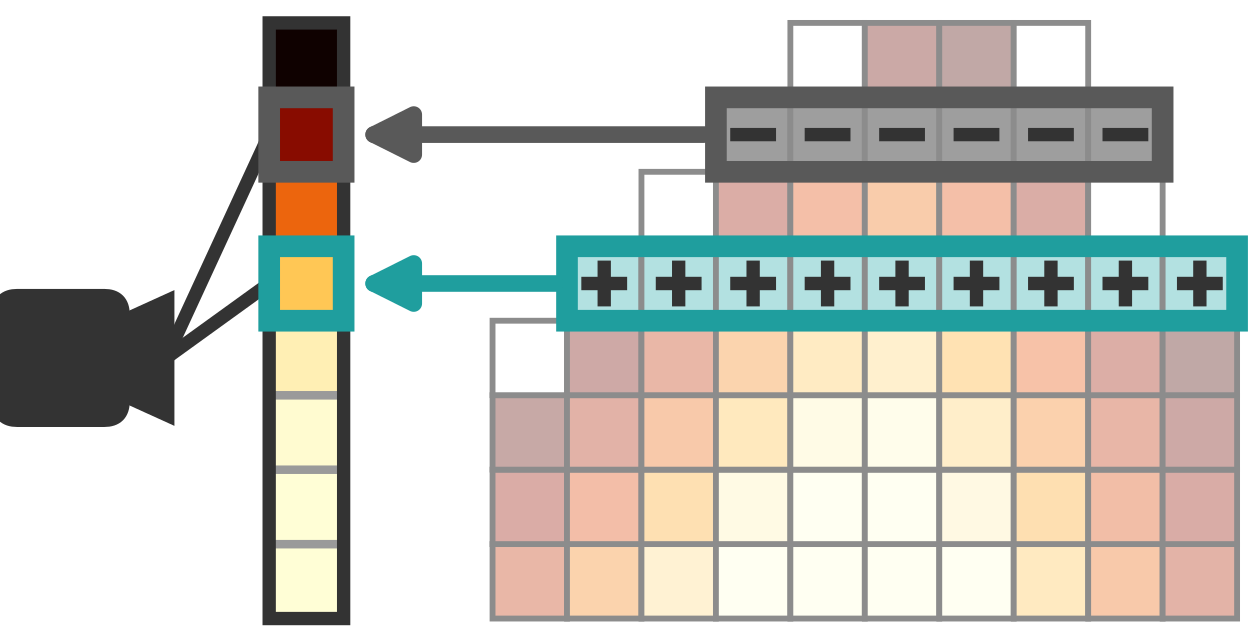}\caption{gradient}\end{subfigure}\hfill
  \begin{subfigure}[t]{0.32\linewidth}\includegraphics[width=\linewidth]{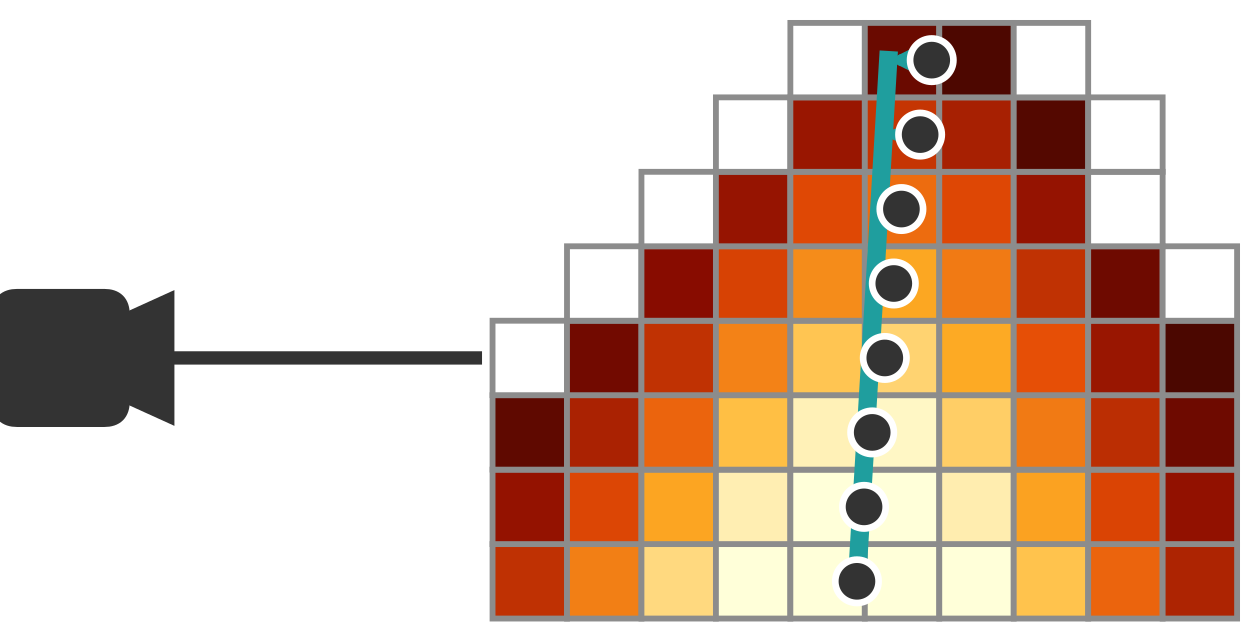}\caption{upright prior}\end{subfigure}\\[2pt]
  \begin{subfigure}[t]{0.195\linewidth}\includegraphics[width=\linewidth]{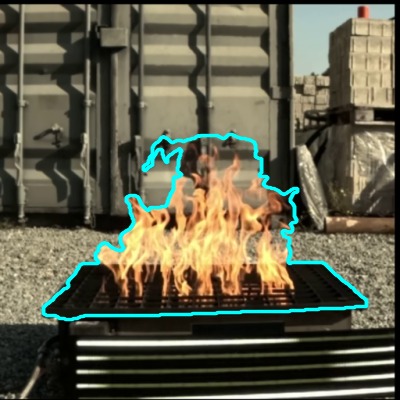}\caption{frame}\end{subfigure}\hfill
  \begin{subfigure}[t]{0.195\linewidth}\includegraphics[width=\linewidth]{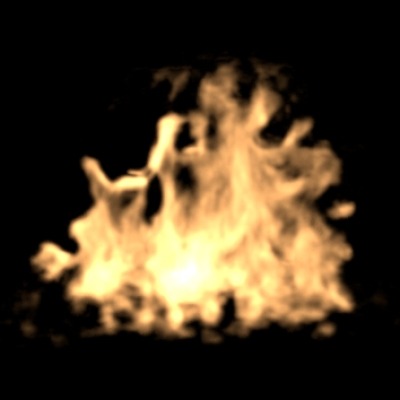}\caption{unguided}\end{subfigure}\hfill
  \begin{subfigure}[t]{0.195\linewidth}\includegraphics[width=\linewidth]{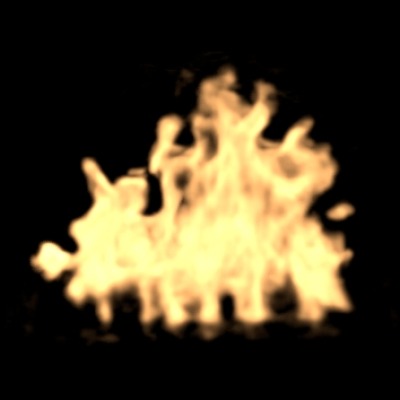}\caption{1 step}\end{subfigure}\hfill
  \begin{subfigure}[t]{0.195\linewidth}\includegraphics[width=\linewidth]{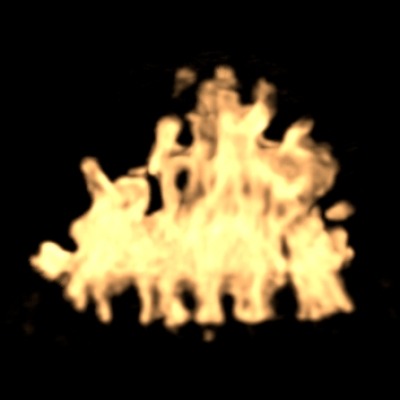}\caption{3 steps}\end{subfigure}\hfill
  \begin{subfigure}[t]{0.195\linewidth}\includegraphics[width=\linewidth]{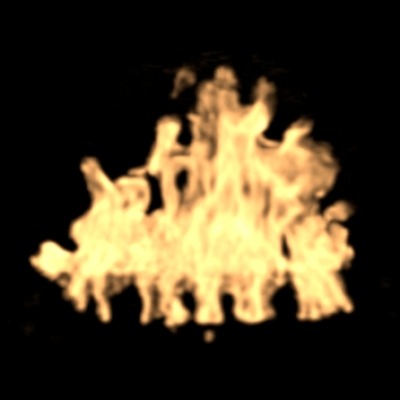}\caption{end}\end{subfigure}
  \caption{\textbf{Render guidance.} (a--c) Side view, schematic: a ray splatted into its pixel (a), the update for a too dark (teal)
    and a too bright (grey) pixel (b) and the upright prior (c). (d--h) A real frame (GoF 003) and our sample over the guided steps,
    seen from the input camera.} %
  \label{fig:guide}
\end{figure}

\subsubsection{Render guidance}
\label{sec:guide}
The generator alone produces a fire that looks plausible but does not match the input frame exactly. %
Render guidance pulls each sample towards the frame at test time, as posterior sampling does for images~\cite{chung2023diffusion}
and clouds~\cite{leonard2025light}.
The sampler runs from noise to the final latents. Only its middle steps are guided. There, the flow model's output gives the clean estimate $\hat\vz_0$, its prediction of the final latents
from the current noisy ones. We decode $\hat\vz_0$, render it through the input camera and take a few gradient steps on $\hat\vz_0$ towards
the input frame.
Sampling then continues from the edited estimate, so the trained prior reshapes every edit. %
Unlike DPS~\cite{chung2023diffusion}, the gradient does not pass back through the flow network, so only the decoder and the renderer
are differentiated.
For fire, the renderer splats emitted instead of scattered light: every voxel on a ray adds to the pixel, so the gradient reaches
the whole depth, not only the surface. The renderer also sets how much light each ray carries (Fig.~\ref{fig:guide}a,b).
Flame and smoke masks separate emission from absorption. Since flames rise, an upright prior pulls the depth centre of the flame
in each height bin onto one straight, nearly vertical line (Fig.~\ref{fig:guide}c, Supp.~Sec.~\ref{sec:supp_impl}).

\begin{figure*}[t]
  \centering\setlength{\tabcolsep}{1pt}\renewcommand{\arraystretch}{0.5}
  \newcommand{\gw}{0.123\textwidth}\newcommand{\rl}[1]{\rotatebox{90}{\scriptsize #1}}
  \begin{tabular}{@{}cccccccc@{}}
    & \small\shortstack{real, held-out\\cam 0} & \small \ours & \small SmokeSVD & \small TRELLIS & \small TRELLIS.2 & \small SAM~3D & \small Franz \etal~\cite{franz2023estimate} \\
    \rl{GoF 003} & \fc{\gw}{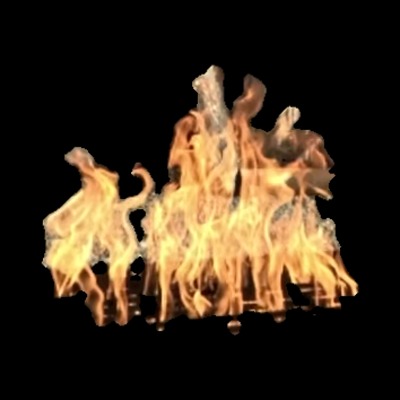} & \fc{\gw}{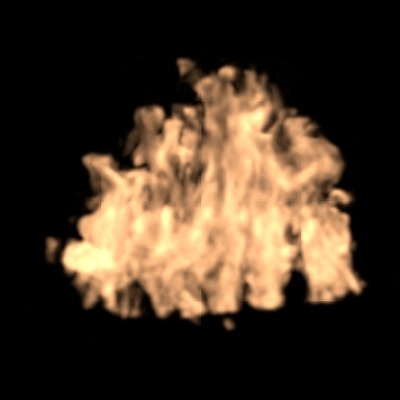} & \fc{\gw}{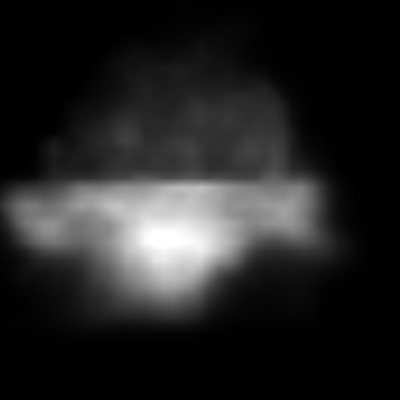} & \fc{\gw}{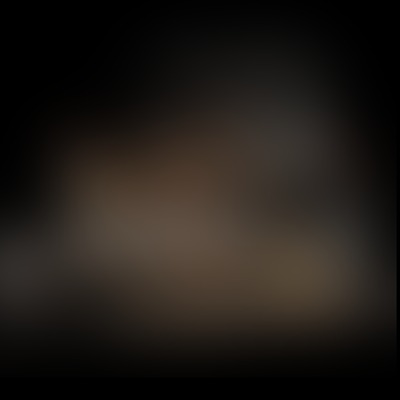} & \fc{\gw}{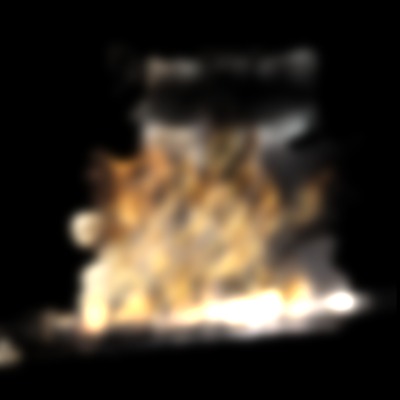} & \fc{\gw}{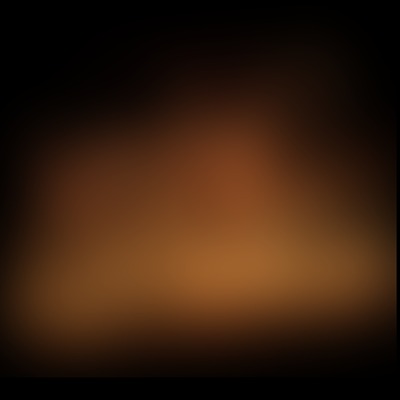} & \fc{\gw}{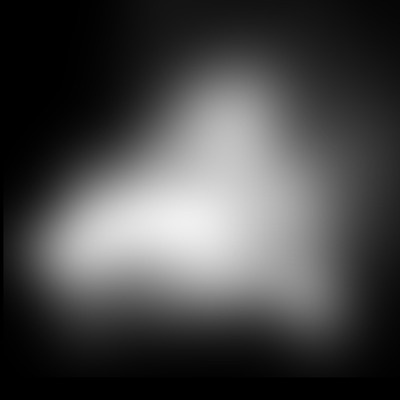} \\
    \rl{GoF 005} & \fc{\gw}{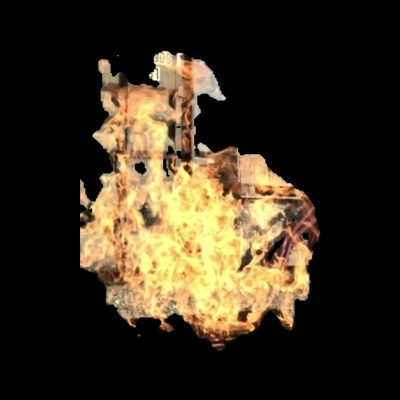} & \fc{\gw}{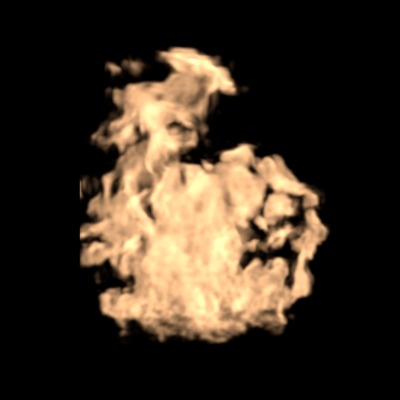} & \fc{\gw}{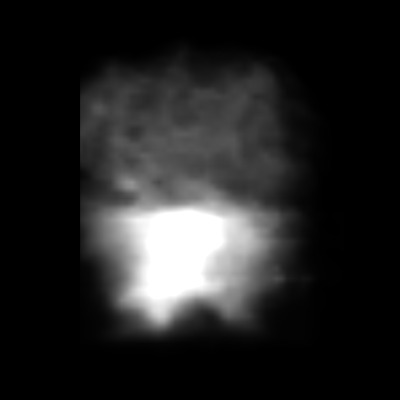} & \fc{\gw}{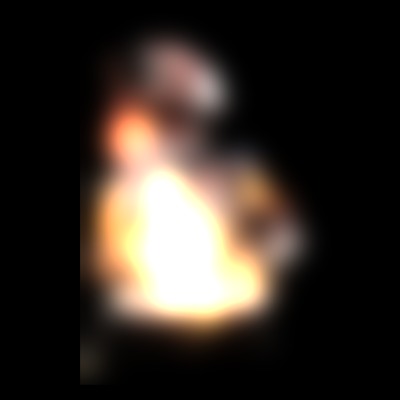} & \fc{\gw}{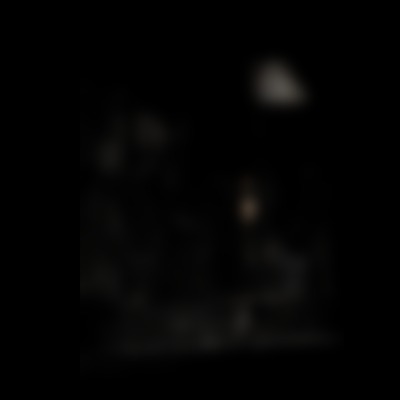} & \fc{\gw}{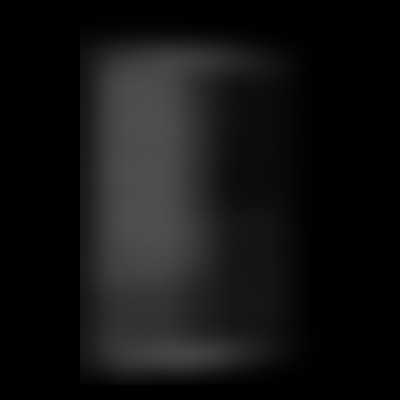} & \fc{\gw}{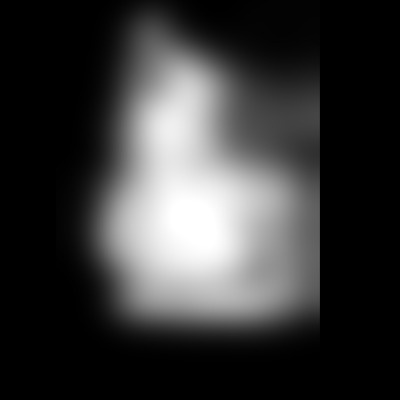} \\
    \rl{GoF 015} & \fc{\gw}{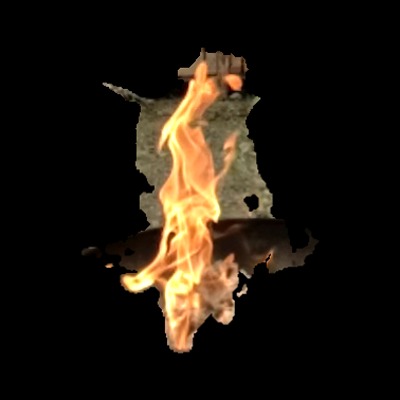} & \fc{\gw}{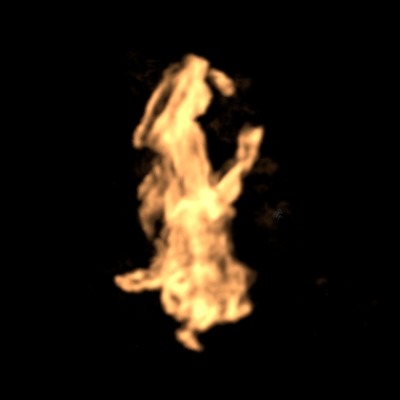} & \fc{\gw}{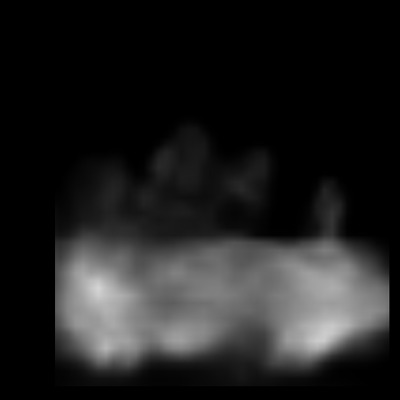} & \fc{\gw}{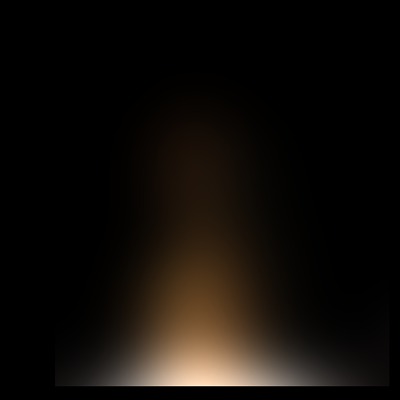} & \fc{\gw}{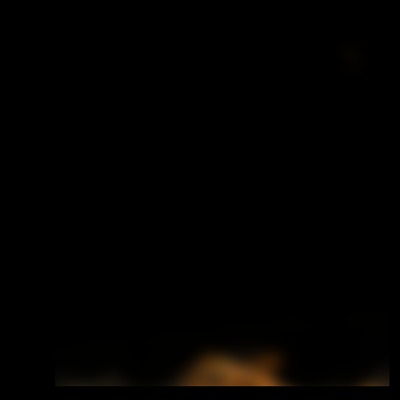} & \fc{\gw}{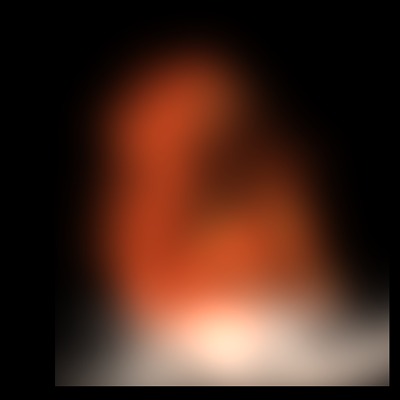} & \fc{\gw}{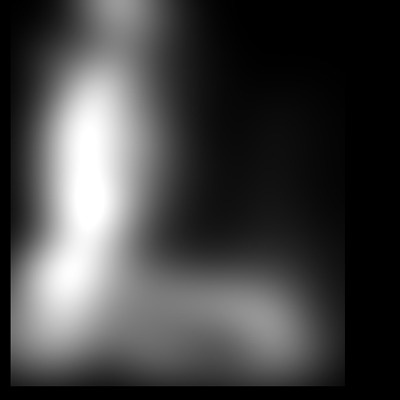} \\
    \rl{GoF 014} & \fc{\gw}{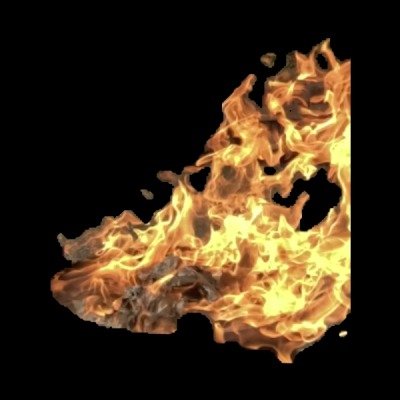} & \fc{\gw}{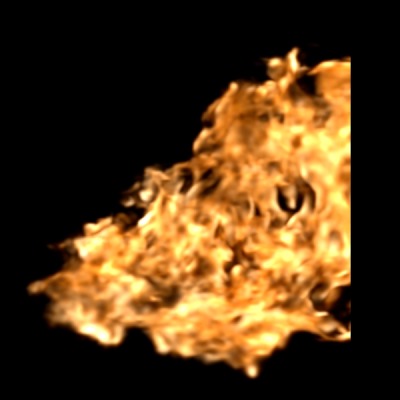} & \fc{\gw}{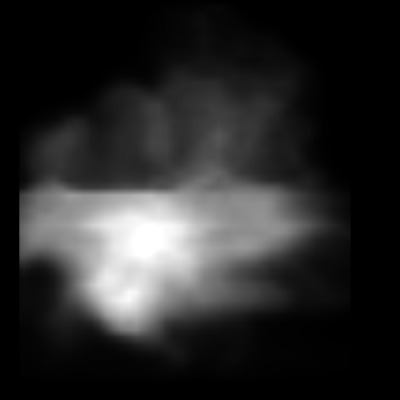} & \fc{\gw}{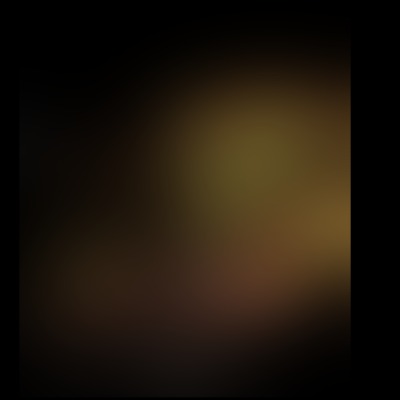} & \fc{\gw}{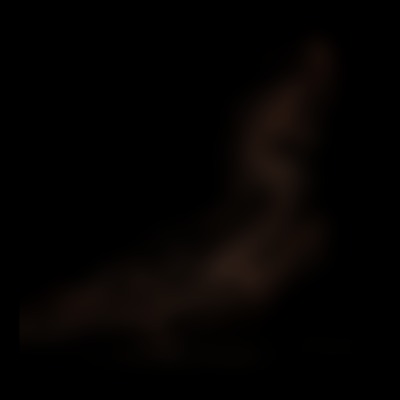} & \fc{\gw}{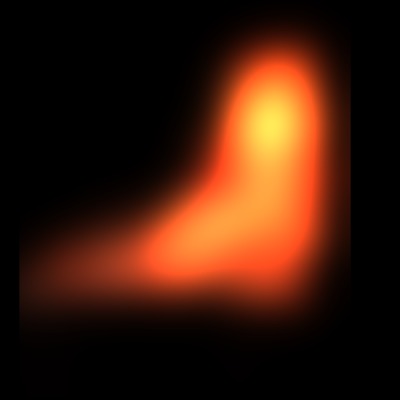} & \fc{\gw}{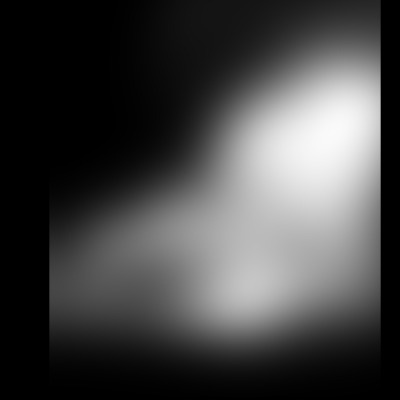} \\
    \rl{Mixkit 31352} & \fc{\gw}{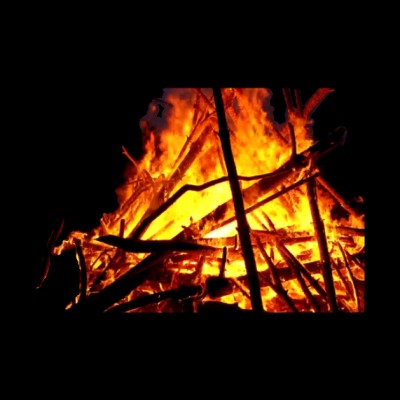} & \fc{\gw}{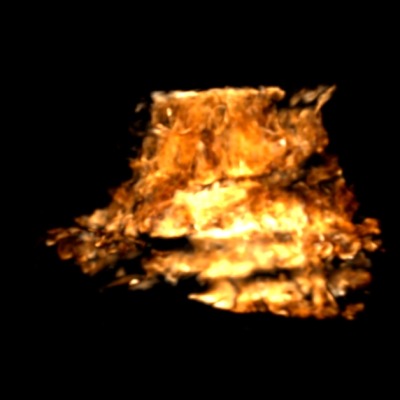} & \fc{\gw}{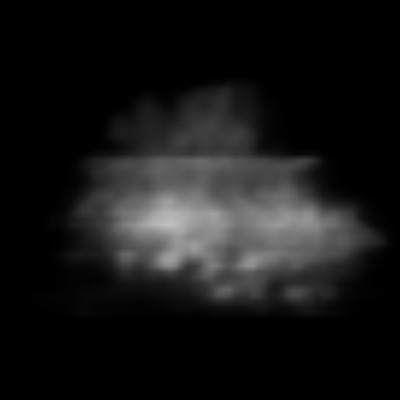} & \fc{\gw}{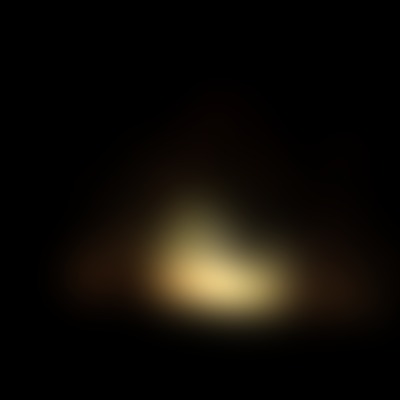} & \fc{\gw}{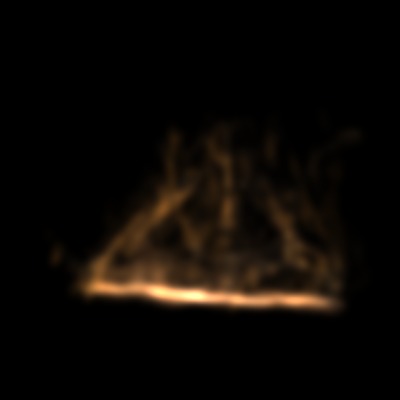} & \fc{\gw}{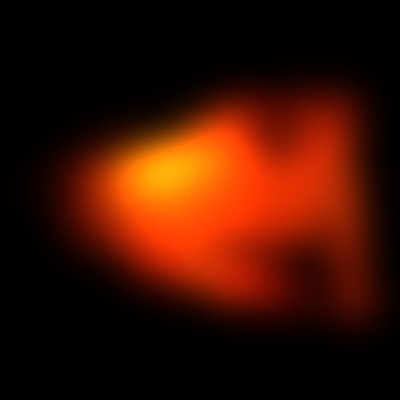} & \fc{\gw}{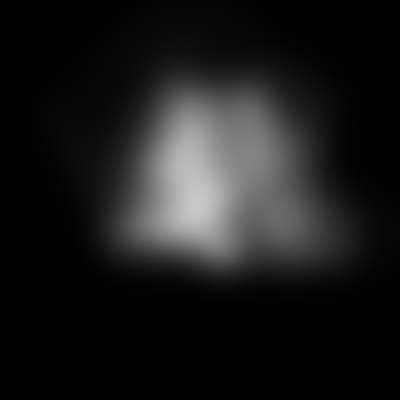} \\
    \rl{Mixkit 22799} & \fc{\gw}{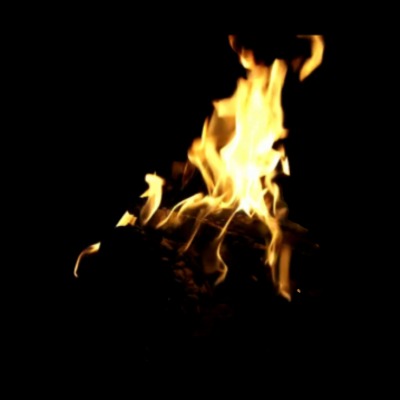} & \fc{\gw}{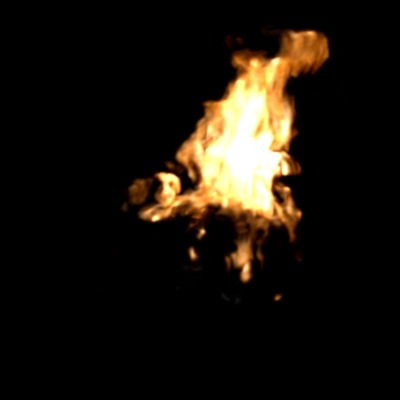} & \fc{\gw}{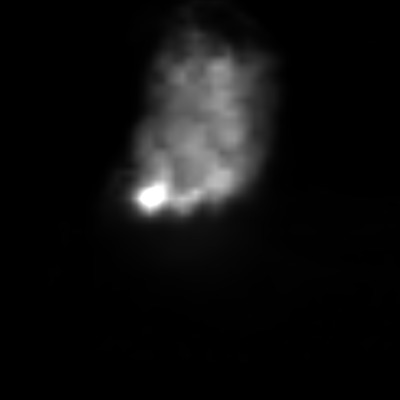} & \fc{\gw}{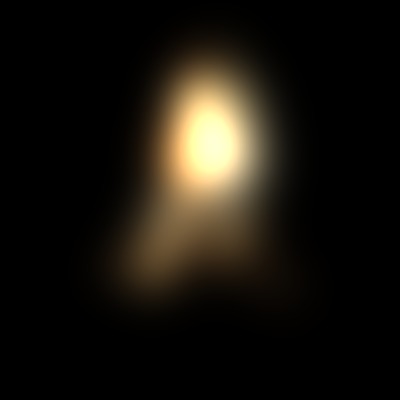} & \fc{\gw}{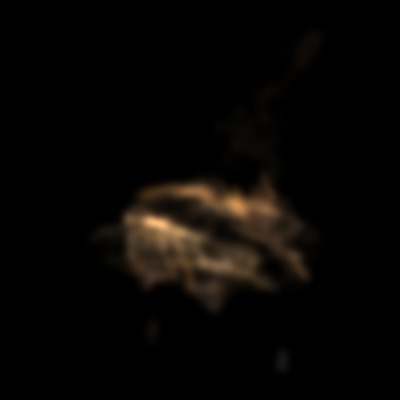} & \fc{\gw}{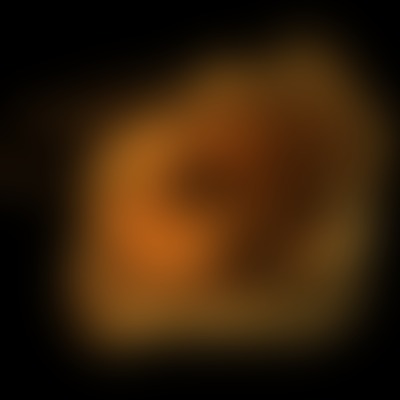} & \fc{\gw}{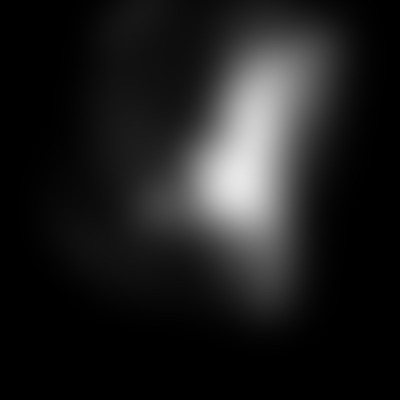} \\
  \end{tabular}
  \caption{\textbf{Held-out views of real fires} (GoF, frame 90). First four rows: the real frame and every method from a camera the method never saw. Last two rows: stock footage without a second camera, with the input frame first and every method seen $20^\circ$ to the right. Only \ours reconstructs flame tongues, while the baselines return blobs, cards or shells.} %
  \label{fig:gof_qual}
\end{figure*}

\subsection{Resimulation (Output 2)} %
\label{sec:resim}
This part turns the reconstruction into a simulation (Output 2). It improves the predicted source and estimates the solver parameters, so that a production solver can resimulate and edit the fire. %
\subsubsection{Recovering the hidden source}
\label{sec:source}
A simulation needs a source. The fire is fed inside the base, behind the flame, where no camera sees it (Fig.~\ref{fig:concept}c). %
\ours predicts the source fields together with the other fields. On real footage, this prediction can rely only on the base of the fire. %
To improve this estimate, we introduce a new step, back-drag. The flame carries the missing information: the fire's velocity brought it from the source a short time before.
Back-drag follows the predicted velocity backwards from each flame voxel into the source region (Fig.~\ref{fig:components}c). %
In frame $k$, every voxel with strong flame moves back for $K=6$ solver frames,
\begin{equation}
  \mathbf{x}^{(n+1)}=\mathbf{x}^{(n)}-\vu_k\big(\mathbf{x}^{(n)}\big)\,\Delta t/\Delta x,\quad n<K,
  \label{eq:drag}
\end{equation}
with $\Delta t$ one solver frame and $\Delta x$ the voxel size. It deposits its flame where its path enters the static source region $\Sigma$. %
Averaged over the $N$ frames of the video, the smoothed deposits give the flame source %
\begin{equation}
  s_f(\mathbf{y})=\frac{w(\mathbf{y})}{N}\sum_{k=1}^{N}\frac{(\mathcal{N}_\sigma*P_k)(\mathbf{y})}{(\mathcal{N}_\sigma*C_k)(\mathbf{y})},\qquad \mathbf{y}\in\Sigma, %
  \label{eq:source}
\end{equation}
with $P_k$ the sum and $C_k$ the number of deposits per voxel, $\mathcal{N}_\sigma$ a Gaussian of one voxel and $w$ a confidence per voxel. %
The voxel confidence is the share of frames whose source region covers $\mathbf{y}$, set to zero below one half. It is multiplied by the base confidence, the share of frames whose base mask covers its pixel (Fig.~\ref{fig:components}a,b). The sources $s_T$ and $s_\rho$ are dragged back the same way from the temperature $T_k$ and density $\rho_k$ of frame $k$. %
Inside this static source region, each source field takes the larger of the dragged and the decoded value. The dragged source can still have gaps where the field prediction does not fit. A fill step along the 2D optical flow of the video raises the source where more flame rises than the dragged source explains. %

\subsubsection{Parameters and resimulation}
\label{sec:params}
The solver parameters cannot be read off a video directly. %
A ridge regression, trained on our simulations, predicts them from the DINOv3 tokens and 2D motion statistics of the input frames (Supp.~Sec.~\ref{sec:supp_knobs}).
Real fires differ from simulated ones, so this prediction is only a starting point.
One video cannot separate parameters that act alike, such as buoyancy and time scale, which both set the rise speed, so we keep some at the solver's defaults (Supp.~Tab.~\ref{tab:supp_params}).

We then correct the prediction in an analysis-by-synthesis loop of five simulations.
For faster inference, they run in our GPU port of the production solver (Supp.~Sec.~\ref{sec:supp_solver}).
Each simulation is compared with 48 frames of footage and with the flame of the predicted 3D fields.
Three parameters each have a direct measurement. Flame height corrects the source strength, rise speed the time scale and the lean of the flame the wind.
Turbulence has no such measurement, so we read it from video features.
A frozen V-JEPA~2.1~\cite{murlabadia2026vjepa} encodes footage and simulation. A linear read-out, trained on simulations of our solver, turns their difference into a turbulence correction, scaled by the width of the predicted flame.
The loop takes about 5 minutes per clip on one GPU.
From its simulations we keep the one closest to the footage and fit the shader ramps, which map the simulated fields to colour and brightness, to one footage frame.
The production solver then simulates the fire with these parameters, either from the source alone or from the reconstructed fields as its initial state.

\begin{table}[h!]
  \centering\small
  \setlength{\tabcolsep}{2.5pt}
  \resizebox{\linewidth}{!}{\begin{tabular}{lcccccc}
    \toprule
    Method & IoU$\uparrow$ & IoU$_\text{flame}\uparrow$ & LPIPS$\downarrow$ & SSIM$\uparrow$ & KID$\times10^3\downarrow$ & Time\,[s]$\downarrow$ \\
    \midrule
    TRELLIS~\cite{xiang2025structured}   & \rankc{hmyellow!80!hmred}{0.366} & \rankc{hmyellow!80!hmred}{0.358} & \rankc{hmgreen!20!hmyellow}{0.461} & \rankc{hmyellow!80!hmred}{0.208} & \rankc{hmyellow!80!hmred}{207} & \rankc{hmgreen!20!hmyellow}{9.0} \\
    TRELLIS.2~\cite{xiang2026native}     & \rankc{hmyellow!0!hmred}{0.286} & \rankc{hmyellow!40!hmred}{0.280} & \rankc{hmyellow!0!hmred}{0.607} & \rankc{hmyellow!0!hmred}{0.082} & \rankc{hmgreen!60!hmyellow}{146} & \rankc{hmyellow!0!hmred}{88.7} \\ %
    SmokeSVD~\cite{li2026smokesvd}       & \rankc{hmgreen!20!hmyellow}{0.442} & \rankc{hmgreen!20!hmyellow}{0.397} & \rankc{hmyellow!40!hmred}{0.501} & \rankc{hmgreen!20!hmyellow}{0.217} & \rankc{hmyellow!40!hmred}{298} & \rankc{hmyellow!80!hmred}{9.2} \\
    SAM~3D~\cite{team2026sam}            & \rankc{hmgreen!60!hmyellow}{0.446} & \rankc{hmgreen!60!hmyellow}{0.411} & \rankc{hmgreen!60!hmyellow}{0.458} & \rankc{hmyellow!40!hmred}{0.192} & \rankc{hmgreen!20!hmyellow}{193} & \rankc{hmyellow!40!hmred}{19.6} \\ %
    Franz \etal~\cite{franz2023estimate} & \rankc{hmyellow!40!hmred}{0.301} & \rankc{hmyellow!0!hmred}{0.263} & \rankc{hmyellow!80!hmred}{0.472} & \rankc{hmgreen!60!hmyellow}{0.268} & \rankc{hmyellow!0!hmred}{317} & \rankc{hmgreen!100!hmyellow}{\textbf{3.0}} \\ %
    \ours (ours)                         & \rankc{hmgreen!100!hmyellow}{\textbf{0.634}} & \rankc{hmgreen!100!hmyellow}{\textbf{0.676}} & \rankc{hmgreen!100!hmyellow}{\textbf{0.349}} & \rankc{hmgreen!100!hmyellow}{\textbf{0.312}} & \rankc{hmgreen!100!hmyellow}{\textbf{60}} & \rankc{hmgreen!60!hmyellow}{7.1} \\ %
    \bottomrule
  \end{tabular}}
  \caption{\textbf{Real fires, held-out cameras} (GoF, 17 fires). Time: seconds per output frame
    (\ours: one window of ten frames divided by ten).} %
  \label{tab:gof}
\end{table}

\begin{figure}[h]
  \centering\setlength{\tabcolsep}{1pt}\renewcommand{\arraystretch}{0.5}
  \newcommand{\dw}{0.158\linewidth}
  \begin{tabular}{@{}cccccc@{}}
    \fc{\dw}{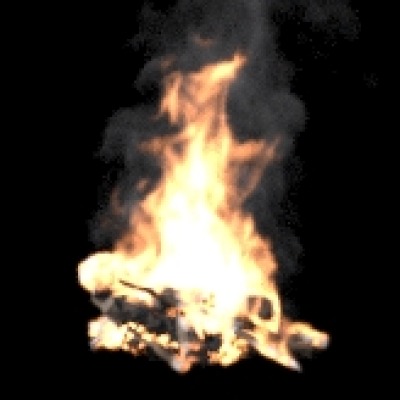} & \fc{\dw}{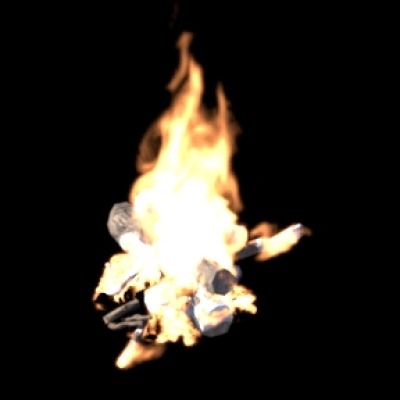} & \fc{\dw}{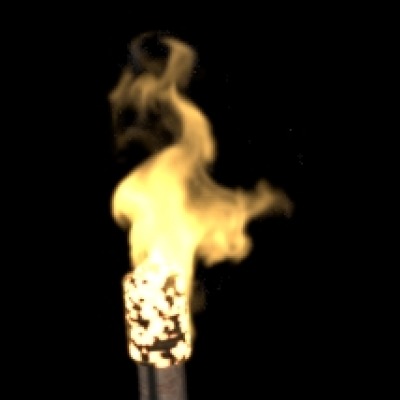} & \fc{\dw}{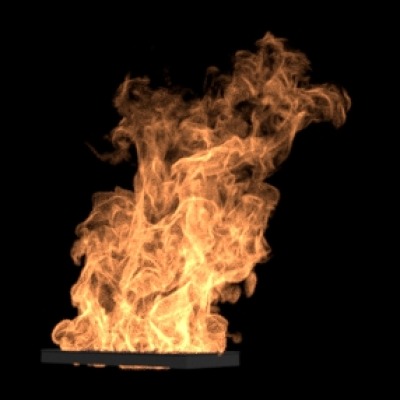} &
    \fc{\dw}{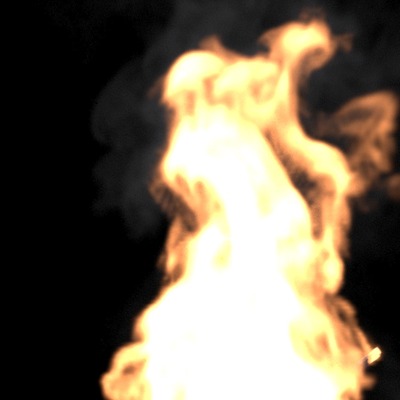} & \fc{\dw}{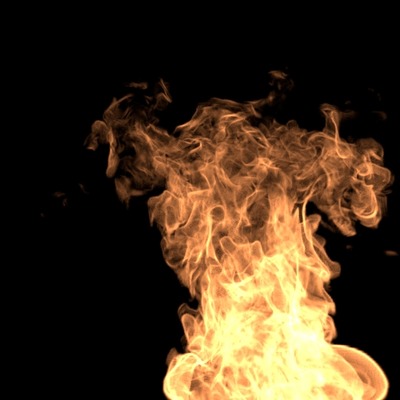} \\ %
    \scriptsize bonfire & \scriptsize low smoke & \scriptsize torch & \scriptsize gas & \scriptsize close-up & \scriptsize close-up \\
  \end{tabular}
  \caption{\textbf{Our dataset}: renders of the four fire families and two close-up camera sets (one fire each, selected by eye).}
  \label{fig:data}
\end{figure}

\section{Experiments}
\label{sec:experiments}

\paragraph{A dataset of simulated fires.}
\label{sec:data}
We build and release a dataset of production fire simulations with their solver fields, renders and flame, smoke and
base masks. It has 400 fires in four families (bonfires, bonfires with little smoke, torches, gas burners) with randomised source and solver parameters (Fig.~\ref{fig:data}, Supp.~Tab.~\ref{tab:supp_ranges}). %

\begin{figure}[h]
  \centering\setlength{\tabcolsep}{0pt}\renewcommand{\arraystretch}{0.4}
  \begin{tabular}{@{}r@{\hspace{2pt}}c@{}}
    \rotatebox{90}{\scriptsize GT} & \fc{0.93\linewidth}{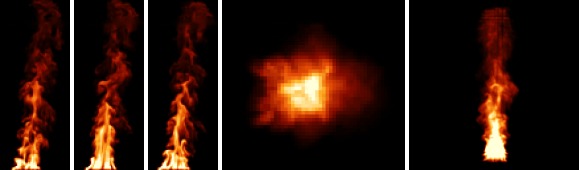} \\
    \rotatebox{90}{\scriptsize \ours} & \fc{0.93\linewidth}{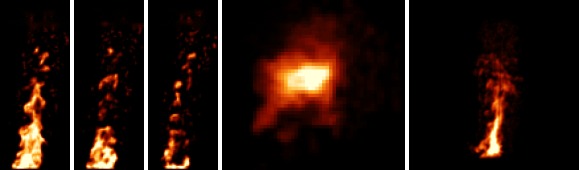} \\
    \rotatebox{90}{\scriptsize SmokeSVD} & \fc{0.93\linewidth}{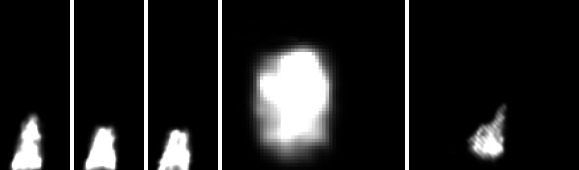} \\
  \end{tabular}
  \caption{\textbf{Fields against the true temperature} (VfxDB s0027, frame 72): three depth slices along the input ray, the top view and the view at $90^\circ$. SmokeSVD outputs density (grey).} %
  \label{fig:vfxdb}
\end{figure}
\vspace{-0.6em}

\paragraph{Evaluation.}
We test held-out views of real fires, 3D fields against production volumes, motion over time and resimulation. %
\emph{Gaussians on Fire} (GoF)~\cite{nazarenus2026gaussians} has 17 real fires filmed by three cameras. Every method receives
the middle camera and is scored on the two cameras it never sees (protocol in Supp.~Sec.~\ref{sec:supp_protocol}).
On \emph{VfxDB}~\cite{shu2026vfxdb}, 129 production fire volumes unseen by all methods, we render the input view and score
against the 3D temperature.
We compare with SmokeSVD~\cite{li2026smokesvd}, Franz \etal~\cite{franz2023estimate}, TRELLIS~\cite{xiang2025structured},
TRELLIS.2~\cite{xiang2026native} and SAM~3D~\cite{team2026sam}, all given the same frames and fire mask and placed at the same
fire position (Supp.~Sec.~\ref{sec:supp_protocol}).
Image metrics (IoU, LPIPS~\cite{zhang2018unreasonable}, SSIM, KID~\cite{binkowski2018demystifying}) are computed inside the
held-out fire mask.
In 3D, soft IoU measures how much the predicted and the true volume overlap. A smooth volume without flame structure can still score well on it. LSD3D, the log distance between the 3D power spectra, measures the
fine flame structure that blurring removes. It ignores position, so we report both, with the depth error for placement along the
input ray.
For motion, the behaviour distance $D$ compares height, width, lean, rise speed, flicker (the change of the flame area per frame) and optical flow with the real fire (Supp.~Sec.~\ref{sec:supp_behaviour}).

\subsection{Real fires: held-out views}
\label{sec:exp_gof}

Only \ours reconstructs flame tongues (Fig.~\ref{fig:gof_qual}, Fig.~\ref{fig:gof_fields}). %
The baselines fill a smooth grey density (SmokeSVD, Franz \etal) or return blobs and shells (TRELLIS, TRELLIS.2, SAM~3D). %
On GoF 014, where wind bends the fire, \ours reproduces the lean of the input frame. The learned prior adds flame tongues on the side that the input camera did not see.
On the stock footage (Fig.~\ref{fig:gof_qual}, last two rows), the reconstruction contains only the fire, without the logs or the background, also in the view $20^\circ$ to the side.
On the cameras it never saw, \ours performs best on every image metric and halves the KID compared to the next best baseline (Tab.~\ref{tab:gof}). %

\subsection{3D ground truth, motion and unseen fires}
\label{sec:exp_vfxdb}

\begin{table}[t]
  \centering\small
  \setlength{\tabcolsep}{3pt}
  \resizebox{\linewidth}{!}{\begin{tabular}{lcccc}
    \toprule
    Method & Soft IoU$\uparrow$ & Depth$\downarrow$ & LSD3D$\downarrow$ & Side IoU$\uparrow$ \\
    \midrule
    ground truth & 1.000 & 0.0 & 0.000 & 1.000 \\
    ground truth, held at frame 72 & 0.493 & 4.0 & 0.044 & -- \\
    \midrule
    TRELLIS~\cite{xiang2025structured}$^*$ & \rankc{hmyellow!40!hmred}{0.075} & \rankc{hmyellow!40!hmred}{25.1} & \rankc{hmyellow!40!hmred}{0.705} & \rankc{hmyellow!40!hmred}{0.146} \\
    TRELLIS.2~\cite{xiang2026native}$^*$ & \rankc{hmyellow!0!hmred}{0.020} & \rankc{hmyellow!0!hmred}{42.1} & \rankc{hmyellow!0!hmred}{1.043} & \rankc{hmyellow!0!hmred}{0.072} \\
    SmokeSVD~\cite{li2026smokesvd}$^*$ & \rankc{hmgreen!60!hmyellow}{0.226} & \rankc{hmgreen!20!hmyellow}{21.8} & \rankc{hmgreen!20!hmyellow}{0.482} & \rankc{hmyellow!80!hmred}{0.297} \\
    SAM~3D~\cite{team2026sam}$^*$ & \rankc{hmyellow!80!hmred}{0.142} & \rankc{hmgreen!60!hmyellow}{18.6} & \rankc{hmgreen!60!hmyellow}{0.397} & \rankc{hmgreen!60!hmyellow}{0.306} \\
    Franz \etal~\cite{franz2023estimate}$^*$ & \rankc{hmgreen!20!hmyellow}{0.160} & \rankc{hmyellow!80!hmred}{24.8} & \rankc{hmyellow!80!hmred}{0.520} & \rankc{hmgreen!20!hmyellow}{0.303} \\
    \ours (ours) & \rankc{hmgreen!100!hmyellow}{\textbf{0.261}} & \rankc{hmgreen!100!hmyellow}{\textbf{16.9}} & \rankc{hmgreen!100!hmyellow}{\textbf{0.335}} & \rankc{hmgreen!100!hmyellow}{\textbf{0.436}} \\ %
    \bottomrule
  \end{tabular}}  \vspace{-0.5em}
  \caption{\textbf{3D ground truth} (VfxDB, 129 sequences). Depth: per-ray distance between the depth distributions of each method and the truth, in voxels. Side IoU: image IoU at $45^\circ$, $90^\circ$
    and $180^\circ$ from the input camera. $^*$The method outputs density or emission, which we score.} %
  \label{tab:vfxdb}
\end{table}

On VfxDB, \ours scores best on all four 3D metrics (Tab.~\ref{tab:vfxdb}). %
Soft IoU is a strict score. Even the true volume, held still at one frame, overlaps the other frames only by about half (Tab.~\ref{tab:vfxdb}, second row). \ours reaches half of that from a single view, the highest of all methods.
SmokeSVD fills a smooth blob that soft IoU favours
(Fig.~\ref{fig:vfxdb}).
Trained on production simulations, our model knows what a fire looks like behind its silhouette and fills it as a solid volume
with flame tongues.
On s0027 (Fig.~\ref{fig:vfxdb}), the learned prior places the flame column at the right depth in all three slices. The structure stage keeps it a thin column over the full height, similar to the ground truth, also in the side view. %
Across VfxDB, the side views of \ours overlap the truth more than those of any baseline on every one of the 129 sequences (Tab.~\ref{tab:vfxdb}).

\begin{figure}[t]
  \centering\setlength{\tabcolsep}{0pt}\renewcommand{\arraystretch}{0.3}
  \newcommand{\tc}[1]{\makebox[0.17\linewidth]{\tiny #1}}
  \newcommand{\rl}[1]{\makebox[1.6em]{\rotatebox[origin=c]{90}{\tiny #1}}}\newcommand{\ri}[1]{\raisebox{-0.5\height}{\fc{0.85\linewidth}{#1}}} %
  \begin{tabular}{@{}c@{\hspace{2pt}}c@{}}
    & \tc{0\,s}\tc{0.25\,s}\tc{0.5\,s}\tc{0.75\,s}\tc{1\,s} \\
    \rl{\shortstack{real\\(front)}} & \ri{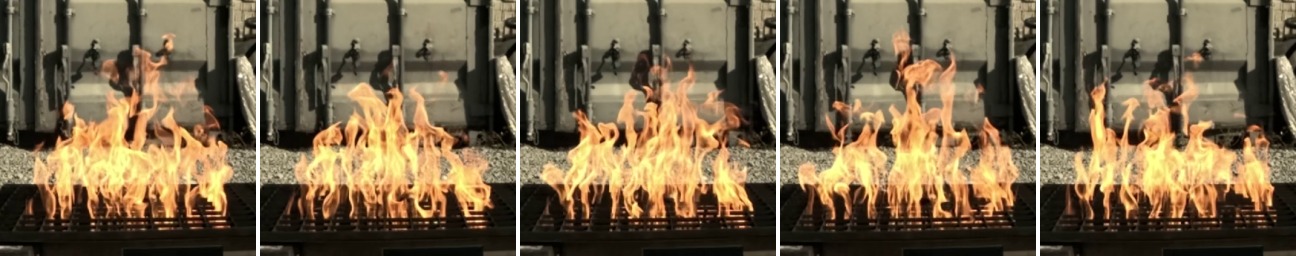} \\
    \rl{\shortstack{\ours\\(novel view)}} & \ri{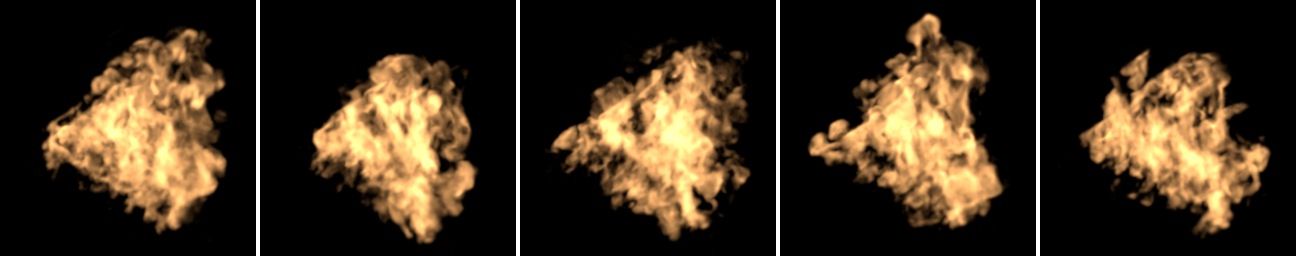} \\
    \rl{\shortstack{SmokeSVD\\(novel view)}} & \ri{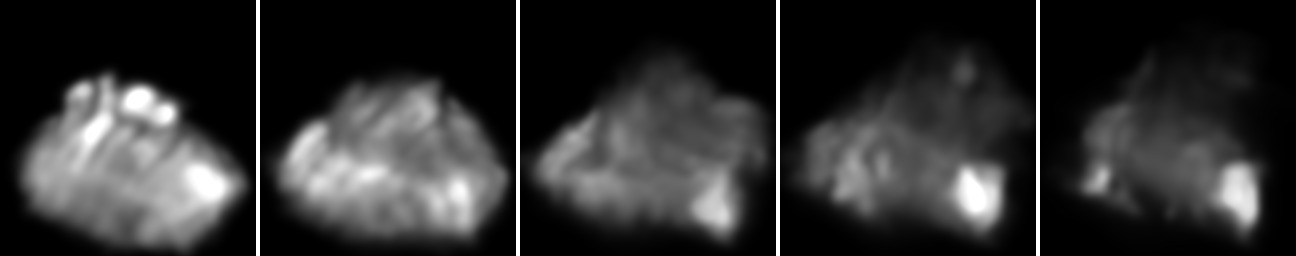} \\
    \rl{\shortstack{SAM~3D\\(novel view)}} & \ri{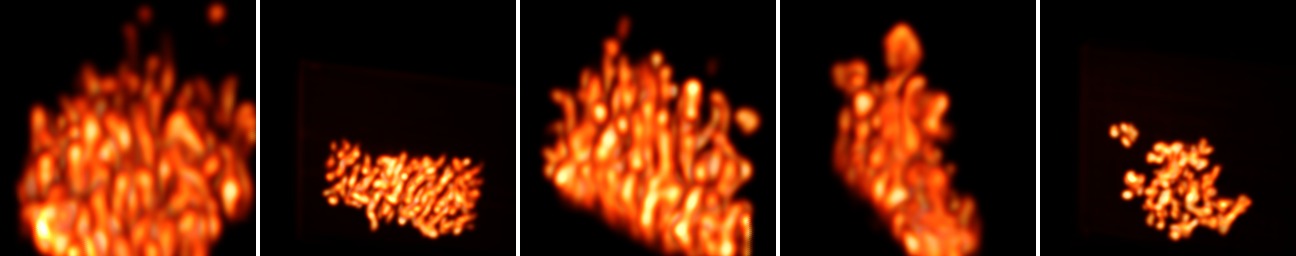} \\
  \end{tabular}
  \caption{\textbf{One second of a real fire from a novel view} (GoF 003), rendered from a view $42^\circ$ from the input camera and at least %
    $33^\circ$ from every camera. \ours keeps flame tongues in every frame. SmokeSVD (density) blurs into a grey blob and SAM~3D jumps
    between shapes. Other methods: Supp.~Fig.~\ref{fig:supp_gof_fields_all}.}
  \label{fig:gof_fields}
\end{figure}
\begin{table}[t]
  \centering\small
  \setlength{\tabcolsep}{3pt}
  \resizebox{\linewidth}{!}{\begin{tabular}{lccc}
    \toprule
    Method & GoF $D\downarrow$ & VfxDB $D\downarrow$ & VfxDB motion ($\to$1) \\
    \midrule
    real, first half \vs second half   & 0.84 & 0.38 & -- \\
    held still at one frame            & 5.13 & 3.44 & 0.00 \\
    \midrule
    TRELLIS~\cite{xiang2025structured}   & \rankc{hmgreen!60!hmyellow}{1.90} & \rankc{hmyellow!50!hmred}{3.79} & \rankc{hmgreen!20!hmyellow}{0.50} \\
    TRELLIS.2~\cite{xiang2026native}     & \rankc{hmyellow!80!hmred}{1.94} & \rankc{hmyellow!0!hmred}{6.12} & \rankc{hmyellow!40!hmred}{0.19} \\
    SmokeSVD~\cite{li2026smokesvd}       & \rankc{hmyellow!0!hmred}{3.46} & \rankc{hmgreen!0!hmyellow}{2.40} & \rankc{hmyellow!0!hmred}{0.15} \\
    SAM~3D~\cite{team2026sam}            & \rankc{hmgreen!20!hmyellow}{1.93} & \rankc{hmgreen!0!hmyellow}{2.40} & \rankc{hmgreen!60!hmyellow}{0.59} \\
    Franz \etal~\cite{franz2023estimate} & \rankc{hmyellow!40!hmred}{3.39} & \rankc{hmgreen!50!hmyellow}{1.85} & \rankc{hmyellow!80!hmred}{0.28} \\
    \ours (ours)                         & \rankc{hmgreen!100!hmyellow}{\textbf{1.02}} & \rankc{hmgreen!100!hmyellow}{\textbf{1.53}} & \rankc{hmgreen!100!hmyellow}{\textbf{0.94}} \\ %
    \bottomrule
  \end{tabular}}  \vspace{-0.5em}
  \caption{\textbf{Fire over time}. $D$: behaviour distance to the real fire (lower is closer). Motion: change of the
    3D field between frames relative to the ground truth (1 is right). Reference rows: two halves of the real video and one frame held still.}
  \label{tab:temporal}
\end{table}

\paragraph{Fire over time.}
Fig.~\ref{fig:gof_fields} shows the per-frame fields of a reconstructed fire.
\ours behaves most like the real fire on both datasets. On VfxDB, its 3D field keeps changing like the true one, while the baselines change far less %
(Tab.~\ref{tab:temporal}). %

\begin{figure}[h!]
  \centering\setlength{\tabcolsep}{1pt}\renewcommand{\arraystretch}{0.5}
  \newcommand{\ow}{0.117\linewidth}
  \begin{tabular}{@{}cc@{\hspace{2pt}}cc@{\hspace{2pt}}cc@{\hspace{2pt}}cc@{}}
    \multicolumn{2}{c}{\scriptsize match} & \multicolumn{2}{c}{\scriptsize burning pan} & \multicolumn{2}{c}{\scriptsize grease explosion} & \multicolumn{2}{c}{\scriptsize wildfire} \\
    \fc{\ow}{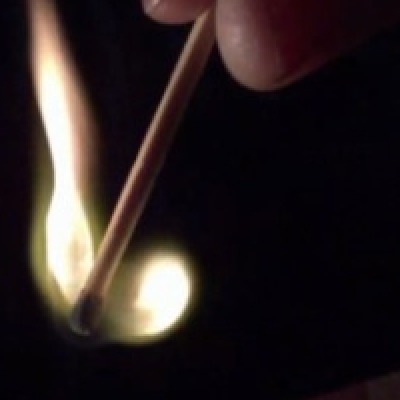} & \fc{\ow}{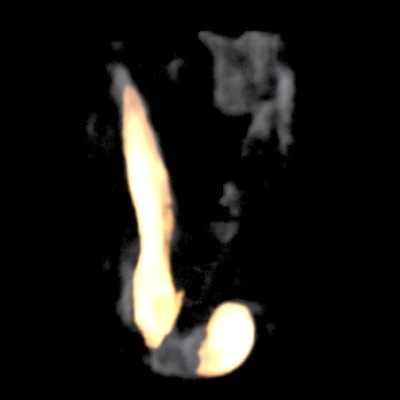} & \fc{\ow}{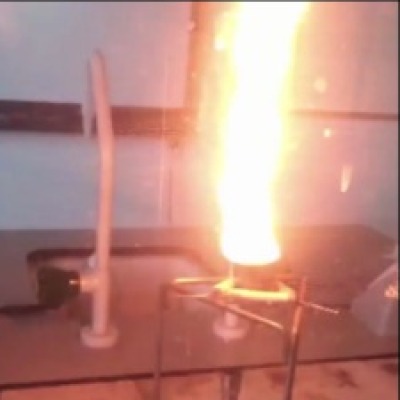} & \fc{\ow}{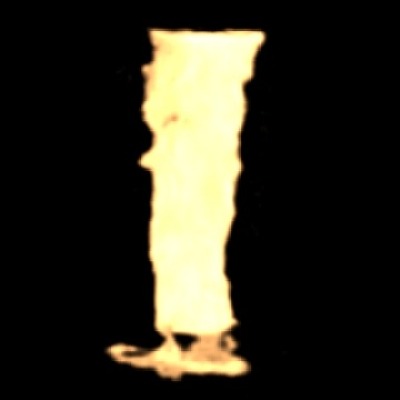} &
    \fc{\ow}{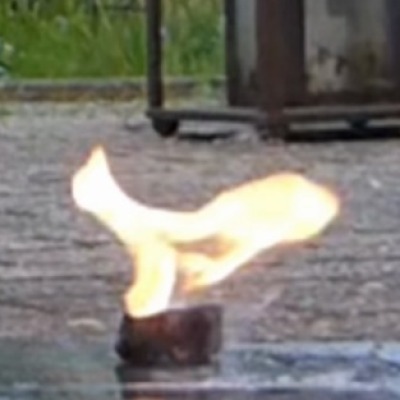} & \fc{\ow}{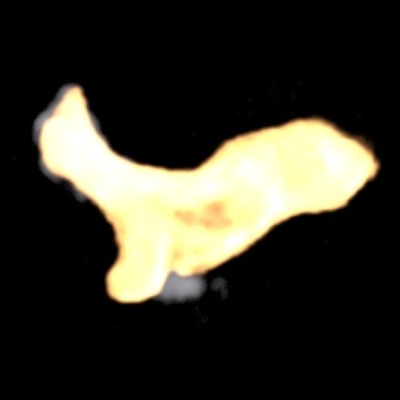} & \fc{\ow}{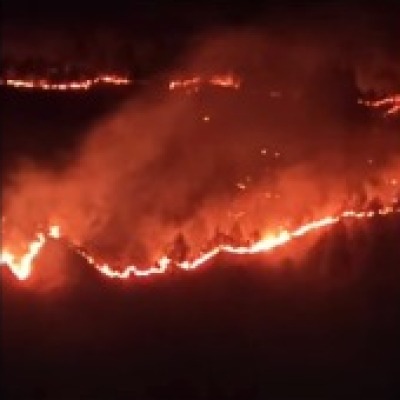} & \fc{\ow}{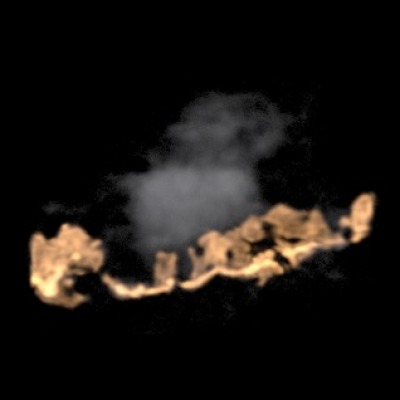} \\
  \end{tabular}
  \caption{\textbf{Fires outside the training range}, each as input frame and \ours from the input view (Wikimedia Commons).
    More in Supp.~Fig.~\ref{fig:supp_ood}.}
  \label{fig:ood}
\end{figure}

\paragraph{Fires outside the training range.}
\ours is trained on bonfires, torches and gas burners only, yet on other fires it still returns a plausible volume
(Fig.~\ref{fig:ood}). However, thin or distant flames, such as the match or the wildfire line, come out broken up in the side views (Supp.~Fig.~\ref{fig:supp_ood}). %

\begin{table}[h]
  \centering\small
  \setlength{\tabcolsep}{3pt}
  \resizebox{\linewidth}{!}{\begin{tabular}{lcccc}
    \toprule
    & \multicolumn{3}{c}{GoF (held-out views)} & VfxDB (3D) \\
    \cmidrule(lr){2-4}\cmidrule(lr){5-5}
    Variant & IoU$\uparrow$ & LPIPS$\downarrow$ & KID$\downarrow$ & Soft IoU$\uparrow$ \\
    \midrule
    \ours                           & \rankc{hmblue!90!white}{\textbf{0.634}} & \rankc{hmblue!70!white}{0.349} & \rankc{hmblue!90!white}{\textbf{60}} & \rankc{hmblue!90!white}{\textbf{0.256}} \\ %
    w/o render guidance             & \rankc{hmblue!50!white}{0.578} & \rankc{hmblue!30!white}{0.356} & \rankc{hmblue!30!white}{98} & \rankc{hmblue!70!white}{0.247} \\ %
    w/o masks in the lift           & \rankc{hmblue!70!white}{0.626} & \rankc{hmblue!50!white}{0.355} & \rankc{hmblue!70!white}{67} & \rankc{hmblue!50!white}{0.245} \\ %
    w/o structure stage             & \rankc{hmblue!30!white}{0.541} & \rankc{hmblue!90!white}{\textbf{0.321}} & \rankc{hmblue!10!white}{105} & \rankc{hmblue!10!white}{0.100} \\ %
    w/o image lift                  & \rankc{hmblue!10!white}{0.446} & \rankc{hmblue!10!white}{0.497} & \rankc{hmblue!70!white}{67} & \rankc{hmblue!30!white}{0.176} \\ %
    \bottomrule
  \end{tabular}}  \vspace{-0.5em}
  \caption{\textbf{Ablations} on all GoF fires and VfxDB rising flames (KID$\times10^3$).} %
  \label{tab:ablation}
\end{table}

\subsection{Ablations}
\label{sec:ablation}

Tab.~\ref{tab:ablation} removes one part of our pipeline at a time. %
Without render guidance the held-out views of GoF lose overlap and realism. %
Without the structure stage, the cells fill the whole hull of the mask along the ray. The flame becomes wider and blurred. Inside the mask, this blur scores a slightly better LPIPS, but IoU, KID and the 3D overlap drop. %
Without the image lift, the model no longer knows where the fire is in 3D. Its held-out views drop to the level of the
baselines.
The masks in the lift change these scores little. Their main effect is a better placed base (Supp.~Tab.~\ref{tab:supp_masklift}). %

\subsection{Resimulation}
\label{sec:exp_resim}

\begin{figure}[h] %
  \centering\setlength{\tabcolsep}{1pt}\renewcommand{\arraystretch}{0.5}
  \newcommand{\rw}{0.193\linewidth}
  \begin{tabular}{@{}ccccc@{}}
    \scriptsize footage, 0.5\,s & \scriptsize footage, 1\,s & \scriptsize ours, 0.5\,s & \scriptsize ours, 1\,s & \scriptsize ours, 2\,s \\ %
    \fc{\rw}{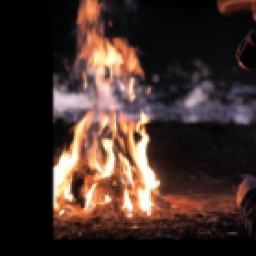} & \fc{\rw}{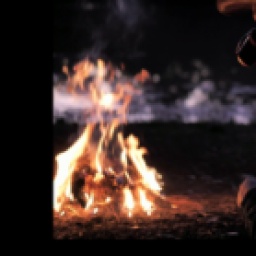} & \fc{\rw}{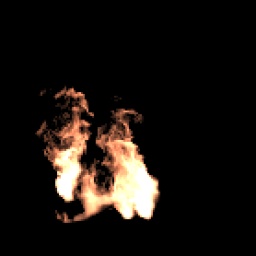} & \fc{\rw}{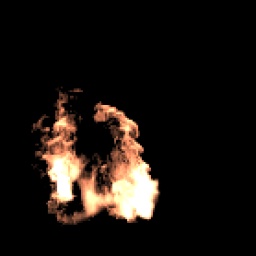} & \fc{\rw}{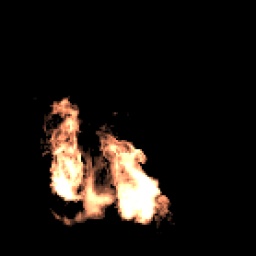} \\
    \fc{\rw}{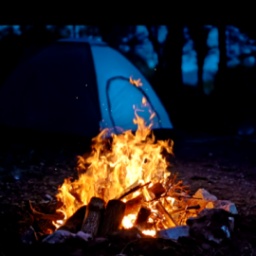} & \fc{\rw}{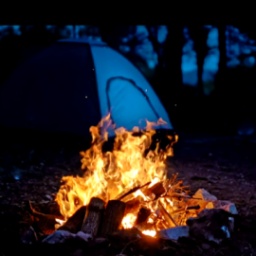} & \fc{\rw}{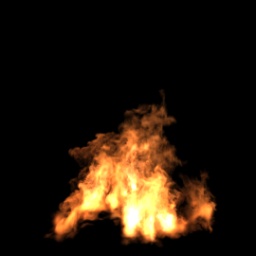} & \fc{\rw}{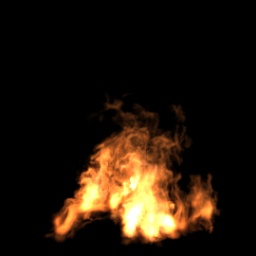} & \fc{\rw}{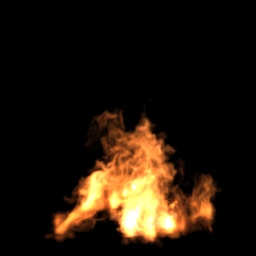} \\
    \fc{\rw}{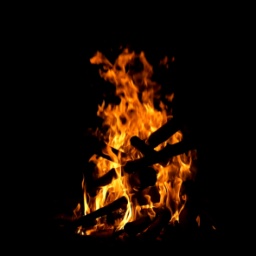} & \fc{\rw}{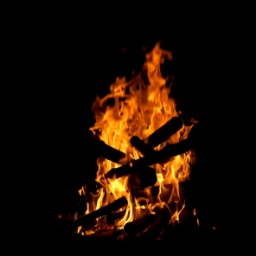} & \fc{\rw}{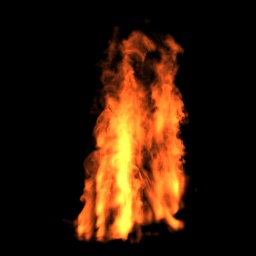} & \fc{\rw}{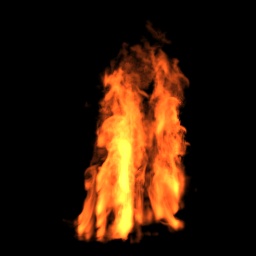} & \fc{\rw}{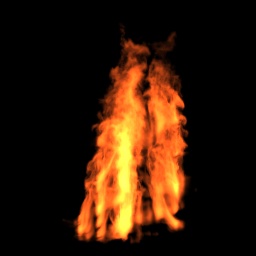} \\
  \end{tabular}
  \caption{\textbf{Resimulation of stock footage} (Mixkit 514, 47311, 45676). Our resimulation output without any editing, seen from the input camera. Times are footage time.}
  \label{fig:resim}
\end{figure}

\begin{figure}[h!]
  \centering\setlength{\tabcolsep}{1pt}\renewcommand{\arraystretch}{0.5}
  \newcommand{\aw}{0.23\linewidth}\newcommand{\al}[1]{\makebox[1em]{\rotatebox[origin=c]{90}{\scriptsize #1}}}\newcommand{\ai}[1]{\raisebox{-0.5\height}{\fc{\aw}{#1}}} %
  \begin{tabular}{@{}ccccc@{}}
    \al{new scene} & \ai{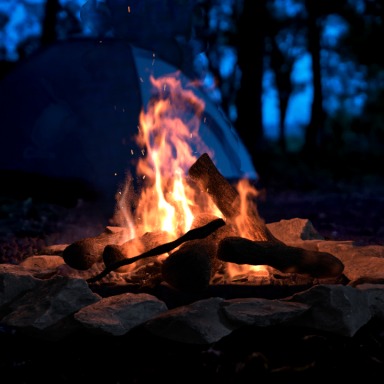} & \ai{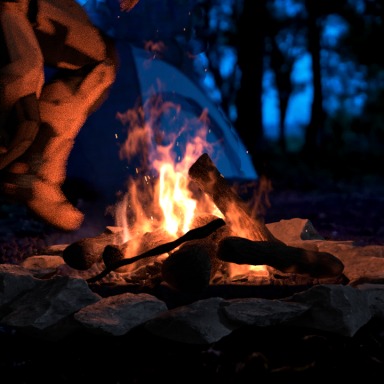} & \ai{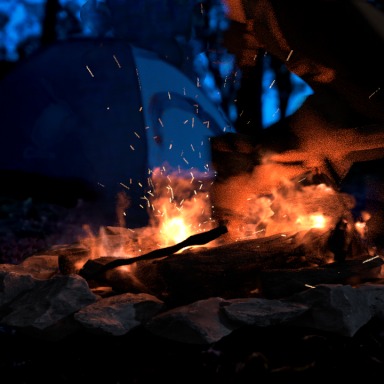} & \ai{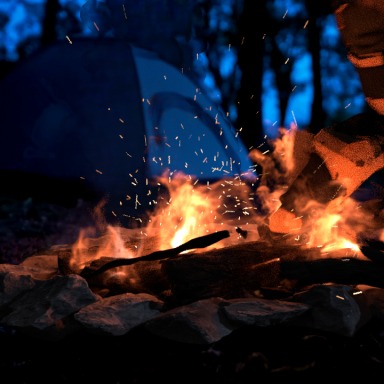} \\\noalign{\vskip 2pt} %
    \al{fireball} & \ai{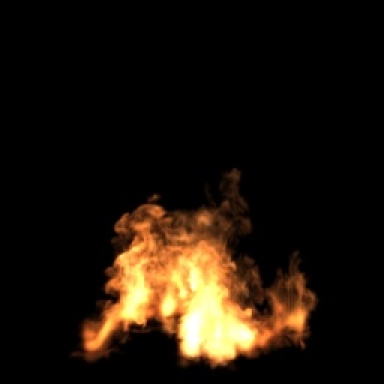} & \ai{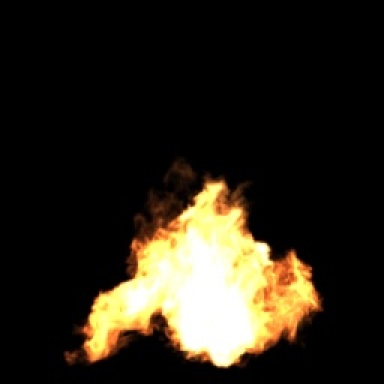} & \ai{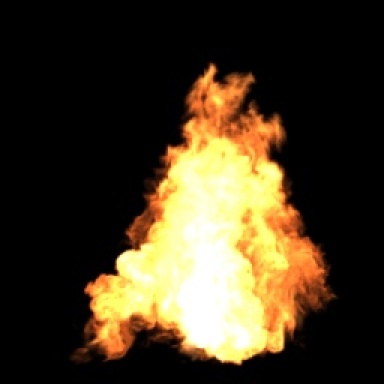} & \ai{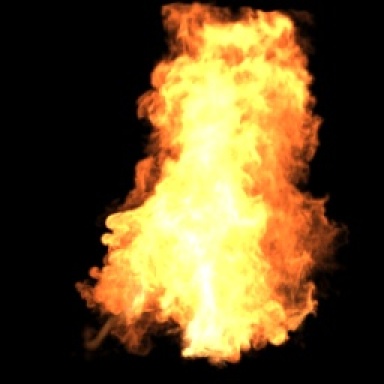} \\\noalign{\vskip 2pt}
    \al{purple} & \ai{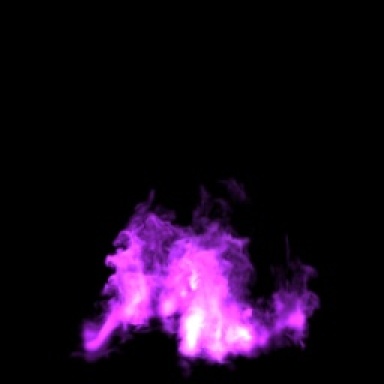} & \ai{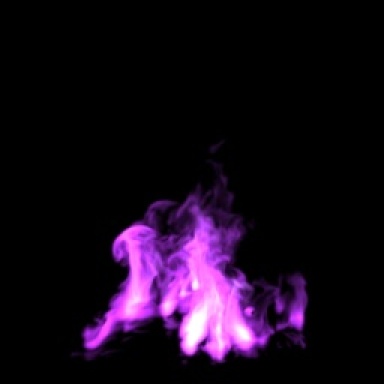} & \ai{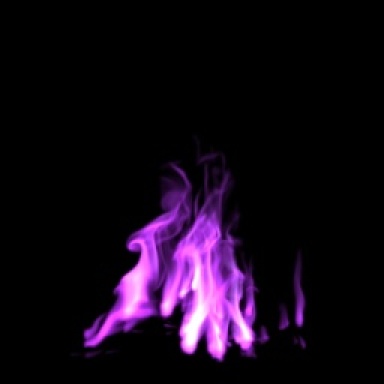} & \ai{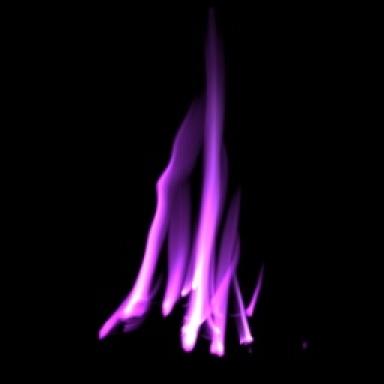} \\
  \end{tabular}
  \caption{\textbf{Using and editing the recovered fire.} Top: VFX. A person runs through the resimulated bonfire (Mixkit 47818) in a new scene. Middle: a fireball, made by adding flame source to the resimulation (Mixkit 47311). Bottom: easy edits of the fire with a new shader colour, more viscosity and less turbulence.}
  \label{fig:artist}
\end{figure}

Fig.~\ref{fig:resim} shows resimulations of stock footage: the solver runs from the recovered source with the parameters estimated from each video. %
For faster inference, the resimulations shown here run in our GPU port of Sec.~\ref{sec:resim}.
Each one starts from an empty volume with a short preroll, so the whole fire grows from the source alone.
Smoke above the flame is simulated along with the fire (Supp.~Fig.~\ref{fig:smoke}).
The exported fields and solver parameters can be used as they are or changed in the production solver: an artist can add wind
or an explosion, or strengthen or weaken the source.
Because the output consists of plain fields, it can be adapted freely. A production usually takes its geometry from other departments, places the recovered fields on these assets and simulates at high resolution, as in the visual effects (VFX) shot of Fig.~\ref{fig:artist}. %

\begin{figure}[h]
  \centering
  \newcommand{\gw}{0.155\linewidth}\setlength{\tabcolsep}{1pt}\renewcommand{\arraystretch}{0.5}
  \begin{tabular}{@{}ccc@{\hspace{3pt}}!{\color{black!40}\vrule width 0.4pt}@{\hspace{3pt}}ccc@{}}
    \multicolumn{3}{c}{\scriptsize 0.25\,s} & \multicolumn{3}{c}{\scriptsize 0.5\,s} \\ %
    \arrayrulecolor{black!30}\cmidrule(lr){1-3}\cmidrule(lr){4-6}\arrayrulecolor{black}
    \scriptsize footage & \scriptsize ours & \scriptsize SmokeSVD & \scriptsize footage & \scriptsize ours & \scriptsize SmokeSVD \\
    \fc{\gw}{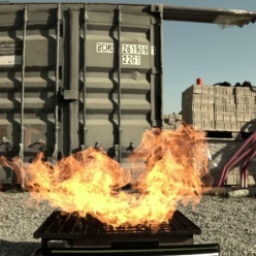} & \fc{\gw}{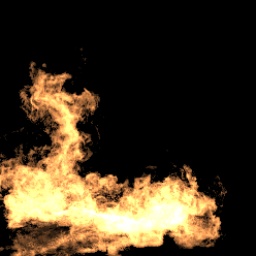} & \fc{\gw}{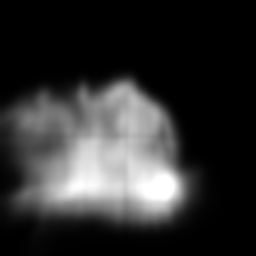} & \fc{\gw}{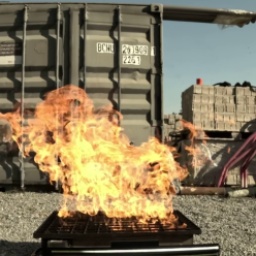} & \fc{\gw}{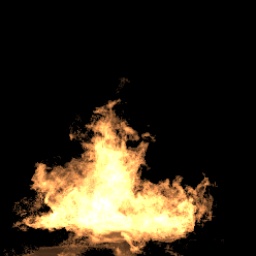} & \fc{\gw}{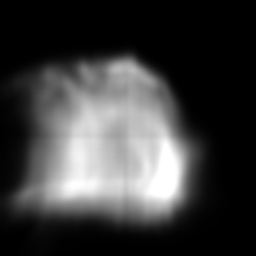} \\
    \fc{\gw}{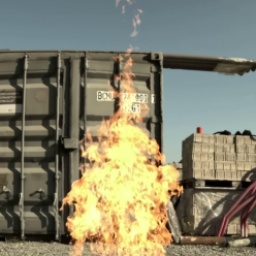} & \fc{\gw}{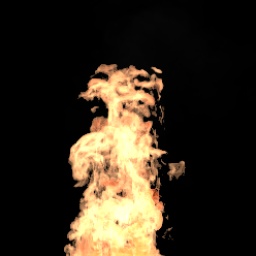} & \fc{\gw}{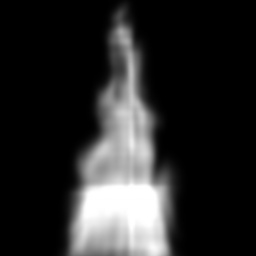} & \fc{\gw}{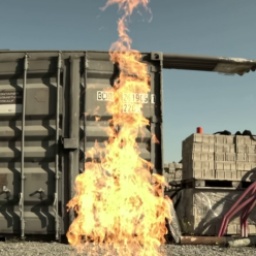} & \fc{\gw}{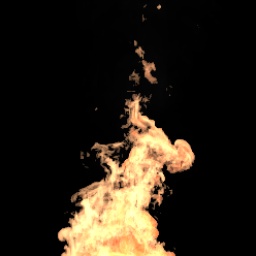} & \fc{\gw}{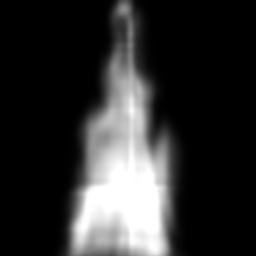} \\
    \fc{\gw}{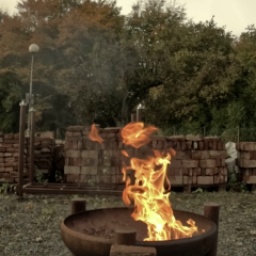} & \fc{\gw}{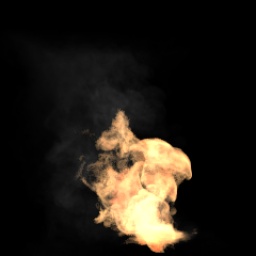} & \fc{\gw}{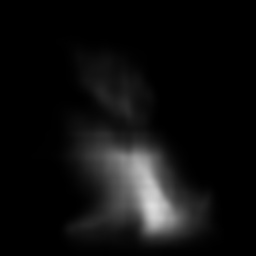} & \fc{\gw}{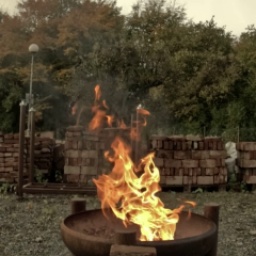} & \fc{\gw}{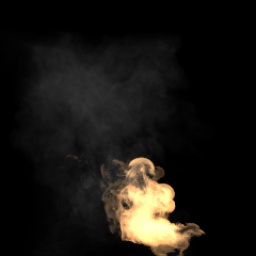} & \fc{\gw}{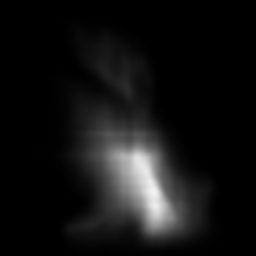} \\
  \end{tabular}
  \caption{\textbf{Resimulation from a real fire} (GoF 001, 004, 008), seen from the input view 0.25\,s and 0.5\,s after the first input frame.} %
  \label{fig:resim_svd}
\end{figure}

No previous single-video method produces a simulation, so we compare with the closest available baseline, SmokeSVD advected with its own velocity (Tab.~\ref{tab:resim_svd}, Fig.~\ref{fig:resim_svd}).
A turbulent fire cannot be predicted frame by frame, so besides the overlap we judge how the fire moves, with $D$ on the held-out cameras (first row: the footage against itself).
On GoF, our resimulation is closer to the footage in behaviour than SmokeSVD on all 17 fires.
SmokeSVD holds the blurred shape of its first frame and hardly flickers.
\ours starts from the source alone and keeps moving like the fire, with the best behaviour distance, flicker and LPIPS.

\begin{table}[h]
  \centering\small
  \setlength{\tabcolsep}{3pt}
  \resizebox{\linewidth}{!}{\begin{tabular}{lcccc}
    \toprule
    & LPIPS$\downarrow$ & $D$, held-out$\downarrow$ & \multicolumn{2}{c}{flicker$\rightarrow1$} \\
    \cmidrule(lr){2-2}\cmidrule(lr){3-3}\cmidrule(lr){4-5}
    Resimulation & 0--0.25\,s & 0--0.5\,s & 0--0.25\,s & 0.25--0.5\,s \\
    \midrule
    footage \vs footage            & -- & 0.92 & 1 & 1 \\ %
    SmokeSVD, velocity of the first frame & \rankc{hmgreen!0!hmyellow}{0.454} & \rankc{hmyellow!0!hmred}{4.21} & \rankc{hmyellow!0!hmred}{0.08} & \rankc{hmyellow!0!hmred}{0.03} \\
    SmokeSVD, mean velocity        & \rankc{hmyellow!0!hmred}{0.473} & \rankc{hmgreen!0!hmyellow}{3.62} & \rankc{hmgreen!0!hmyellow}{0.11} & \rankc{hmgreen!0!hmyellow}{0.05} \\
    \ours, resimulation           & \rankc{hmgreen!100!hmyellow}{\textbf{0.365}} & \rankc{hmgreen!100!hmyellow}{\textbf{1.91}} & \rankc{hmgreen!100!hmyellow}{\textbf{0.57}} & \rankc{hmgreen!100!hmyellow}{\textbf{0.53}} \\ %
    \bottomrule
  \end{tabular}}  \vspace{-0.5em}
  \caption{\textbf{Resimulation on GoF} (17 fires, first 0.5\,s, seen by \ours at quarter speed). %
    SmokeSVD ships no resimulation, so we run its own advection step forward with its velocity and inflow held fixed. The footage row covers 0.5\,s, against 1\,s in Tab.~\ref{tab:temporal}.}
  \label{tab:resim_svd}
\end{table}

\vspace{-0.4em}\section{Limitations and Conclusion}
\label{sec:conclusion}

\paragraph{Limitations.}
The colour and brightness of the reconstruction do not match the footage exactly. The guidance renderer uses one fixed colour ramp and does not model the colour curve of the camera.
Depth along the input ray comes from the learned prior, so a wrong depth estimate gives the volume a layered look.
The resimulation currently handles rising fires with a static source, not moving sources such as gas torches.
To stay fast, the parameters are refined by analysis by synthesis with only five simulations. A differentiable solver could fit them more closely.
Outside the training range the results stay plausible but lose quality (Fig.~\ref{fig:ood}). Smoke is recovered less well than the flame.

\paragraph{Conclusion.}
\ours reconstructs fire from a single video better than all previous smoke reconstruction and image-to-3D methods we compared.
It is the first method that also returns the source and the solver parameters.
The fire can therefore be rendered from novel views, resimulated and directed in a production solver.
Artists can change it with the tools they already use.
One video of a real fire is enough to start a production simulation.
Future work can improve the depth along the input ray and extend the resimulation to moving sources.

\begin{section}{Acknowledgements}
    \label{sec:acknowledgements}

    This work has been supported by the Deutsche Forschungsgemeinschaft (DFG) – EXC number 2064/1 – Project number 390727645 and SFB 1233, TP 2, Project number 276693517, and by the IMPRS-IS.
    We thank SideFX for sponsoring Houdini licences, and Josh Karlin, Nicole Abernethy and Judith Crow (SideFX) for their support.
    Tobias Sautter thanks Lea Reiss for support, patience and love.
\end{section}

{
    \small
    \bibliographystyle{ieeenat_fullname}
    \bibliography{refs} %
}

\clearpage
\setcounter{page}{1}
\maketitlesupplementary
\appendix
\noindent\textbf{Contents.}
\ref{sec:supp_impl}~Implementation details, p.~\pageref{sec:supp_impl};
\ref{sec:supp_knobs}~Solver parameters from the footage, p.~\pageref{sec:supp_knobs};
\ref{sec:supp_solver}~GPU solver, p.~\pageref{sec:supp_solver};
\ref{sec:supp_data}~Dataset details, p.~\pageref{sec:supp_data};
\ref{sec:supp_protocol}~Evaluation protocol, p.~\pageref{sec:supp_protocol};
\ref{sec:supp_results}~Further reconstruction results, p.~\pageref{sec:supp_results};
\ref{sec:supp_net}~Network, sampling and resimulation, p.~\pageref{sec:supp_net}.

We see this work as a first step: it opens single-view reconstruction to flame, beyond the smoke of earlier methods, and to resimulation in production solvers.

\paragraph{What is new.}
Each stage of \ours is new for fire.
The training data are 400 simulations of a production solver with their solver fields, renders and masks (Sec.~\ref{sec:supp_data}); no released dataset holds the solver states of fires.
The reconstruction generates solver fields, not a surface or a smoke density.
Its render guidance splats emitted light, so the gradient reaches every voxel on a ray; its structure stage is trained with side silhouettes, which penalise depth the camera cannot see; presence logits keep empty space at exactly zero.
Back-drag recovers the source, which no camera sees, by dragging the flame back along the predicted velocity.
The solver parameters are estimated from the motion in the video and refined by analysis by synthesis in the solver.
The result is a solver state that can be resimulated and edited (Sec.~\ref{sec:exp_resim}).

\paragraph{Baselines and data.}
We found no single-view fire method with released code, so no fire baseline can be run; we compare with the closest single-view smoke methods and with image-to-3D generators (Sec.~\ref{sec:supp_protocol}).
No other method returns a source or solver parameters, so the parameters are checked on simulations, where the true values are known (Fig.~\ref{fig:supp_regress}).
Real fire footage with synchronized cameras is rare: GoF, with three, is the only released set we found and the only real data on which a held-out view checks the depth and the side of a reconstruction.
We use all 17 of its fires.

\renewcommand{\topfraction}{0.9}\renewcommand{\dbltopfraction}{0.9}\renewcommand{\textfraction}{0.07}
\renewcommand{\floatpagefraction}{0.5}\renewcommand{\dblfloatpagefraction}{0.5}\setcounter{topnumber}{3}\setcounter{dbltopnumber}{3}
\begin{table*}[t]
  \centering\small
  \setlength{\tabcolsep}{4pt}
  \begin{tabular}{@{}llp{6.4cm}lll@{}}
    \toprule
    Symbol & Name & What it does & Unit & Dataset range & Set by \\
    \midrule
    \multicolumn{6}{@{}l}{\emph{Source}} \\
    $\psi$ & source region & signed distance of the region where the source acts, given to the solver & field & -- & model \\
    $\Sigma$ & static source region & voxels that the back-drag fills, shared by all frames of the clip & field & -- & back-drag \\
    $s_f$ & flame source & flame injected per voxel inside the source region & field & -- & back-drag \\
    $s_T$ & temperature source & temperature the solver pulls each source voxel towards & field & -- & back-drag \\
    $s_\rho$ & density source & smoke density injected per voxel & field & -- & back-drag \\
    -- & flame source strength & multiplies $s_f$; a stronger source gives a taller, brighter flame & knob & 0.30--1.59 & loop \\
    -- & source temperature & multiplies $s_T$ & knob & 0.51--1.09 & regression \\
    -- & source density & multiplies $s_\rho$ & knob & 0.00--1.20 & regression \\
    -- & source velocity & multiplies the velocity injected at the source & knob & 0.27--5.00 & regression \\
    \midrule
    \multicolumn{6}{@{}l}{\emph{Solver}} \\
    -- & time scale & speed of simulated time; one solver frame is $\Delta t=$ time scale$/24$\,s & factor & 0.51--1.99 & loop \\
    -- & flame lifetime & time a flame value of 1 takes to burn out & s & 1.11--3.20 & fixed (2.5) \\
    -- & cooling rate & how fast the temperature decays to zero & knob & 0.20--0.79 & regression \\
    -- & expansion & outward flow from the flame; the gas expands as it burns & knob & 0.80--1.40 & regression \\
    -- & buoyancy scale & multiplies the lift of hot gas & knob & 0.20--1.00$^b$ & fixed (1) \\
    -- & turbulence & strength of the curl-noise force on the velocity & knob & 0.10--2.00 & loop \\
    -- & swirl size & size of the largest noise swirls & scene units & 1.04--5.98 & loop \\
    -- & pulse length & how fast the noise changes; larger is slower & knob & 0.03--0.50 & regression \\
    -- & grain, levels & amplitude ratio and number of noise octaves & knob & 0.75, 5$^c$ & fixed$^a$ \\
    -- & wind & passive wind, added during advection only & knob & 0.00--3.85 & loop \\
    -- & dissipation & share of smoke removed every 1/24\,s & share & 0.05--0.10 & regression \\
    -- & viscosity & blur of the velocity field & knob & 0.05--0.20 & fixed$^d$ \\ %
    -- & temperature diffusion & blur of the temperature field & knob & 0.00--0.20 & regression \\
    -- & disturbance, shredding & small-scale noise on the velocity & -- & off$^c$ & fixed (off) \\
    \bottomrule
  \end{tabular}
  \caption{\textbf{Source and solver parameters} of the resimulation. Dataset range: minimum to maximum over the 400 simulated fires
    (Tab.~\ref{tab:supp_ranges}). Unit: knob, a solver parameter without a physical unit; field, a volume on the $256^3$ grid.
    Set by: model, decoded by the field autoencoder (Sec.~\ref{sec:vae}); back-drag, Sec.~\ref{sec:source}; regression, the ridge
    regression on the footage, kept fixed; loop, corrected in the analysis-by-synthesis loop (Sec.~\ref{sec:params}), started from the regression;
    fixed, one value for every clip. $^a$In the resimulation, grain 0.75; the number of levels, 2 to 4, follows the swirl size.
    $^b$Torch fires only; the other families use 1. $^c$Value of the bonfire scenes.
    $^d$Viscosity is a fixed solver setting and is not fitted.} %
  \label{tab:supp_params}
\end{table*}

\section{Implementation details}
\label{sec:supp_impl}
Tab.~\ref{tab:supp_params} lists the source and solver parameters of the resimulation. %
\begin{table*}[t]
  \centering\footnotesize
  \setlength{\tabcolsep}{2.5pt}\newcommand{\Rg}{\raggedright}
  \begin{tabular}{@{}p{1.75cm}lp{3.25cm}p{1.15cm}p{1.75cm}p{1.45cm}p{0.95cm}cp{1.45cm}cc@{}}
    \toprule
    \Rg Network & Params & \Rg Layers and channels & \Rg Init & \Rg Training data & \Rg Loss & \Rg Epochs & Batch & \Rg Optimiser, lr & GPU h & \shortstack{Steps /\\$\alpha$ / $\omega$} \tabularnewline
    \midrule
    \Rg field autoencoder & 3.0M & \Rg sparse 3D conv., 32 / 64 / 128 channels, $256^3\to64^3$, latent 16, 10 in / 13 out & \Rg fine-tuned & \Rg 4 families, 360 fires, 6.7k & \Rg $L_1$, CE, KL & 3 & 1 & \Rg AdamW, $2{\cdot}10^{-4}$ & 1.0 & -- \tabularnewline
    \Rg velocity head $H_u$ & 0.45M & \Rg 2 sparse residual blocks, 64 channels, at $128^3$ & \Rg scratch & \Rg 4 families, 360 fires, 9.4k & \Rg $L_1$, $L_2$, speed $L_1$ & 4 & 2 & \Rg AdamW, $3{\cdot}10^{-4}$ & 0.9 & -- \tabularnewline
    \Rg occupancy autoencoder & 6.5M & \Rg 3D conv., 32 / 64 / 128 channels, $32^3\to8^3\times8$ & \Rg scratch & \Rg 3 families (no gas burners), 270 fires, 4.0k & \Rg BCE, Dice, KL & 30 & 16 & \Rg AdamW, $10^{-3}$ & -- & -- \tabularnewline %
    \Rg structure transformer & 29.3M & \Rg 12 blocks, width 384, 6 heads, 512 tokens & \Rg fine-tuned & \Rg 4 families, 360 fires, 15.0k & \Rg $\Lc_\text{struct}$ & 4 & 16 & \Rg AdamW, $5{\cdot}10^{-5}$ & 0.4 & 12 / 3 / 1 \tabularnewline
    \Rg latent U-Net & 21.4M & \Rg sparse 3D conv.\ U-Net, 128 channels at $64^3$, 256 at $32^3$, 2 attention layers across frames at $32^3$ & \Rg fine-tuned & \Rg 4 families, 360 fires, 15.0k & \Rg $\Lc_\text{flow}$, BCE & 8 + 7 & 2 & \Rg AdamW, $10^{-4}$ & 10.2 & 15 / 4 / 3 \tabularnewline
    \Rg mask model (SAM~3) & 1.3M & \Rg LoRA rank 8 on every ViT block + FPN head, flame, smoke, base and union, 1008\,px & \Rg SAM~3 & \Rg 4 families, 360 fires, 84.6k & \Rg BCE, Dice & \Rg 12k steps & 8 & \Rg AdamW, $2{\cdot}10^{-4}$ & 6.4 & -- \tabularnewline
    \Rg parameter regressor & 20.7k & \Rg ridge per class and parameter, $\lambda=10$, on 397 features; logistic class head & \Rg -- & \Rg 4 families, 400 fires, 9.2k & \Rg ridge & -- & -- & \Rg closed form & CPU & -- \tabularnewline
    \bottomrule
  \end{tabular}
  \caption{\textbf{Trained networks of \ours.} Fine-tuned: initialised from an earlier version of the same network. Values of the last training stage
    (latent U-Net: its last two stages, 8 and 7 epochs), GPU hours on one RTX~4090; CE / BCE: cross-entropy, KL: Kullback-Leibler term; training data as families, fires and samples, and sampling as steps, time shift $\alpha$ and guidance $\omega$.}
  \label{tab:supp_hyper}
\end{table*}

\paragraph{Field autoencoder.}
The field autoencoder is trained with $L_1$ losses on the fields, cross-entropy losses on the source region, the subdivision and the presence of each cell, and a small KL term. %
On held-out fires it reconstructs the active fields at 30.1 to 33.6\,dB PSNR, the flame with IoU 0.84 to 0.93 and the source region with IoU %
0.93 to 0.96, depending on the fire family.

\paragraph{Camera and image lift.}
Footage comes without a camera, so every clip is reconstructed as seen by one fixed camera, the medoid of the training cameras.
The fire sits in a box in front of this camera. A box scale $\beta$ enlarges the box edge by $1/\beta$ and keeps its floor.
It is set per clip from the masks alone, as the largest value for which the %
masked fire of the last frame stays inside the image of the box. A GoF fire uses the smallest value over its windows. Training uses three box scales.
The model also reads the size of the source, the longest side of the emitter in scene units. For footage it is set to a fixed value close to the %
median of the training bonfires.

A frozen DINOv3 ViT-S/16~\cite{simeoni2025dinov} encodes the masked $512^2$ frame into $32^2$ tokens with 384 channels.
Each stage reduces them to 128 channels, $F'$, with its own $1{\times}1$ convolution and learned positional map. %
Each active cell $j$ with centre $\vp_j$ is projected into the camera at the pixel $\pi(\vp_j)$ and depth $\delta_j$. It samples $F'$ and a small image $G$ %
of the frame and its masks at that pixel and adds
\begin{equation}
  \mathbf{h}_j=\mathrm{MLP}\big(\big[F'(\pi(\vp_j))\,\nu_j,\;G(\pi(\vp_j))\,\nu_j,\;\nu_j,\;\gamma(\vp_j,\delta_j-\bar\delta)\big]\big)
  \label{eq:lift}
\end{equation}
to its features. Here $\nu_j$ is 1 inside the camera frustum and 0 outside, $\gamma$ is a Fourier encoding with four frequencies, and
$\bar\delta$ is the mean depth of the cells of the fire.

\paragraph{Flow matching.}
Both flow models regress the velocity $\boldsymbol\epsilon-\vz_0$, %
$\Lc_\text{flow}=\mathbb E_{t,\vz_0,\boldsymbol\epsilon}\|v_\theta(\vz_t,t,\cond)-(\boldsymbol\epsilon-\vz_0)\|^2$,
with time shifted by $\mathcal S_\alpha(u)=\alpha u/(1+(\alpha-1)u)$.
The condition $\cond$ is dropped with probability 0.1 in training, which gives classifier-free guidance $v_\omega=v_\varnothing+\omega(v_\cond-v_\varnothing)$.

\paragraph{Structure stage.}
An occupancy autoencoder compresses the $32^3$ occupancy of the visible fire to an $8^3\times8$ latent.
The transformer of~\cite{li2026pixald} generates it, with 12 blocks of self-attention over the 512 tokens, 3D rotary
encoding~\cite{su2024roformer} and adaLN~\cite{peebles2023scalable}.
The lift is evaluated at the sub-cells of each token and added to its input; the mean token and the source size enter the adaLN conditioning. %
Tokens that hold the source region get five times the weight in $\Lc_\text{flow}$. Sampling uses 12 steps with $\alpha=3$ and $\omega=1$. %

\paragraph{Latent stage.}
The children of the occupied cells, grown by one cell, form the $64^3$ cell set.
A sparse convolutional U-Net generates their latents, with FiLM conditioning on time, the global token, the source size and the position of the frame in the window.
The lift is added at $64^3$, with the tokens upsampled under guidance of $G$, and at $32^3$.
The loss is $\Lc_\text{flow}$ weighted per cell by its content (flame, smoke, base) plus a binary cross-entropy on existence.
For half of the training pairs at the original box scale, the occupied cells come from an earlier structure model instead of the ground truth, as at test time.
Sampling uses 15 steps with $\alpha=4$ and $\omega=3$.
The model for windows of ten frames has attention layers across the frames of a window. %
Tab.~\ref{tab:supp_hyper} gives the training of every network. %

\paragraph{Render guidance.}
Guidance acts at the sampling steps with $t_i\in(0.3,0.8]$.
There the velocity gives the clean estimate $\hat\vz_0=\vz_{t_i}-t_i v$ and the noise estimate $\hat{\boldsymbol\epsilon}=\vz_{t_i}+(1-t_i)v$.
We decode $\hat\vz_0$, render it through the input camera, edit it with four gradient steps and continue with
$\vz_{t_{i+1}}=(1-t_{i+1})\,\hat\vz_0+t_{i+1}\,\hat{\boldsymbol\epsilon}$. The network weights stay fixed, and the last step runs unguided.
DPS~\cite{chung2023diffusion} instead back-propagates through the network to the noisy sample. %
Each voxel emits its flame $\phi_j$ times a colour ramp of $0.55\,T_j+0.55\min(\phi_j,1.2)$, with temperature $T_j$.
The rendered image is $1-\exp(-a\,Q)$ for the splatted emission $Q$; the exposure $a$ per colour channel is a gain, optimised with the latent,
times a white balance set from the colour percentiles of the frame.
The guidance loss is
\begin{equation}
  \Lc_\text{guide}=\Lc_1+0.5\,\Lc_\text{sil}+10\,\Lc_\text{smoke}+\Lc_\text{up}.
\end{equation}
$\Lc_1$ is a multi-scale $L_1$ distance to the frame times the flame mask, normalised by its mean.
$\Lc_\text{sil}$ is one minus the soft IoU of the render brightness and the flame mask.
$\Lc_\text{smoke}$ matches the smoke opacity of the density to the smoke mask outside the flame. %
$\Lc_\text{up}$ pulls the depth centre of the flame in each height bin towards one straight line through the bottom of the flame,
with a small lean shared by the clip.
Each step moves $\hat\vz_0$ by 0.03 along the gradient divided by its root mean square.
During guidance the decoder keeps every voxel, so that gradients also reach voxels that its presence gates would remove.

\paragraph{Mask model.}
The mask model is SAM~3 with LoRA adapters and a new head with four sigmoid outputs: flame, smoke, base and their union. %
The labels are the soft alpha values of the render passes of Sec.~\ref{sec:supp_dataset}, with the union as the maximum of the three. %
Each training frame is composited onto an environment plate and varied in exposure, white balance, blur, noise, crop and mirroring. %
The loss is a binary cross-entropy plus a Dice term per output. %
The same model gives the input masks of every method and the reference masks of the held-out cameras, the same for every method. %

\section{Solver parameters from the footage}
\label{sec:supp_knobs}
The ridge regression of Sec.~\ref{sec:params} reads DINOv3~\cite{simeoni2025dinov} features of the last frame and optical-flow and mask %
statistics over ten frames. A logistic head picks the fire class, and one ridge per class and parameter predicts the value.
The regressor applied to footage is trained on all 400 simulated fires.
In a 10-fold cross-validation by fire, it lowers the median absolute error against the median of the training fires of the predicted class
from 0.240 to 0.128 for the time scale, from 0.170 to 0.099 for turbulence and from 0.161 to 0.108 for the flame source strength. %

\section{GPU solver}
\label{sec:supp_solver}
Our GPU port of the production solver follows the set-up of the dataset scenes in passive wind, floor height, the temperature source and where turbulence acts.
The port is written in PyTorch on a collocated grid and keeps the step order of the production solver within each substep: sources, %
combustion (the flame burns down over its lifespan and sets a target divergence from the expansion), cooling and temperature diffusion,
buoyancy and curl-noise turbulence, a pressure projection with a closed floor, and semi-Lagrangian advection of velocity, flame, temperature and density.
The port is written for speed; the parameter loop runs it forward only and takes no gradients through it, so it could equally run the production solver, at the cost of time. %

\section{Dataset details}
\label{sec:supp_data}
\label{sec:supp_dataset}
Tab.~\ref{tab:supp_ranges} lists the randomised settings and Tab.~\ref{tab:supp_data} the scene set-up of each family. %
\begin{table}[t]
  \centering\footnotesize %
  \setlength{\tabcolsep}{3pt}
  \begin{tabular}{lcccc}
    \toprule
    Parameter & bonfire & low smoke & torch & gas \\
    \midrule
    flame source strength & 0.50--1.30 & 0.51--1.29 & 0.30--1.00 & 1.12--1.59 \\ %
    flame lifetime & 1.73--3.19 & 1.71--3.20 & 1.51--2.99 & 1.11--2.85 \\
    cooling rate & 0.30--0.69 & 0.30--0.69 & 0.20--0.79 & 0.40--0.50 \\
    turbulence & 0.20--0.80 & 0.22--0.79 & 0.10--0.69 & 1.01--2.00 \\
    swirl size & 3.09--5.97 & 3.01--5.98 & 1.04--3.99 & 2.02--3.94 \\
    pulse length & 0.03--0.10 & 0.03--0.10 & 0.03--0.10 & 0.10--0.50 \\
    expansion & 0.80--1.40 & 0.80--1.38 & 0.80--1.39 & 1.00 \\
    dissipation & 0.05--0.10 & 0.05--0.10 & 0.05--0.10 & 0.05--0.10 \\
    viscosity & 0.05--0.15 & 0.05--0.15 & 0.05--0.20 & 0.15 \\
    temp.\ diffusion & 0.00--0.10 & 0.00--0.10 & 0.00--0.20 & 0.00 \\
    buoyancy scale & -- & -- & 0.20--1.00 & -- \\
    wind & 0.03--2.47 & 0.00--2.49 & 0.00--2.50 & 0.02--3.85 \\
    time scale & 1.00--1.99 & 1.00--1.99 & 0.80--1.49 & 0.51--1.97 \\
    source temperature & 0.70--0.99 & 0.70--1.00 & 0.51--0.99 & 0.70--1.09 \\
    source density & 0.60--1.20 & 0.00 & 0.02--1.00 & 0.00 \\
    source velocity & 1.00--5.00 & 1.01--4.93 & 0.27--0.99 & 2.00 \\
    focal length (mm) & 35--55 & 35--55 & 35--55 & 35--55 \\ %
    \bottomrule
  \end{tabular}
  \caption{\textbf{Randomised simulation settings}: range over the 100 fires of each family, as simulated (solver and source parameter values; one value: fixed). The source shape is randomised per family as well (bonfire: number, size and orientation of the logs; torch: tube height and radius; gas: burner size).} %
  \label{tab:supp_ranges}
\end{table}

\begin{table*}[t]
  \centering\footnotesize %
  \setlength{\tabcolsep}{4pt}
  \begin{tabular}{@{}l*{4}{>{\centering\arraybackslash}p{3.05cm}}@{}}
    \toprule
     & bonfire & low smoke & torch & gas \\
    \midrule
    source geometry & logs, 50--500 sticks & as bonfire & tube, radius 0.25--0.75, height 0.25--1.5 & burner, 6--10 $\times$ 3--5 \\
    emitted & flame, heat, smoke, velocity & flame, heat, velocity & flame, heat, smoke, velocity & flame, heat, velocity \\
    added forces & wind & wind & wind, buoyancy & wind, second large-scale turbulence \\
    turbulence levels & 5 & 5 & 5 & 3 \\
    voxel size & 0.07--0.13 & 0.07--0.12 & 0.05 & 0.055--0.065 \\
    field cube edge, median (range) & 19.6 (9.9--35.1) & 10.3 (6.8--19.7) & 11.9 (6.6--18.4) & 20.9 (12.9--41.4) \\
    \bottomrule
  \end{tabular}
  \caption{\textbf{Scene set up per family.} Lengths in scene units; every family has 100 fires of 250 frames and 15 standard cameras.
    Ranges of the solver and source settings are in Tab.~\ref{tab:supp_ranges}.}
  \label{tab:supp_data}
\end{table*}

\paragraph{Source and solver.}
The source geometry is built procedurally per fire: logs and sticks for the bonfire and low-smoke families, a tube for the torch, a flat
burner for the gas family. Noise on the source surface sets where flame, heat, smoke and velocity are emitted; the result is rasterised
into source volumes that feed the solver. The sparse smoke and fire solver of the production package runs 250 frames at 24 frames per second with
two to three substeps per frame. The voxel size is set once per fire (Tab.~\ref{tab:supp_data}); for the bonfire and low-smoke families
it grows with the size of the source.

\paragraph{Cameras.}
Each fire has 15 standard cameras. A camera sits on a random point of a dome around the fire: the sphere has twice the longest edge of the
fire's bounding box as radius and is cut at the ground and at 1.5 times that edge above it. It looks at the centre of the box, with no roll,
and its focal length is drawn from 35 to 55\,mm. Each camera renders a window of 10 frames that starts at a random frame between 21 and 230.
Besides the 15 cameras of every fire, the released bonfire, low-smoke and gas families hold a second set of 15 cameras per fire on the same simulations, in four modes that copy how fire
is filmed: close-ups of the flames (35\,\%), close-ups of the source (30\,\%), tele shots at 85 to 135\,mm
(20\,\%) and handheld shots of the whole fire (15\,\%). Handheld cameras sway and tremble; 10\,\% of the close-up and tele cameras shake as
well. A close-up of the flames whose window shows flame in fewer than 7 of its 10 frames is drawn again, at most three times.

\paragraph{Rendering.}
The production renderer's GPU path tracer renders every window at $500\times500$ pixels with 128 samples per pixel, without depth of field
or motion blur. The fire is rendered on black and lit by an environment light whose intensity is drawn per camera between 0 and 1.5; the
torch family also draws the flame colour and brightness per camera. Two more passes use the same camera. The volume pass shades flame and
smoke into separate colour channels, and the source geometry cuts out the volume behind it; the base pass renders the source geometry alone. All
passes are soft alpha masks. The model reads them as a flame, a smoke and a visible base mask; the visible base is the base mask times one
minus the larger of the flame and smoke masks, since a log behind a flame cannot be seen in footage.

\paragraph{Exported data.} %
The simulation caches hold all 250 frames of every fire, 100{,}000 states in total; flame, smoke density and temperature on a $256^3$ grid and velocity on a $128^3$ grid are exported for every rendered frame. %

\paragraph{Split.}
The same ten fire indices are held out in every family (0003, 0013, 0022, 0031, 0044, 0057, 0068, 0081, 0090, 0097); the other 90 fires
of each family are used for training.

\begin{figure*}[t]
  \centering\setlength{\tabcolsep}{1pt}\renewcommand{\arraystretch}{0.5}
  \newcommand{\dw}{0.104\textwidth} %
  \newcommand{\dfrow}[2]{\rotatebox{90}{\makebox[\dw]{\scriptsize #1}} &
    \fc{\dw}{supp/datafields_#2_0.jpg} & \fc{\dw}{supp/datafields_#2_1.jpg} & \fc{\dw}{supp/datafields_#2_2.jpg} &
    \fc{\dw}{supp/datafields_#2_7.jpg} & \fc{\dw}{supp/datafields_#2_8.jpg} &
    \fc{\dw}{supp/datafields_#2_3.jpg} & \fc{\dw}{supp/datafields_#2_4.jpg} & \fc{\dw}{supp/datafields_#2_5.jpg} & \fc{\dw}{supp/datafields_#2_6.jpg} \\}
  \begin{tabular}{@{}c@{\hspace{2pt}}ccccc@{\hspace{5pt}}cccc@{}}
    & \scriptsize render & \scriptsize on a plate & \scriptsize flame mask & \scriptsize smoke mask & \scriptsize base mask & \scriptsize flame & \scriptsize temperature & \scriptsize smoke density & \scriptsize velocity \\
    \dfrow{bonfire}{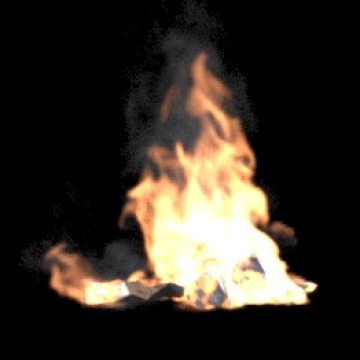}
    \dfrow{low smoke}{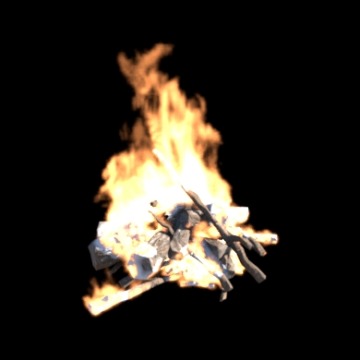}
    \dfrow{gas}{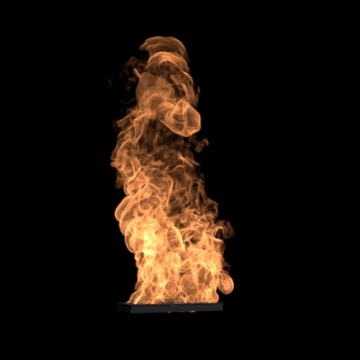}
    \dfrow{torch}{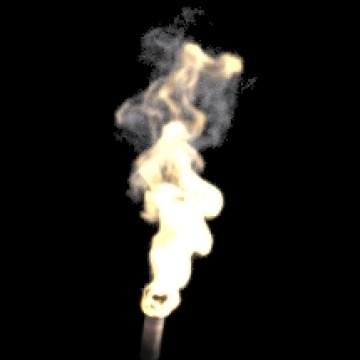}
  \end{tabular}
  \caption{\textbf{Renders and fields of the same frame}, one fire per family. Left: the render on black, the training composite on an
    environment plate and the flame, smoke and base masks. Right: vertical slices through the flame centre of flame and temperature (black over red and yellow to white), %
    smoke density and velocity magnitude (grey), each scaled by its 99th percentile over the fire.}
  \label{fig:supp_data_fields}
\end{figure*}

\paragraph{Fields.}
Fig.~\ref{fig:supp_data_fields} shows one frame of each family next to its fields. In these slices the temperature covers a larger region than
the flame. The low-smoke and gas families emit no smoke, so their density is empty.

\paragraph{Backgrounds for training.}
The fire is rendered on black. For training, each frame is also composited onto a background plate cut from one of 60 environment
maps: every pixel looks up the map along its camera ray, with a random rotation about the vertical axis. The plate is hidden behind
smoke and base, the flame is added on top with a screen blend, and the plate brightness is the median flame brightness divided by a
factor between 1.5 and 60 (log-uniform). A small colour gain, blur and noise follow. The model reads the frame times the union of its
masks, with the mask edge blurred by up to 1.5 pixels. Training uses both versions of every frame, and scoring on held-out fires uses the
black version.

\section{Evaluation protocol}
\label{sec:supp_protocol}
On GoF, every method reads only the middle camera, with the same input masks, and is scored on the two other cameras at 13 frames,
every fifth frame of one second at 60\,fps.
The methods read this video in the form they take. TRELLIS, TRELLIS.2 and SAM~3D reconstruct each scored frame from that frame alone.
SmokeSVD and Franz \etal reconstruct the whole second from all of its 61 frames.
\ours reconstructs each scored frame from its own window of ten frames at 24\,fps that ends at that frame, so it reads no later frame;
the window of the first scored frame starts 0.375\,s before the scored second.
GoF gives no camera for the input view, and the methods disagree on scale and depth, so all methods are placed at the same fire
position, the fire centre of the GoF scene, and scored on shape. %
One brightness gain per method is fitted by least squares on the input camera only. %
Image IoU thresholds the scaled render at 0.05; IoU$_\text{flame}$ scores the flame alone. %
SSIM and LPIPS are computed on the bounding box of the reference mask, with both images multiplied by the mask, and averaged inside the mask. %
KID uses the Inception features of torchvision and subsets of 100 crops. %

\paragraph{Baselines.}
Every baseline is placed with its weight centroid at the depth of the fire and scored with the renderer of \ours (Tab.~\ref{tab:supp_baselines}). %
Fire has been reconstructed in 3D from several synchronized cameras~\cite{ihrke2004imagebased,hasinoff2003photoconsistent,shen2018radiative,dorta2018physicsdriven,nazarenus2026gaussians} or one light-field camera~\cite{sun2016threedimensional}; Okabe~\etal~\cite{okabe2015fluid} model a fluid density volume from one or two views by appearance transfer and have no released code. We therefore compare with the closest single-view smoke methods and with image-to-3D generators. %
We do not compare with FluidNexus~\cite{gao2025fluidnexus}. Its released view generator is fine-tuned on the smoke captures of its authors, and on a GoF fire it returns their smoke plume and backdrop for every input frame, also for the input camera itself; a fair comparison needs its image and video diffusion models fine-tuned on fire, which its authors do for each dataset. SmokeSVD~\cite{li2026smokesvd}, which we compare with, is later work on the same task and itself compares with FluidNexus. %
\begin{table}[t]
  \centering\footnotesize
  \setlength{\tabcolsep}{2pt}\newcommand{\Rg}{\raggedright}
  \begin{tabular}{@{}p{0.18\linewidth}p{0.19\linewidth}p{0.25\linewidth}p{0.31\linewidth}@{}}
    \toprule
    \Rg Method & \Rg Input & \Rg Scored as & \Rg Pose and scale \tabularnewline
    \midrule
    \Rg TRELLIS, TRELLIS.2 & \Rg masked frame & \Rg Gaussians / voxels, opacity $\times$ luminance & \Rg up axis, front or back and one scale from the input mask \tabularnewline %
    \Rg SAM~3D & \Rg masked frame & \Rg Gaussians, opacity $\times$ luminance & \Rg up axis, yaw and one scale from the input mask \tabularnewline %
    \Rg SmokeSVD & \Rg input video and masks & \Rg density & \Rg depth sign chosen on the input view \tabularnewline %
    \Rg Franz \etal & \Rg masked input video, published weights & \Rg density & \Rg depth from its own volume \tabularnewline %
    \bottomrule
  \end{tabular}
  \caption{\textbf{Baselines}: input, the scored field, and pose and scale of each method.}
  \label{tab:supp_baselines}
\end{table}
On VfxDB, the input view is rendered from the true fields; the flame, which VfxDB does not store, is mapped from the temperature. %
Every method receives the same frames and masks, taken from the true fields, and Tab.~\ref{tab:vfxdb} scores the true temperature. %
The VfxDB sequences are its rising flames that hold frames 51 to 84, without duplicates; one sequence with a missing input frame is left out, which leaves 129.
Every method reads the input view up to frame 84 and is scored at frames 60 to 84, every second frame.
For soft IoU, LSD3D and side IoU, every method is placed at the depth of the true fire along the input camera, one value shared by all methods, and the
true temperature is taken on a $128^3$ grid over its box.
Soft IoU is $\sum_i\min(V_i,U_i)/\sum_i\max(V_i,U_i)$ over the voxels of the predicted and true fields after the gain, without a threshold.
LSD3D is the mean absolute difference of the logarithms of the radially averaged 3D power spectra, each normalised to sum one, on the true fire box grown by 25\,\% on each side.
Side IoU is the image IoU with the threshold above, in the views at $45^\circ$, $90^\circ$ and $180^\circ$ from the input camera.
For Depth, the centre of each output volume is placed on its pixel ray at the point closest to the vertical axis of the true box, so every method shares the depth of the fire centre; Depth scores where a method puts the fire along each input ray around it. %
Depth is then the Wasserstein-1 distance between the normalised depth profiles of prediction and truth along each ray of the input view (16\,px bins), averaged with
the true mass of each ray, in voxels of the $256^3$ grid; a ray the prediction misses is scored against a uniform profile over the box.
Motion in Tab.~\ref{tab:temporal} sums the mean absolute change of the 3D field of a method, placed and scaled by its gain, between consecutive scored frames
on the $128^3$ grid of the true box, and divides it by the same sum for the true temperature. A value of 1 is the change of the true fire, 0 a field held still.
As for soft IoU, every frame is placed at the depth of the true fire, so motion along the input ray is not counted. %

\paragraph{Behaviour distance.}
\label{sec:supp_behaviour}
The behaviour distance $D$ compares motion statistics of the rendered fire and the footage on the held-out cameras: height, width, area,
lean, rise speed, flicker, spectrum shape, detail, optical-flow speed and sideways flow of the silhouettes.
Each statistic enters as the absolute log ratio (lean and sideways flow as a difference), with weight 0.5, except rise speed and flicker (0.25) %
and detail (0.75).
On VfxDB the reference is the true temperature, rendered with the same renderer as every method from the input view and
at $90^\circ$, over frames 60 to 84 (13 frames, 24\,fps assumed).

\paragraph{Resimulation.} %
Tab.~\ref{tab:resim_svd} scores the first 0.5\,s of real time. Frame $k$ of our
resimulation shows real time $k/96$\,s and is compared with the footage at that time; SmokeSVD is compared at the 60\,fps frames of the same range.
LPIPS is computed on the input view inside the footage flame mask over the first 0.25\,s.
Flicker is the mean absolute change of the input-view image between consecutive compared frames, divided by its mean,
relative to the same value of the footage inside its flame mask at the same frames.
$D$ is measured on the held-out cameras at every fifth frame of the 60\,fps footage.
SmokeSVD has no simulator, so we run its own density advection step forward from its density at the start of the second, one step of
$\Delta t=0.1$ per 1/60\,s, with its velocity and inflow held fixed: those of the first frame, or their mean over the second.
Its released code does not save the inflow, so we estimate it again with its own source estimation.

\paragraph{Ablations.} %
In Tab.~\ref{tab:ablation}, \ours without render guidance is the same model sampled without the guided steps.
Without the structure stage, the occupied cells are all $32^3$ cells whose centre projects into the union of the input masks, at every depth
along the ray.
Without masks in the lift, the lift reads the masked frame only. Without the image lift, the lift is zero and only the pooled DINOv3 token conditions the network.
These two variants retrain both stages (Tab.~\ref{tab:supp_hyper}) with the same data, epochs, learning rates and initial %
weights, and are sampled with render guidance.

\paragraph{Footage sources.} %
Tab.~\ref{tab:supp_clips} lists the real footage shown in the paper and this supplement.
\begin{table}[t]
  \centering\footnotesize
  \setlength{\tabcolsep}{3pt}
  \begin{tabular}{@{}lll@{}}
    \toprule
    Footage & Figures & Licence \\
    \midrule
    GoF~\cite{nazarenus2026gaussians} & \ref{fig:overview} and every figure marked GoF & CC BY 4.0 \\
    Mixkit 31352$^a$ & \ref{fig:gof_qual} & Mixkit Restricted$^\star$ \\
    Mixkit 22799$^b$ & \ref{fig:gof_qual} & Mixkit Restricted$^\star$ \\
    Mixkit 514$^c$ & \ref{fig:resim}, \ref{fig:smoke} & Mixkit Free \\
    Mixkit 45676$^d$ & \ref{fig:resim} & Mixkit Restricted$^\star$ \\
    Mixkit 47311$^e$ & \ref{fig:resim}, \ref{fig:artist}, \ref{fig:supp_resim_gallery} & Mixkit Restricted$^\star$ \\
    Mixkit 47818$^f$ & \ref{fig:teaser}, \ref{fig:artist} & Mixkit Restricted$^\star$ \\
    Mixkit 51633$^g$ & \ref{fig:smoke} & Mixkit Free \\ %
    Mixkit 576$^h$ & \ref{fig:supp_wild} & Mixkit Free \\
    Mixkit 17798$^i$ & \ref{fig:supp_wild}, \ref{fig:supp_resim_gallery}, \ref{fig:smoke} & Mixkit Restricted$^\star$ \\
    Mixkit 22834$^j$ & \ref{fig:supp_wild} & Mixkit Restricted$^\star$ \\
    Mixkit 32352$^k$ & \ref{fig:supp_wild} & Mixkit Restricted$^\star$ \\
    Mixkit 49279$^l$ & \ref{fig:supp_wild} & Mixkit Restricted$^\star$ \\
    Mixkit 8394$^m$ & \ref{fig:supp_ood} & Mixkit Restricted$^\star$ \\
    Mixkit 17150$^n$ & \ref{fig:supp_ood} & Mixkit Restricted$^\star$ \\
    Mixkit 1243$^o$ & Tab.~\ref{tab:supp_runtime} & Mixkit Free \\ %
    Wikimedia Commons & \ref{fig:ood}, \ref{fig:supp_ood} & see Fig.~\ref{fig:supp_ood} \\
    \bottomrule
  \end{tabular}

  \vspace{2pt}\raggedright\scriptsize
  $^a$\url{https://mixkit.co/free-stock-video/big-bonfire-burning-in-the-night-31352/}\\
  $^b$\url{https://mixkit.co/free-stock-video/simple-campfire-burning-22799/}\\
  $^c$\url{https://assets.mixkit.co/videos/514/}\\
  $^d$\url{https://assets.mixkit.co/videos/45676/}\\
  $^e$\url{https://mixkit.co/free-stock-video/campfire-burning-at-night-with-a-tent-in-the-background-47311/}\\
  $^f$\url{https://mixkit.co/free-stock-video/campfire-in-the-woods-at-night-47818/}\\
  $^g$\url{https://assets.mixkit.co/videos/51633/}\\
  $^h$\url{https://assets.mixkit.co/videos/576/}\\
  $^i$\url{https://assets.mixkit.co/videos/17798/}\\
  $^j$\url{https://assets.mixkit.co/videos/22834/}\\
  $^k$\url{https://assets.mixkit.co/videos/32352/}\\
  $^l$\url{https://assets.mixkit.co/videos/49279/}\\
  $^m$\url{https://mixkit.co/free-stock-video/gas-fire-burning-8394/}\\
  $^n$\url{https://mixkit.co/free-stock-video/burning-gas-oven-17150/}\\
  $^o$\url{https://assets.mixkit.co/videos/1243/} %
  \caption{\textbf{Real footage shown in the paper and this supplement}, with source and licence. $^\star$Mixkit Restricted: free for educational use.}
  \label{tab:supp_clips}
\end{table}

\section{Further reconstruction results}
\label{sec:supp_results}
\begin{figure}[t]
  \centering\setlength{\tabcolsep}{0pt}
  \begin{minipage}[b]{0.455\textwidth}\centering\renewcommand{\arraystretch}{0.3}
  \newcommand{\tc}[1]{\makebox[0.17\linewidth]{\tiny #1}}
  \begin{tabular}{@{}r@{\hspace{2pt}}c@{}}
    & \tc{0\,s}\tc{0.25\,s}\tc{0.5\,s}\tc{0.75\,s}\tc{1\,s} \\
    \rotatebox{90}{\tiny\shortstack{input\\view}} & \fc{0.85\linewidth}{gof_003_real_vol3d.jpg} \\
    \rotatebox{90}{\tiny \ours} & \fc{0.85\linewidth}{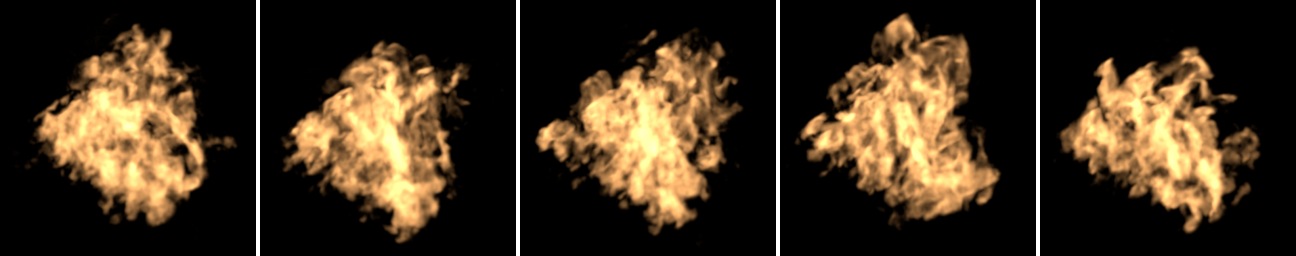} \\ %
    \rotatebox{90}{\tiny\shortstack{SmokeSVD\\(density)}} & \fc{0.85\linewidth}{gof_003_SmokeSVD_vol3d.jpg} \\
    \rotatebox{90}{\tiny TRELLIS} & \fc{0.85\linewidth}{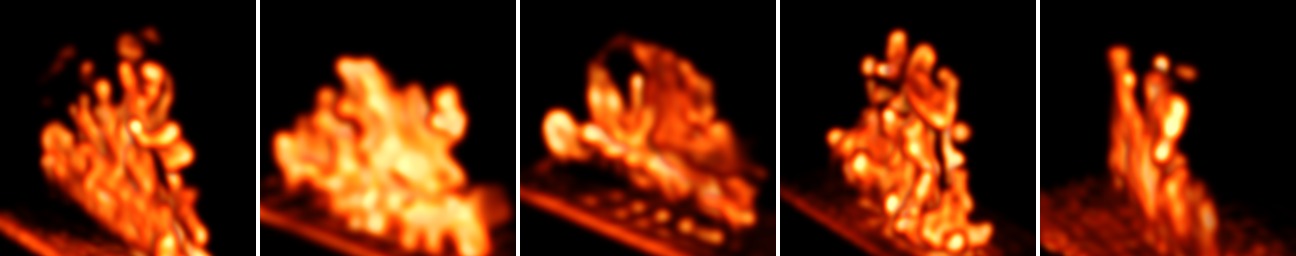} \\
    \rotatebox{90}{\tiny TRELLIS.2} & \fc{0.85\linewidth}{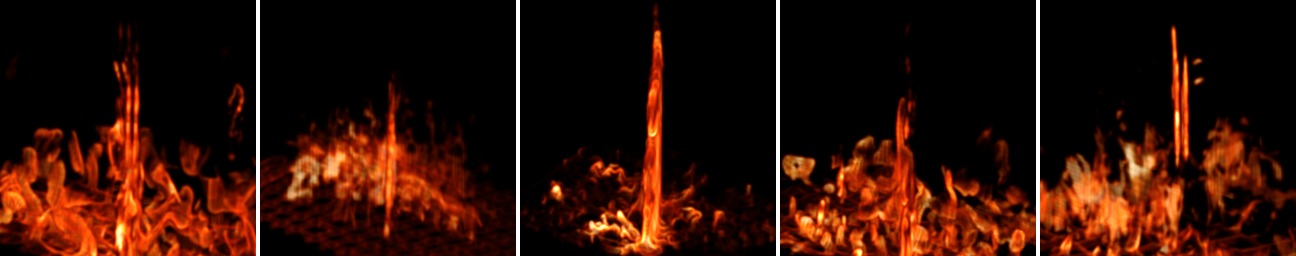} \\
    \rotatebox{90}{\tiny SAM~3D} & \fc{0.85\linewidth}{gof_003_sam3d_vol3d.jpg} \\
    \rotatebox{90}{\tiny\shortstack{Franz \etal\\(density)}} & \fc{0.85\linewidth}{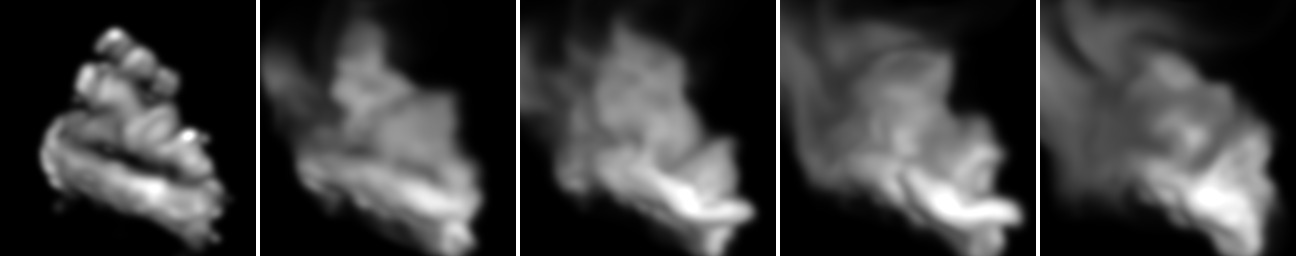} \\
  \end{tabular}
  \caption{\textbf{One second of a real fire in 3D, all methods} (GoF 003), as Fig.~\ref{fig:gof_fields}. The density methods blur
    into grey blobs, SAM~3D jumps between shapes and TRELLIS.2 returns thin spikes over a flat floor.}
  \label{fig:supp_gof_fields_all}
  \end{minipage}
\end{figure}

\paragraph{Real fires.}
The supplementary videos show, for all 17 GoF fires on held-out camera 0, the footage next to our model (three seeds) and SmokeSVD,
and the 48 resimulated frames of Tab.~\ref{tab:resim_svd} next to the footage.
Fig.~\ref{fig:supp_gof_fields_all} adds the remaining methods to Fig.~\ref{fig:gof_fields}. %

\paragraph{Masks in the lift.} %
Tab.~\ref{tab:ablation} scores the model without masks in the lift on GoF and VfxDB.
On simulated fires, where the true source region is known, the masks place the base better (Tab.~\ref{tab:supp_masklift}).
\begin{table}[t]
  \centering\small
  \setlength{\tabcolsep}{4pt}
  \begin{tabular}{lccc}
    \toprule
    Lift input & base IoU$\uparrow$ & recall$\uparrow$ & outside$\downarrow$ \\
    \midrule
    with masks (\ours) & \textbf{0.433} & \textbf{0.667} & \textbf{0.340} \\
    without masks      & 0.409 & 0.631 & 0.360 \\
    \bottomrule
  \end{tabular}
  \caption{\textbf{Masks in the lift}: predicted source region against the true one on 40 held-out simulated clips. Recall: share of the
    true region that is found; outside: share of the prediction more than one voxel outside the true region.}
  \label{tab:supp_masklift}
\end{table}
\paragraph{Scores on the input camera.}
Tab.~\ref{tab:supp_gof_cam1} repeats Tab.~\ref{tab:gof} on the input camera of GoF, with the same scorers and no shift.
This camera is the view every method is fitted on: the brightness gain of every row, the pose of TRELLIS, TRELLIS.2 and SAM~3D, the
depth sign of SmokeSVD and the look of \ours. It is therefore not a held-out score. \ours is best on every metric, and per fire it has the
highest IoU on 16 of 17 fires (on GoF 008 the reference mask of this camera also covers the smoke column).
\begin{table}[t]
  \centering\small
  \setlength{\tabcolsep}{5pt}
  \resizebox{\linewidth}{!}{%
\begin{tabular}{@{}lccccc@{}}
    \toprule
    Method & IoU$\uparrow$ & IoU$_\text{flame}\uparrow$ & LPIPS$\downarrow$ & SSIM$\uparrow$ & KID$\times10^3\downarrow$ \\
    \midrule
    TRELLIS      & 0.396 & 0.372 & 0.457 & 0.206 & 213.0 \\
    TRELLIS.2    & 0.307 & 0.291 & 0.594 & 0.084 & 147.3 \\
    SmokeSVD     & 0.484 & 0.417 & 0.493 & 0.202 & 284.2 \\
    SAM~3D       & 0.489 & 0.431 & 0.458 & 0.185 & 196.5 \\
    Franz \etal  & 0.309 & 0.257 & 0.469 & 0.264 & 325.9 \\
    \ours        & \textbf{0.762} & \textbf{0.882} & \textbf{0.271} & \textbf{0.576} & \textbf{28.6} \\
    \bottomrule
  \end{tabular}}
  \caption{\textbf{GoF on the input camera} (17 scenes, 221 views per method), scored as Tab.~\ref{tab:gof}. The input camera is the fitted view
    of every row (brightness gain, object pose, depth sign, look), so these are not held-out scores.}
  \label{tab:supp_gof_cam1}
\end{table}

\begin{figure*}[t] %
  \centering
  \begin{minipage}[b]{\textwidth} %
  \centering\setlength{\tabcolsep}{1pt}\renewcommand{\arraystretch}{0.5}
  \newcommand{\ow}{0.155\linewidth} %
  \newcommand{\oodt}[1]{\fc{\ow}{supp/ood_#1_foot.jpg} & \fc{\ow}{supp/ood_#1_front.jpg} & \fc{\ow}{supp/ood_#1_side.jpg}}
  \newcommand{\oodk}[1]{\fc{\ow}{supp/ood_#1_foot.jpg} & \fc{\ow}{supp/ood_#1_front_k21.jpg} & \fc{\ow}{supp/ood_#1_side_k21.jpg}} %
  \newcommand{\oodkk}[1]{\fc{\ow}{supp/ood_#1_foot.jpg} & \fc{\ow}{supp/ood_#1_front_k22.jpg} & \fc{\ow}{supp/ood_#1_side_k22.jpg}} %
  \begin{tabular}{@{}ccc@{\hspace{6pt}}ccc@{}}
    \scriptsize input & \scriptsize ours, input view & \scriptsize ours, side & \scriptsize input & \scriptsize ours, input view & \scriptsize ours, side \\
    \oodt{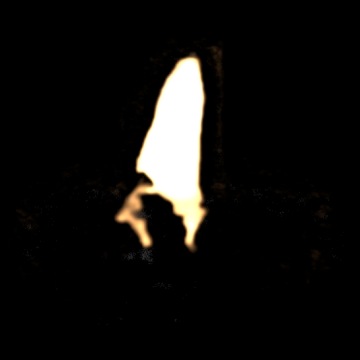} & \oodt{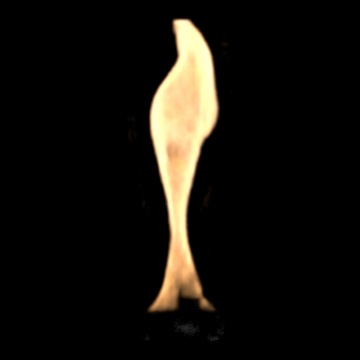} \\
    \oodt{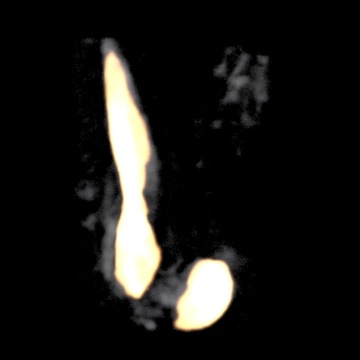} & \oodt{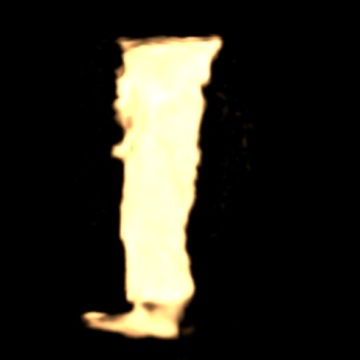} \\
    \oodt{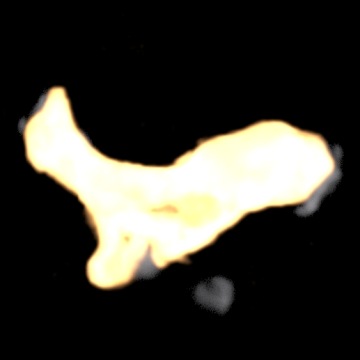} & \oodkk{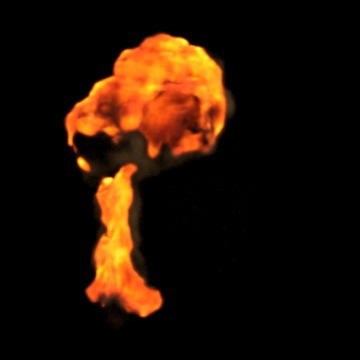} \\
    \oodt{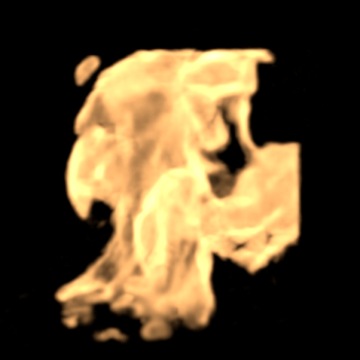} & \oodt{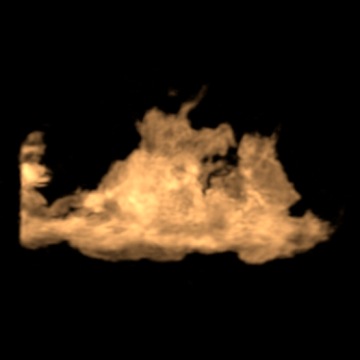} \\
    \oodk{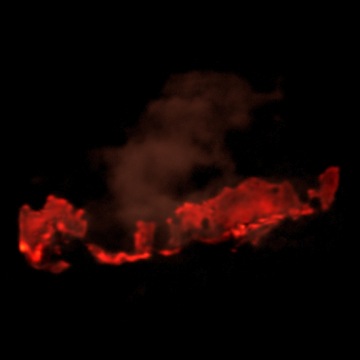} & \oodkk{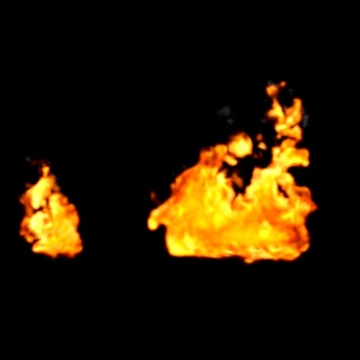} \\
  \end{tabular}
  \caption{\textbf{Fires outside the training range} (one frame each), left to right and top to bottom: candle, gas flame, match, chip pan fire,
    grease explosion, film pyrotechnics, gas burner, CG fire, wildfire at night and lava fountain. Clips from Wikimedia Commons: Jahobr (CC0),
    APV Tech Centre (CC BY-SA 3.0), ScienceCOLA (CC BY 3.0), Rhetos (CC BY-SA 4.0), Matt Maldre (CC BY 3.0), Loki 3D (CC BY 3.0),
    RachnaChaudhary1 (CC BY-SA 4.0), USGS (public domain); gas flame and gas burner from Mixkit (Tab.~\ref{tab:supp_clips}).}
  \label{fig:supp_ood}
\end{minipage}
\end{figure*}

\paragraph{Fires outside the training range.}
\label{sec:supp_ood}
Fig.~\ref{fig:supp_ood} shows the fires of Fig.~\ref{fig:ood} from the side, and more fires of other kinds.
\begin{figure}[t] %
  \centering
  \begin{minipage}[b]{\linewidth} %
  \centering\setlength{\tabcolsep}{1pt}\renewcommand{\arraystretch}{0.5}
  \newcommand{\sw}{0.242\linewidth}
  \newcommand{\smr}[1]{\fc{\sw}{supp/smoke_#1_input.jpg} & \fc{\sw}{supp/smoke_#1_front.jpg} & \fc{\sw}{supp/smoke_#1_side.jpg} & \fc{\sw}{supp/smoke_#1_smoke.jpg}}
  \begin{tabular}{@{}cccc@{}}
    \scriptsize input & \scriptsize \ours & \scriptsize \ours, side & \scriptsize smoke only \\
    \smr{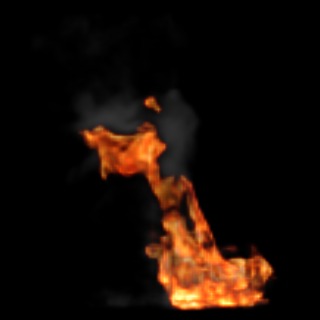} \\
    \smr{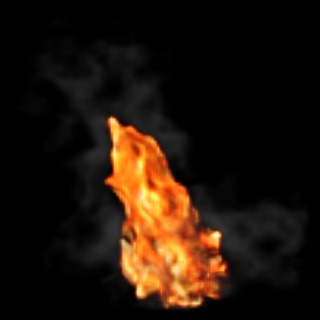} \\
    \smr{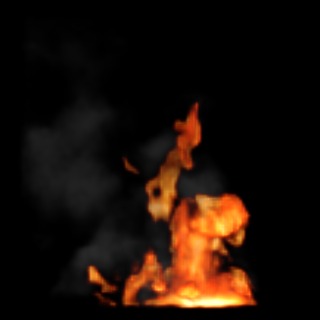} \\
    \smr{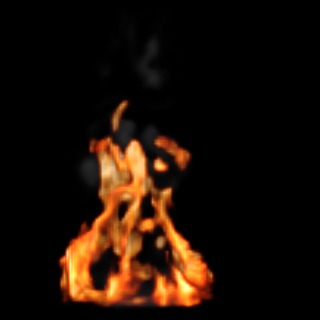} \\
    \smr{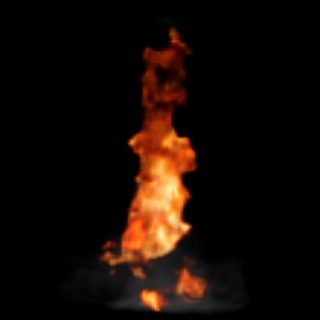} \\[2pt]
    \scriptsize footage & \scriptsize resimulation & \scriptsize resimulation, side & \scriptsize smoke only \\
    \smr{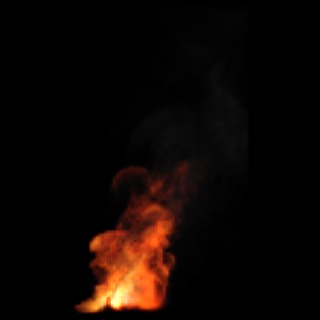} \\ %
  \end{tabular}
  \caption{\textbf{Smoke.} \ours reconstructs the smoke density together with the flame on GoF (top two rows) and stock footage. The bottom row resimulates the third clip, and the smoke is simulated along with the fire.}
  \label{fig:smoke}
\end{minipage}

\end{figure}
\begin{figure}[t] %
  \centering
  \includegraphics[width=\linewidth]{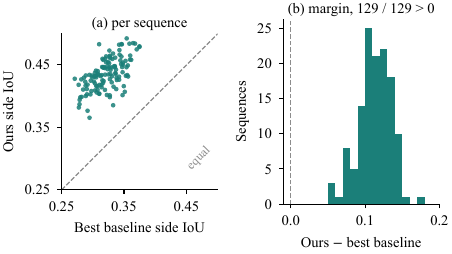}
  \caption{\textbf{Side IoU per VfxDB sequence} (129 sequences, full ground-truth temperature, Tab.~\ref{tab:vfxdb}).
    (a) \ours against the best of the five baselines on the same sequence; the dashed line marks equal scores.
    (b) Margin of \ours over that baseline. The smallest margin is 0.05.}
  \label{fig:supp_vfx_perseq}
\end{figure}
\begin{figure*}[t]
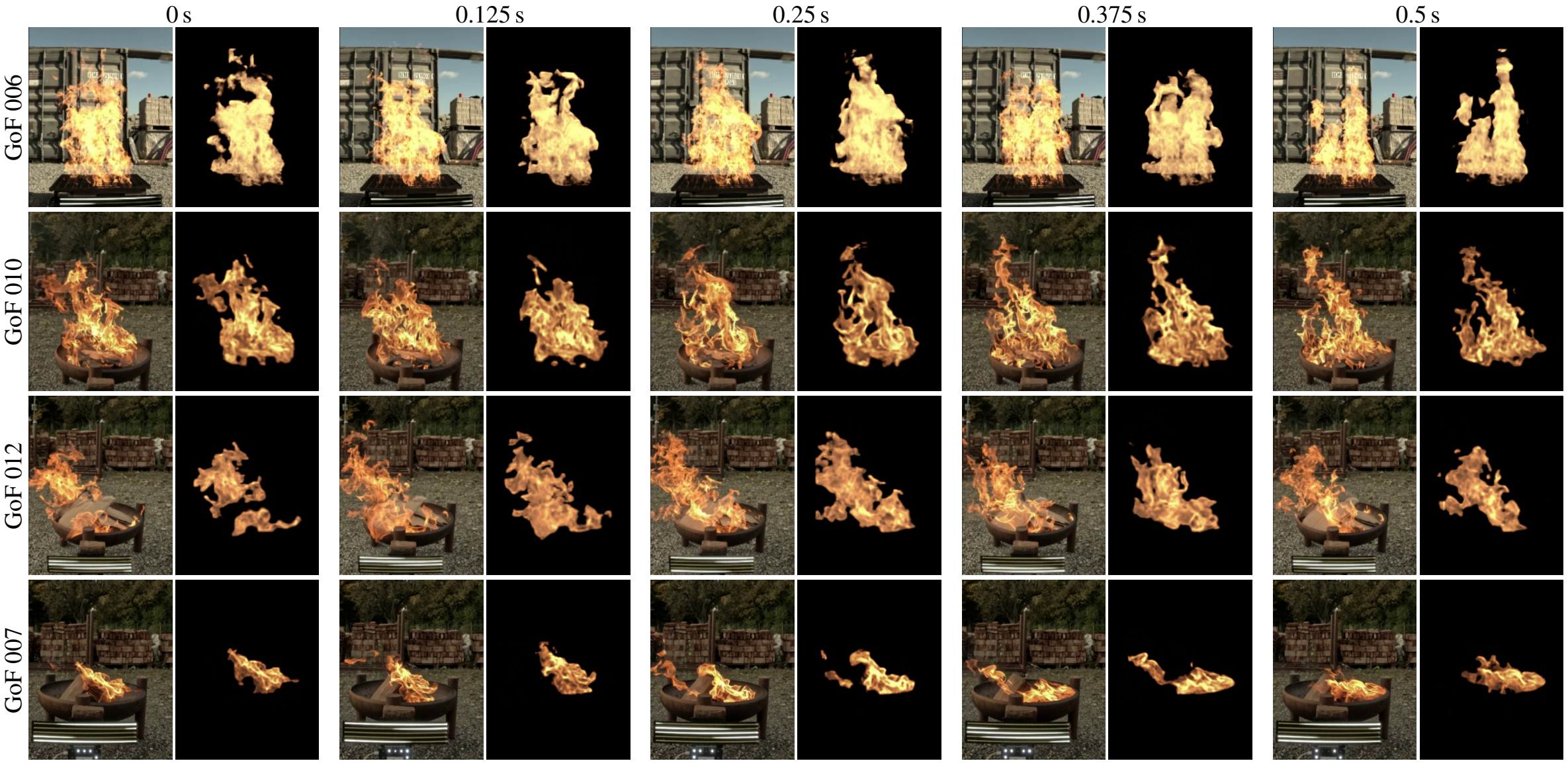

  \centering\setlength{\tabcolsep}{0.5pt}\renewcommand{\arraystretch}{0.4}
  \newcommand{\gw}{0.082\textwidth} %
  \newcommand{\gp}[2]{\fc{\gw}{supp/gofT_#1_#2_foot.jpg} & \fc{\gw}{supp/gofT_#1_#2_ours.jpg}}
  \newcommand{\grow}[1]{\rotatebox{90}{\makebox[0.102\textwidth]{\scriptsize GoF #1}} & \gp{#1}{00} && \gp{#1}{03} && \gp{#1}{06} && \gp{#1}{09} && \gp{#1}{12} \\}
  \newcommand{\gh}[1]{\multicolumn{2}{c}{\scriptsize #1}}
  \begin{tabular}{@{}c@{\hspace{2pt}}cc@{\hspace{3pt}}c@{\hspace{3pt}}cc@{\hspace{3pt}}c@{\hspace{3pt}}cc@{\hspace{3pt}}c@{\hspace{3pt}}cc@{\hspace{3pt}}c@{\hspace{3pt}}cc@{}}
    & \gh{0\,s} && \gh{0.125\,s} && \gh{0.25\,s} && \gh{0.375\,s} && \gh{0.5\,s} \\
    \grow{006}
    \grow{010}
    \grow{012}
    \grow{007}
  \end{tabular}
  \caption{\textbf{Real fires over time} (four GoF fires), footage (left) and \ours (right) at each time, from the input camera.
    \ours reconstructs every frame from its own window of ten frames. Its flame is rendered with a colour ramp taken from the footage.}
  \label{fig:supp_gof_time}
\end{figure*}

\begin{figure*}[t]
  \centering\setlength{\tabcolsep}{1pt}\renewcommand{\arraystretch}{0.5}
  \newcommand{\ww}{0.15\linewidth} %
  \newcommand{\wildrow}[2]{\rotatebox{90}{\makebox[\ww]{\scriptsize #1}} &
    \fc{\ww}{supp/gallery_wild_17798_#2_c.jpg} & \fc{\ww}{supp/gallery_wild_22834s_#2_c.jpg} & \fc{\ww}{supp/gallery_wild_32352s_#2_c.jpg} &
    \fc{\ww}{supp/gallery_wild_49279_#2_c.jpg} & \fc{\ww}{supp/gallery_wild_576_#2_c.jpg} \\}
  \begin{tabular}{@{}c@{\hspace{2pt}}ccccc@{}}
    \wildrow{input}{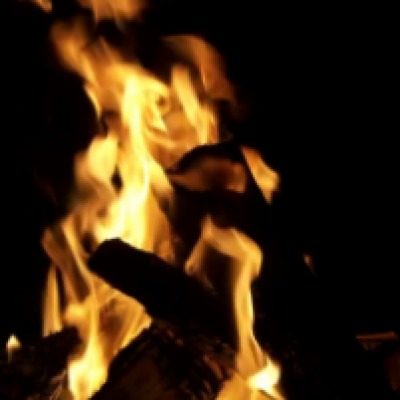}
    \wildrow{ours, input view}{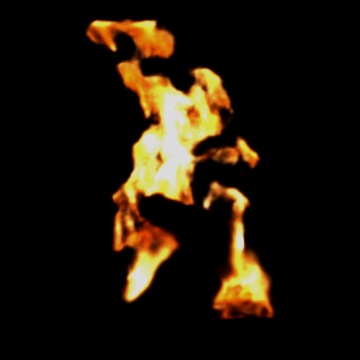} %
    & \scriptsize Mixkit 17798 & \scriptsize Mixkit 22834 & \scriptsize Mixkit 32352 & \scriptsize Mixkit 49279 & \scriptsize Mixkit 576 \\
  \end{tabular}
  \caption{\textbf{Stock footage}, one frame per clip, flame of \ours from the input direction.
    Clips from Mixkit; Tab.~\ref{tab:supp_clips} lists the licences.}
  \label{fig:supp_wild}
\end{figure*}

\paragraph{Smoke.}
Fig.~\ref{fig:smoke} shows the smoke density that \ours reconstructs together with the flame. %

\paragraph{Over time and on stock footage.}
Fig.~\ref{fig:supp_gof_time} shows four GoF fires over half a second. %
Fig.~\ref{fig:supp_wild} shows \ours on further stock footage.
Fig.~\ref{fig:supp_vfx_perseq} shows the side IoU of each of the 129 VfxDB sequences: \ours is above the best baseline of that sequence on all of them.

\begin{figure*}[t]
  \centering
  \includegraphics[width=\textwidth]{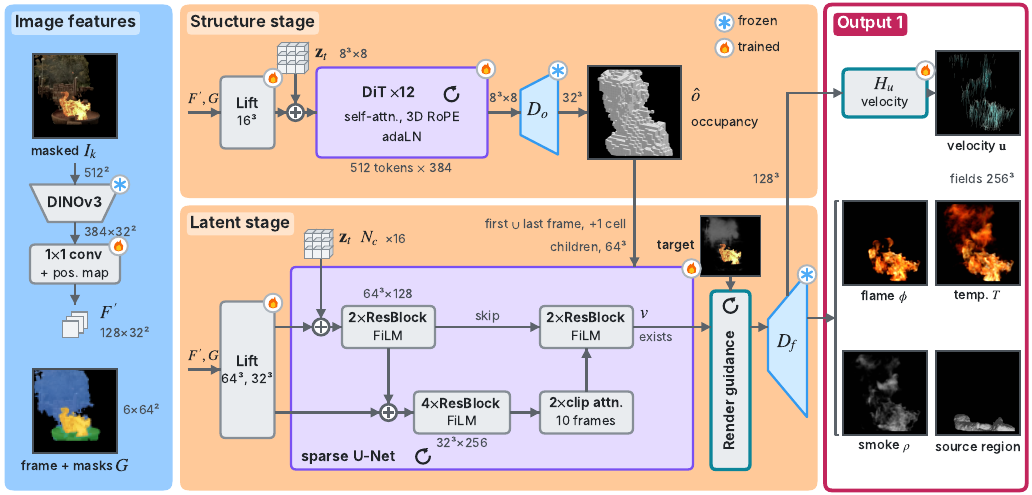} %
  \caption{\textbf{Reconstruction network.} Both flow models (purple, loop: sampling steps) read $F'$ and $G$ through the lift
    (Eq.~\ref{eq:lift}), and render guidance decodes the clean estimate with $D_f$, renders it and pulls it towards the target between
    steps (teal outline: our additions). Sizes are per frame, with $N_c$ active $64^3$ cells shared by the ten frames of a window.}
  \label{fig:supp_arch}
\end{figure*}

\begin{figure}[t]
  \centering
  \begin{minipage}[b]{\linewidth} %
  \centering\setlength{\tabcolsep}{0.5pt}\renewcommand{\arraystretch}{0.4}
  \newcommand{\tw}{0.23\linewidth}
  \newcommand{\st}[1]{\fc{\tw}{supp/steps_#1_unguided.jpg} & \fc{\tw}{supp/steps_#1_g1.jpg} & \fc{\tw}{supp/steps_#1_final.jpg}}
  \begin{tabular}{@{}c@{\hspace{3pt}}c@{\hspace{3pt}}c@{\hspace{3pt}}c@{}}
    \scriptsize frame & \scriptsize unguided & \scriptsize step 1, $t=0.78$ & \scriptsize final \\
    \fc{\tw}{gof_003_input.jpg} & \st{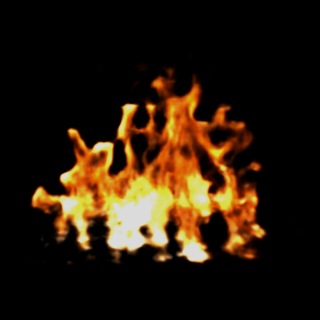} \\ %
    \raisebox{0.105\linewidth}{\scriptsize side view} & \st{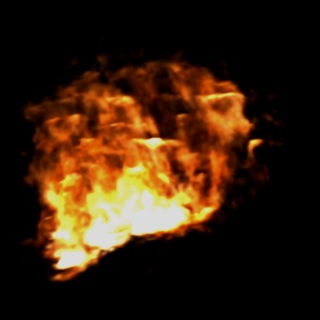} \\
    \raisebox{0.105\linewidth}{\scriptsize slice} & \st{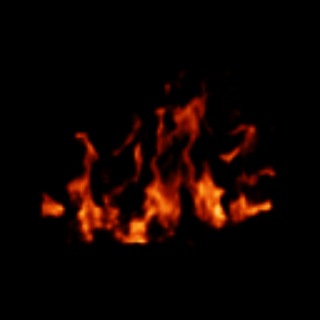} \\
  \end{tabular}
  \caption{\textbf{Render guidance over the sampling steps} of \ours on GoF 003 (frame of Fig.~\ref{fig:guide}): the decoded clean estimate $\hat\vz_0$ after the first guided step, the final sample and the unguided sample of the same model. Rows: input view, side view and a flame slice along the input ray at the middle depth of the final flame, one scale for all tiles.}
  \label{fig:supp_steps}
\end{minipage}

\end{figure}
\begin{figure}[t]
  \centering
  \begin{minipage}[b]{\linewidth} %
  \centering\setlength{\tabcolsep}{1pt}\renewcommand{\arraystretch}{0.5}
  \newcommand{\sw}{0.32\linewidth}
  \begin{tabular}{@{}ccc@{}}
    \fc{\sw}{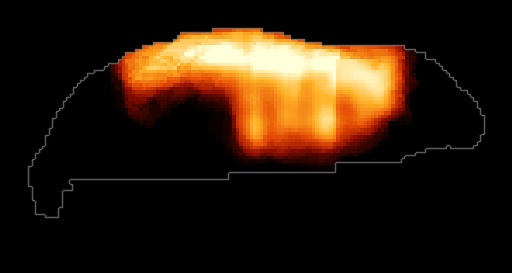} & \fc{\sw}{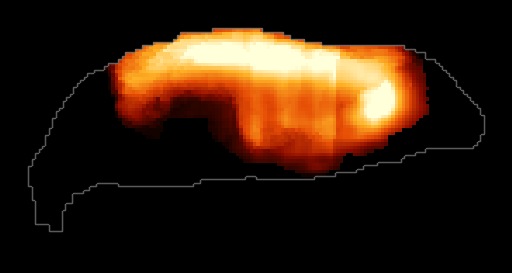} & \fc{\sw}{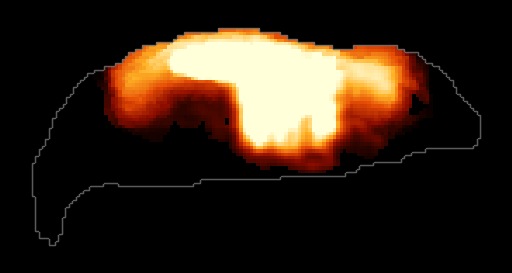} \\
    \multicolumn{3}{c}{\scriptsize flame source $s_f$} \\[2pt]
    \fc{\sw}{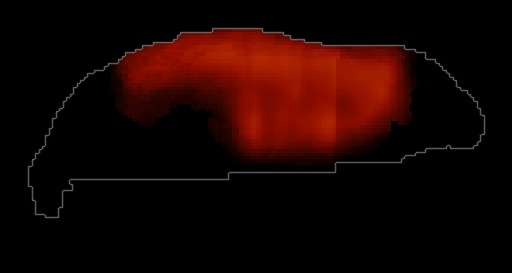} & \fc{\sw}{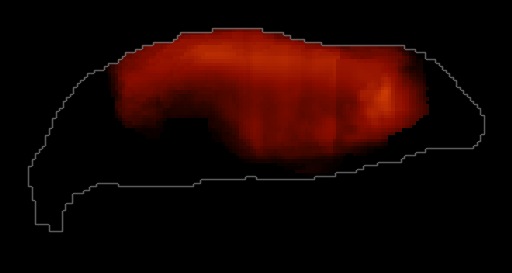} & \fc{\sw}{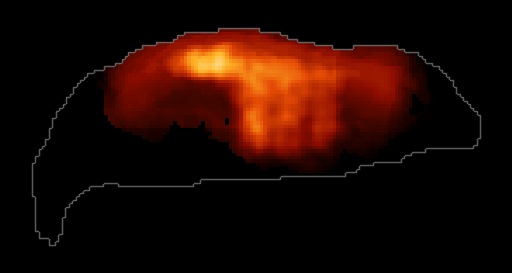} \\
    \multicolumn{3}{c}{\scriptsize temperature source $s_T$} \\
  \end{tabular}
  \caption{\textbf{Back-drag on a real fire} (GoF 004): the sources from above at three heights.}
  \label{fig:supp_backdrag}
\end{minipage}

\end{figure}
\begin{figure*}[t] %
  \centering
  \includegraphics[width=0.873\textwidth]{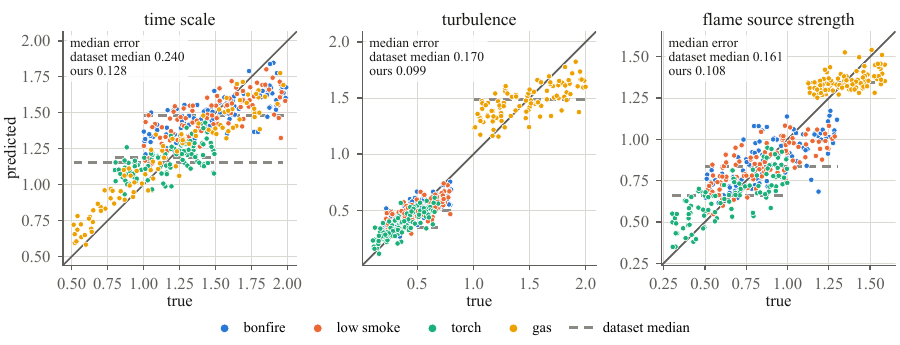} %
  \caption{\textbf{Solver parameters from the footage}, predicted against true value for every simulated fire, from 10-fold cross-validation by fire.
    Dashed: median of the training fires of each fire class, the reference for the printed median errors.}
  \label{fig:supp_regress}
\end{figure*}

\newcommand{\ABLriseB}{0.17}
\newcommand{\ABLriseF}{0.47}
\newcommand{\ABLEbB}{16 of 17}
\newcommand{\ABLEC}{2.57}
\newcommand{\ABLEA}{2.44}
\newcommand{\ABLDC}{1.85}
\newcommand{\ABLDA}{1.83}
\newcommand{\ABLCmin}{7}
\newcommand{\ABLCmax}{9}
\newcommand{\ABLn}{17}
\newcommand{\ABLrows}{%
    A~full method & 17 & 0.366 & 1.83 & 2.44 & 0.54 & -- & -- & -- & -- \\
    B~w/o back-drag (decoded source) & 17 & 0.368 & 1.95 & 4.34 & 0.17 & 2\,/\,16 & 1\,/\,17 & 8\,/\,17 & 5\,/\,17 \\
    C~w/o fit loop (prediction, one run) & 17 & 0.418 & 2.41 & 4.19 & 0.69 & 3\,/\,17 & 1\,/\,17 & 2\,/\,17 & 1\,/\,17 \\}

\begin{table*}[!htb]
  \centering\footnotesize
  \setlength{\tabcolsep}{3pt}
  \begin{tabular}{@{}lccccc@{\hspace{8pt}}cccc@{}}
    \toprule
    & & LPIPS$\downarrow$ & $D\downarrow$ & $E\downarrow$ & rise & \multicolumn{4}{c}{fires where the arm beats A} \\
    \cmidrule(lr){7-10}
    Arm & fires & 0--0.25\,s & 0--0.5\,s & fit & H/s & rise & $E$ & LPIPS & $D$ \\
    \midrule
\ABLrows
    \bottomrule
  \end{tabular}
  \caption{\textbf{Resimulation ablation} on GoF, means over the fires. All arms run on an RTX 3090, so row A differs slightly from Tab.~\ref{tab:resim_svd} (RTX 4090); a second seed of A on the same card changes $D$ by 0.02 and LPIPS by 0.004. %
    Rise: median rise speed of flame features in flame heights per second of the 48 fitted frames played at 24\,fps (footage: \ABLriseF). The counts compare each arm with A fire by fire
    (rise: ratio to the footage closer to 1).}
  \label{tab:supp_resim_abl}
\end{table*}
\begin{figure*}[!htb]
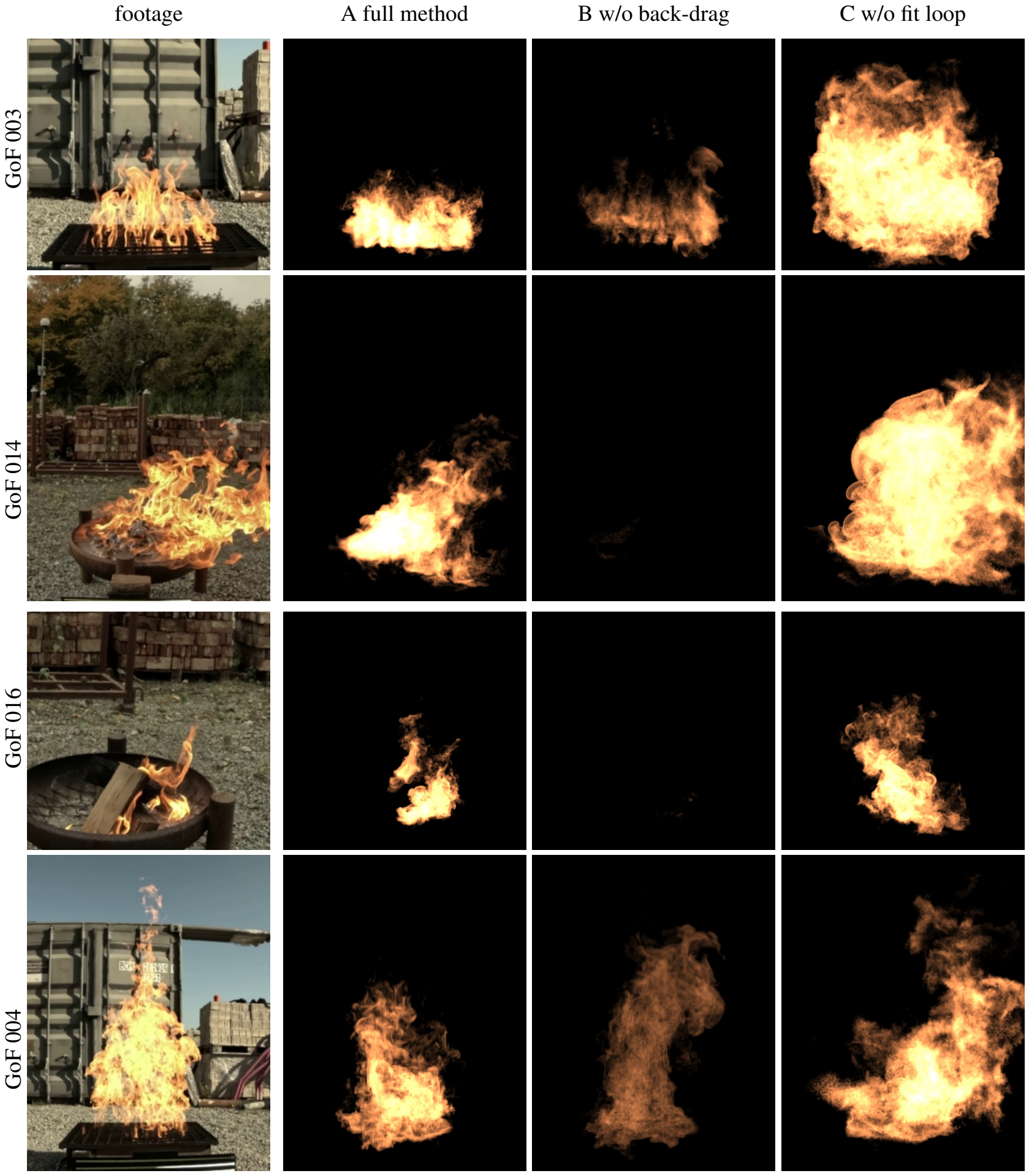

  \centering\setlength{\tabcolsep}{1pt}\renewcommand{\arraystretch}{0.5}
  \newcommand{\aw}{0.15\textwidth}
  \newcommand{\ablrow}[3]{\rotatebox{90}{\makebox[\aw]{\scriptsize #3}} &
    \fc{\aw}{supp/resimablh05_#1_foot_#2.jpg} & \fc{\aw}{supp/resimablg6s05_#1_A_#2.jpg} & \fc{\aw}{supp/resimablg6s05_#1_B_#2.jpg} &
    \fc{\aw}{supp/resimablg6s05_#1_D_#2.jpg} \\} %
  \begin{tabular}{@{}c@{\hspace{2pt}}c@{\hspace{4pt}}ccc@{}}
    & \scriptsize footage & \scriptsize A full method & \scriptsize B w/o back-drag & \scriptsize C w/o fit loop \\
    \ablrow{GOF003}{23}{GoF 003}
    \ablrow{GOF014}{23}{GoF 014}
    \ablrow{GOF016}{23}{GoF 016}
    \ablrow{GOF004}{23}{GoF 004}
  \end{tabular}
  \caption{\textbf{Resimulation ablation}, frame 23 of the 48 fitted frames, input view, all arms rendered with the same shader.
    Stills do not show motion. The supplementary video compares the arms over time.}
  \label{fig:supp_resim_abl}
\end{figure*}

\begin{table}[h]
  \centering\small
  \setlength{\tabcolsep}{4pt}
  \resizebox{\linewidth}{!}{%
\begin{tabular}{lrr}
    \toprule
    Stage & GoF 014 & Mixkit 1243 \\
    \midrule
    \multicolumn{3}{l}{\emph{Reconstruction with render guidance (Output 1)}} \\
    Input masks                                  & 0.8  & 0.7 \\
    Crop and mask channels$^\dagger$             & 0.8  & 1.3 \\
    DINOv3 features                              & 0.5  & 0.4 \\
    Structure stage                              & 1.0  & 0.8 \\
    Latent stage, render guidance                & 67.8 & 68.2 \\ %
    Decode to fields                             & 1.8  & 2.0 \\
    Network loading                              & 18.4 & 17.8 \\
    Total                                        & 91 (1.5\,min) & 91 (1.5\,min) \\ %
    \midrule
    \multicolumn{3}{l}{\emph{Resimulation (Output 2)}} \\
    Network loading                              & 19.6  & 19.6 \\
    Back-drag source (GPU)                       & 12.3  & 12.4 \\
    Parameter regression                         & 0.4   & 0.5 \\
    Parameter loop (five simulations, shaders)   & 296.6 & 388.4 \\
    Export to the production solver$^\dagger$    & 20.0  & 22.8 \\
    Scene build$^\dagger$                        & 12.7  & 10.0 \\
    Production simulation, 2\,s$^\dagger$        & 90.0  & 192.0 \\
    Rendering, one frame$^\dagger$               & 15.7  & 15.5 \\
    Total                                        & 467 (7.8\,min) & 661 (11.0\,min) \\
    \bottomrule
  \end{tabular}}
  \caption{\textbf{Runtime in seconds for one clip of ten frames} on one RTX~4090; $^\dagger$ runs on the CPU. The V-JEPA read-out (Sec.~\ref{sec:supp_net}) is fitted once beforehand and is not part of the time of a clip. Writing the fields to disk is not included. Network loading is paid once per run; sampling one window takes 71\,s, the 7.1\,s per frame of Tab.~\ref{tab:gof}. %
    Times exclude the warm-up of the first window.}
  \label{tab:supp_runtime}
\end{table}

\begin{figure*}[t]
  \centering\setlength{\tabcolsep}{1pt}\renewcommand{\arraystretch}{0.5}
  \newcommand{\rw}{0.158\textwidth} %
  \newcommand{\rrow}[1]{\fc{\rw}{supp/resimv_VISCONLY_1121_#1_foot0.jpg} & \fc{\rw}{supp/resimv_VISCONLY_1121_#1_foot12.jpg} & \fc{\rw}{supp/resimv_VISCONLY_1121_#1_foot24.jpg} &
    \fc{\rw}{supp/resimv_VISCONLY_1121_#1_ours0.jpg} & \fc{\rw}{supp/resimv_VISCONLY_1121_#1_ours12.jpg} & \fc{\rw}{supp/resimv_VISCONLY_1121_#1_ours24.jpg} \\}
  \newcommand{\rrowh}[1]{\fc{\rw}{supp/resimv_VISCONLY_1121_#1_foot0.jpg} & \fc{\rw}{supp/resimv_VISCONLY_1121_#1_foot12.jpg} & \fc{\rw}{supp/resimv_VISCONLY_1121_#1_foot24.jpg} &
    \fc{\rw}{supp/resimvh_g6s05_VISCONLY_1121_#1_ours0.jpg} & \fc{\rw}{supp/resimvh_g6s05_VISCONLY_1121_#1_ours12.jpg} & \fc{\rw}{supp/resimvh_g6s05_VISCONLY_1121_#1_ours24.jpg} \\} %
  \begin{tabular}{@{}ccc@{\hspace{6pt}}ccc@{}}
    \scriptsize footage, frame 0 & \scriptsize footage, frame 12 & \scriptsize footage, frame 24 & \scriptsize ours, frame 1 & \scriptsize ours, frame 12 & \scriptsize ours, frame 24 \\ %
    \rrowh{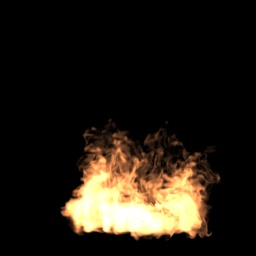}
    \rrowh{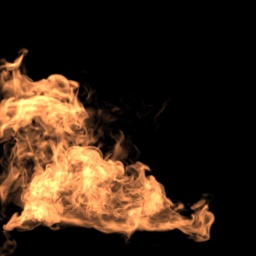}
    \rrowh{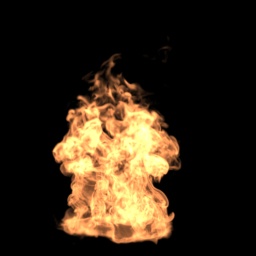}
    \rrowh{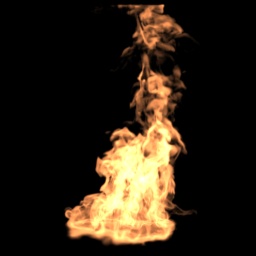} %
    \rrow{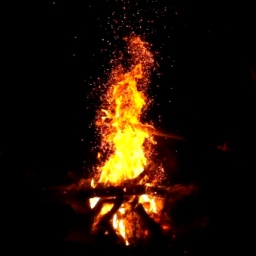}
    \rrow{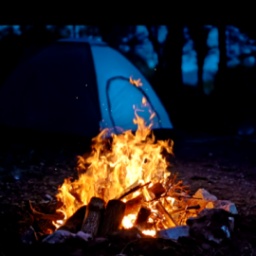}
  \end{tabular}
  \caption{\textbf{More resimulations} (GoF 003, 001, 006 and 002, Mixkit 17798 and 47311), footage and our resimulation from the input camera at the same times.
    The GoF rows are rendered with one shader for all four fires.} %
  \label{fig:supp_resim_gallery}
\end{figure*}
\section{Network, sampling and resimulation}
\label{sec:supp_net}
\label{sec:supp_resim}

\paragraph{Parameter loop.}
GoF is filmed at 400\,fps; Sec.~\ref{sec:supp_protocol} scores it at 60\,fps, and on GoF the loop fits 48 frames taken 1/96\,s apart, 0.5\,s of the fire. The fitted time scales of the 17 GoF fires, 0.52 to 1.96, lie inside the range of the training fires (Tab.~\ref{tab:supp_ranges}). %
The loop starts from the regression (Sec.~\ref{sec:supp_knobs}) and runs five simulations, on a $128^3$ grid for the first three and on $256^3$ for the last two. %
After each of the first four simulations, five parameters are updated together. %
The time scale is multiplied by $(r_\text{f}/r_\text{s})^{g}$, with the rise speed $r$ of footage and simulation measured as the upward optical flow on the flame pixels. %
The flame source strength is divided by a power of $h_\text{2D}\,h_\text{3D}$ that grows with $g$, where $h_\text{2D}$ is the flame height of the simulation over that of the footage %
and $h_\text{3D}$ the 3D flame height of the simulation over that of the reconstruction.
The wind moves by the 3D lean difference between reconstruction and simulation, divided by the change of lean per unit of wind of the last two simulations, scaled with $g$. %
Turbulence and swirl size move in log space by steps proportional to $g\,d_1$ and $g\,d_2$, the two outputs $d$ of the V-JEPA read-out; turbulence also grows when the 3D flame is narrower than the reconstruction. %
The step $g$ shrinks over the rounds, and each update starts from the simulation with the smallest fit error so far, %
\begin{equation}
  E=2\,(1-\mathrm{IoU})+\sum_k|\ln q_k|+|\Delta\theta_x|+|\Delta\theta_z|+\|\mathbf d\|, %
\end{equation}
with the IoU of the time-averaged flame silhouettes after one 2D shift, the ratios $q_k$ of image height, 3D height, both 3D widths and rise speed, %
the 3D lean angles $\theta$ and the read-out $\mathbf d$. The kept simulation is the one on the $256^3$ grid with the smallest $E$. %

\paragraph{V-JEPA read-out.} %
The read-out is a ridge regression from V-JEPA~2.1 features to the logarithms of turbulence and swirl size.
The feature of a clip is the mean output token of 16 frames over the patches that are more than 30\,\% flame.
It is trained on 641 simulations of our GPU solver, with turbulence, swirl size, grain and noise levels drawn independently. %
The targets are the values set in these simulations. %
Features and targets are centred per fire, so the read-out learns the differences between simulations of one fire.
It is fitted once and then kept fixed. %
Leaving clips out, its predictions correlate with the centred true values at $r=0.88$ for turbulence and $r=0.82$ for swirl size, so it carries over to clips it was not fitted on. %
In the loop, it maps the feature difference between footage and simulation, minus its mean offset between footage and simulation, to $d_1$ and $d_2$. %

\paragraph{Shader ramps.}
Each voxel emits $e^{l}\cdot200\cdot\mathrm{clamp}((\phi-\phi_0)/b,0,1)\cdot c(T)$, a ramp over the flame $\phi$ times a colour ramp $c$ over the temperature $T$. %
Two colour ramps are fitted, a piecewise linear one with five knots and a two-colour ramp, both kept to fire colours (red $\geq$ green $\geq$ blue). %
Each is fitted with 60 Adam steps through our renderer to one footage frame, and the one with the lower loss is kept. %

\paragraph{Network.}
Fig.~\ref{fig:supp_arch} shows the network of \ours. %

\paragraph{Guided sampling.}
Fig.~\ref{fig:supp_steps} shows the clean estimate of the render guidance of Sec.~\ref{sec:supp_impl} after the first guided step. %

\paragraph{Back-drag.}
The static source region $\Sigma$ holds the voxels with a positive confidence $w$ (Eq.~\ref{eq:source}). %
The voxel confidence, the share of frames whose decoded source region covers the voxel, is taken as the maximum over its $5^3$ neighbourhood.
The base mask is extended upwards to cover the base hidden behind the flame. %
Flame voxels are dragged back with the predicted velocity of their frame, scaled by one global factor, over solver frames of
$\Delta t=$ time scale$/24$\,s.
The predicted velocity is used only for this step: the resimulation starts from the source alone and the solver builds its own velocity. %
The flame source is then scaled so that its upper percentile matches the median of the training fires; larger values are cut. The loop then sets its strength from the footage (flame source strength, Tab.~\ref{tab:supp_params}). %
Before the resimulation, a fill step along the 2D optical flow of the footage raises the source where more flame rises than the dragged source explains.
Bright flame pixels are traced back a few frames along the optical flow of the footage, and their brightness is summed where they end.
The ratio of this map to the projected flame source, both smoothed and normalised, is bounded from below by one and multiplies each source voxel at its pixel, up to a high percentile of that source field; no voxel is lowered and no voxel is added.
The last step of the source rule takes the small-scale brightness profile of the source across the image columns from the flame base in the input view; its layout stays that of back-drag and the fill. %
Every scalar source field is multiplied, per image column, by the bounded squared ratio of the footage brightness at the flame base to its blurred version. The total flame source stays the same.
The signed distance of the source region given to the solver is cut at a few voxels. %
Fig.~\ref{fig:supp_backdrag} shows the sources on a real fire. %

\paragraph{Parameter regression.}
Fig.~\ref{fig:supp_regress} shows the cross-validated predictions of the regression of Sec.~\ref{sec:supp_knobs} for every simulated fire.

\paragraph{Runtime.}
On one RTX 4090, \ours reconstructs a window of ten frames in 71\,s with render guidance (7.1\,s per frame). %
Tab.~\ref{tab:supp_runtime} lists every stage for one clip of ten frames, from the footage to a resimulated clip. %

\paragraph{More resimulations.}
Fig.~\ref{fig:supp_resim_gallery} shows further resimulations. %
The supplementary videos show them in motion. %
\paragraph{Ablation of the resimulation.}
Tab.~\ref{tab:supp_resim_abl} removes one part of the resimulation at a time on the GoF fires and scores the result as Tab.~\ref{tab:resim_svd}.
Each arm changes one switch of the full method (A) and keeps the rest: B injects the decoded source region instead of the back-dragged source.
C runs the solver once with the predicted parameters
and no loop. The last four columns count the fires on which the arm beats A.
Without the back-drag (B), the flame hardly rises (\ABLriseB\ against 0.54 for A and \ABLriseF\ flame heights per second in the footage) and the fit
error $E$ is larger on \ABLEbB\ fires.
In A, the back-drag places every source voxel. %
Resimulations are judged on motion, so Fig.~\ref{fig:supp_resim_abl} shows one frame per fire. The supplementary video shows every fire with all three arms.

\end{document}